\documentclass[10pt,twocolumn,letterpaper]{article}
\usepackage[pagenumbers]{cvpr}
\usepackage{caption} %< for "\captionof" commands (teaser)
\usepackage{xcolor}
\newcommand{\pv}[1]{#1}
\usepackage{colortbl} % shaded score columns in the generated main-results table
\newcommand{\ours}{3DSceneBench}
\usepackage{xspace}
\DeclareRobustCommand{\sA}{\ensuremath{\mathcal{A}}\xspace} % appearance score
\DeclareRobustCommand{\sG}{\ensuremath{\mathcal{G}}\xspace} % geometry score
\DeclareRobustCommand{\sF}{\ensuremath{\mathcal{F}}\xspace} % functionality score
\AtBeginDocument{\providecommand{\pdfstringdefDisableCommands}[1]{}\pdfstringdefDisableCommands{\def\sA{A}\def\sG{G}\def\sF{F}}}
\newcommand{\obs}{L0}
\newcommand{\obsspecs}{L1}
\usepackage{stfloats} % allows [b] for full-width figures (Sec 5 layout, 11-05)

\usepackage{fancyvrb}
\newlength{\treecw}
\newcommand{\treeV}{\settowidth{\treecw}{0}\makebox[\treecw][l]{\hspace*{0.5\treecw}\rule[-\dp\strutbox]{0.4pt}{\baselineskip}}}
\newcommand{\treeT}{\settowidth{\treecw}{0}\makebox[\treecw][l]{\hspace*{0.5\treecw}\rule[-\dp\strutbox]{0.4pt}{\baselineskip}\rule[0.5ex]{0.5\treecw}{0.4pt}}}
\newcommand{\treeL}{\settowidth{\treecw}{0}\makebox[\treecw][l]{\hspace*{0.5\treecw}\rule[0.5ex]{0.4pt}{\dimexpr\ht\strutbox-0.5ex\relax}\rule[0.5ex]{0.5\treecw}{0.4pt}}}
\newcommand{\treeH}{\settowidth{\treecw}{0}\rule[0.5ex]{\treecw}{0.4pt}}

\usepackage{tikz}
\usepackage{multirow}
\usepackage{booktabs}
\usepackage{tabularx}
\usepackage{colortbl}
\usepackage{adjustbox}
\usetikzlibrary{arrows.meta}
\definecolor{cvprblue}{rgb}{0.21,0.49,0.74}
\usepackage[pagebackref,breaklinks,colorlinks,allcolors=cvprblue]{hyperref}

\def\confName{CVPR}
\def\confYear{2027}
\title{3DSceneBench: Can Coding Agents Build Functional and Versatile 3D Worlds?}

\author{%
Yani Zhang\textsuperscript{1*} \quad Xinyu Wang\textsuperscript{1*} \quad Hanwei Wu\textsuperscript{1*} \quad Jindu Wang\textsuperscript{1} \quad Evan Sun\textsuperscript{1} \\[2pt] \quad Wenkai Li\textsuperscript{1} \quad Siyuan Luo\textsuperscript{1} 
\quad  Xinyuan Fu\textsuperscript{1} \quad Zonglin Di\textsuperscript{2} \quad Yiyou Sun\textsuperscript{2} \quad Yi Zhu\textsuperscript{1\dag}\\[5pt]
\normalsize\textsuperscript{1}Prana Labs \qquad \textsuperscript{2}University of California, Berkeley\\[5pt]
\normalsize
\href{https://pranalabs.github.io/3DSceneBench/}{Project Page}\qquad
\href{https://github.com/PranaLabs/3DSceneBench}{GitHub}\qquad
\href{https://hub.harborframework.com/datasets/pranalabs-ai-team/3dscenebench-mini}{Datasets}%
}

\begin{document}
\twocolumn[{%
\renewcommand\twocolumn[1][]{#1}%
\maketitle
\begin{center}
\includegraphics[height=0.2575\textwidth]{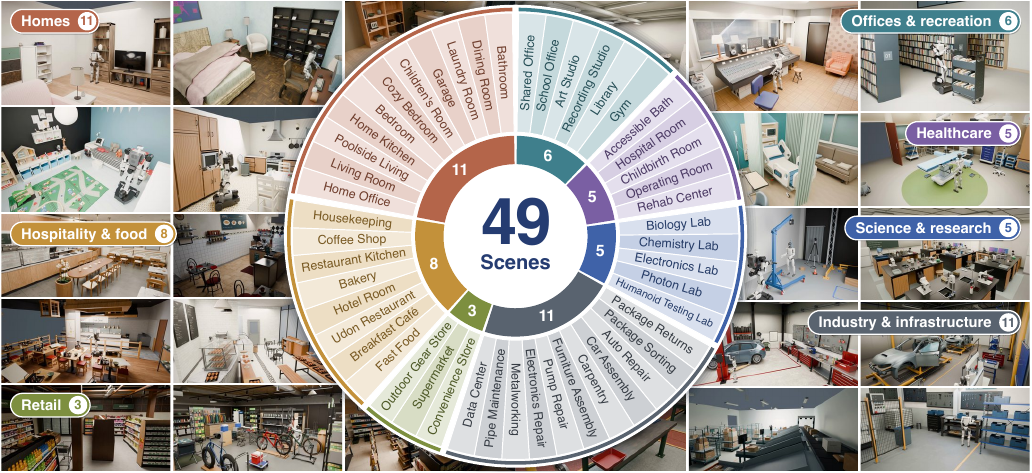}\hfill
\includegraphics[height=0.2575\textwidth]{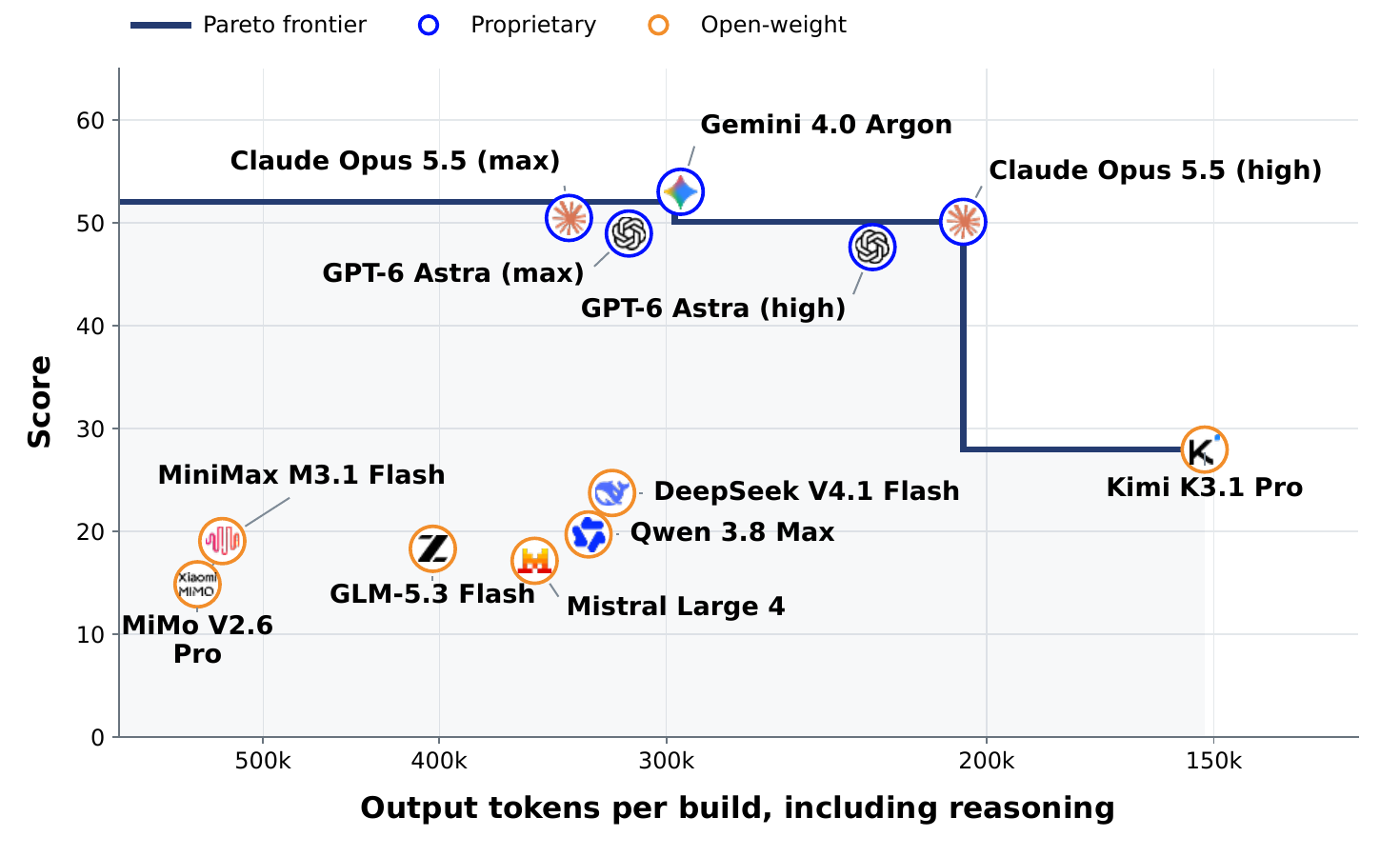}
\captionof{figure}{\textbf{\ours{} evaluates whether coding agents can build one functional 3D world that supports all the activities of a room.}
Left: 49 whole-room scenes across seven categories, with 14{,}219 objects and 471 public tasks.
Right: the score (mean of geometry and functionality) against output tokens per build, for ten models in 12 configurations. Blue marks proprietary models and orange marks open-weight models. The token axis decreases to the right, so the line marks the Pareto frontier of a higher score at lower token use.}
\label{fig:teaser}
\end{center}

}]

{\renewcommand{\thefootnote}{}\footnotetext{\raggedright\hspace*{-1.8em}\textsuperscript{*}Equal contribution, listed in random order.\\
\textsuperscript{\dag}Corresponding author and project lead: \href{mailto:yi@pranalab.ai}{yi@pranalab.ai}}}

\addtocontents{toc}{\protect\setcounter{tocdepth}{-1}}
\begin{abstract}
Can coding agents build one simulated world that supports a scene's many activities? Existing benchmarks often assess appearance or how well a scene reproduces one event. We introduce \ours{}, whose hidden tests act on one submitted world, from single physical interactions to multistage tasks, and compare each outcome with the one in a human-verified reference world. The benchmark covers 49 whole-room scenes in seven categories, with 14{,}219 objects, 471 public tasks, and 36{,}871 object tests. Across ten models, the top  performers reach 79.3 on appearance and 62.1 on geometry, but only 42.1 on functionality, and the leading agents complete about a quarter of their tasks in full. About half of what they lose comes from tests that find no object to act on, mostly because the object was never built, and the objects they do build often work in one way and fail in another. 
Progress should be measured by how reliably one world supports its activities without rebuilding, a prerequisite for training and evaluating policies in it.
\end{abstract}
\section{Introduction}
\label{sec:intro}

For decades, people have wanted to recreate the world we live in inside a simulation, where digital beings perceive, explore, and act, and where intelligence can grow through experience as ours does. Interactive simulated environments bring this goal closer. They have become a vital ground for embodied intelligence, where agents learn from everyday activities and are evaluated under controlled and repeatable conditions~\cite{behavior1k,robocasa}.

Recent advances in multimodal coding agents open a practical route to building such environments automatically. Coding agents assemble scene assets, specify physical properties, and refine spatial arrangements, using rendering and simulation to inspect and revise what they have built~\cite{scenesmith,neoworld3,literealityagent}. World construction thus becomes an iterative and programmable process, which raises a question: \textit{what makes a construction successful?} Existing benchmarks answer this in part. Visual and geometric correspondence establishes what a scene contains and how it is arranged~\cite{3dcodebench,blendergym,code4scene}, and reproducing an observed or described event gives evidence about its dynamics~\cite{4dcodebench,physcodebench,physcodegym,video2world}. Each target covers one aspect, but whether the scene works across its objects, mechanisms, and activities remains open.

A real kitchen was never built for a single task. Its cabinets, appliances, containers, and work surfaces serve many activities, and each activity relies on a different combination of them. A world that opens one cabinet correctly can leave the rest of the kitchen unusable, and a world that supports one activity may not support the next. Two properties therefore matter. \emph{Functionality} asks whether the objects, mechanisms, and physical relationships of a scene work as intended, alone and together. \emph{Versatility} asks whether one constructed world supports different activities without being rebuilt. What is missing is a systematic examination of the constructed world itself rather than of selected visual or behavioral successes. This leads to our central question: \emph{can coding agents build worlds that are functional and versatile across the activities they are meant to support?}

In this work, we introduce \ours{} to answer this question. For each scene we author a \emph{reference world}, a simulated room whose objects, mechanisms, and physical properties are verified by human so that every test has a controlled outcome. A coding agent receives posed pictures rendered from it and descriptions of the tasks, and it writes, renders, simulates, and revises a world of its own in code before submitting one finished version. Hidden tests then act on the submitted world, from single physical interactions to multistage tasks, and compare each outcome with the outcome of the same test in the reference world. From these comparisons we report appearance (\sA), geometry (\sG), and functionality (\sF), which separate what a world looks like, how accurately it is built, and what it can do. Our contributions are:
\begin{itemize}
\item \textbf{An executable protocol for whole-world evaluation.} Every test acts on the same submitted world, so an agent scores well only by building one world that serves all the uses of its room, rather than a world that fits a single task. 
\item \textbf{A diverse and demanding benchmark.} \ours{} covers 49 whole-room scenes across seven categories (\cref{fig:teaser}), from homes and restaurants to laboratories and industrial sites, with 14{,}219 objects, 471 public tasks, and 36{,}871 admitted object tests. We also release 3DSceneBench-mini, seven complete rooms, one per category, which tracks the full benchmark at about one seventh of the cost.
\item \textbf{A large-scale evaluation and diagnosis.} Across 1,764 builds from ten models in 12 configurations, the highest functionality score is 42.1 and the highest full-task completion rate is 28.6\%. We identify missing or unmatched objects, checks against agents’ own specifications, and failures across different uses as recurring limitations. Experiments with additional room specifications and corrected physical parameters help explain these failures.
\end{itemize}
\setcounter{dbltopnumber}{2}
\renewcommand{\topfraction}{0.85}\renewcommand{\bottomfraction}{0.6}\renewcommand{\textfraction}{0.05}
\renewcommand{\floatpagefraction}{0.75}\renewcommand{\dbltopfraction}{0.9}\renewcommand{\dblfloatpagefraction}{0.75}
\setcounter{topnumber}{3}\setcounter{bottomnumber}{2}\setcounter{totalnumber}{5}
\setlength{\textfloatsep}{8pt plus 2pt minus 2pt}\setlength{\dbltextfloatsep}{8pt plus 2pt minus 2pt}
\setlength{\floatsep}{6pt plus 2pt minus 2pt}\setlength{\dblfloatsep}{6pt plus 2pt minus 2pt}\setlength{\intextsep}{6pt plus 2pt minus 2pt}
\captionsetup[figure]{skip=3pt}\captionsetup[table]{skip=3pt}
% ==================== Preamble ====================
\definecolor{RWBlue}{HTML}{25476A}
\definecolor{RWRow}{HTML}{F0F3F7}

% Empty / half / full circles
\DeclareRobustCommand{\rwNone}{%
  \tikz[baseline=-0.55ex]{%
    \draw[RWBlue,line width=0.55pt]
      (0,0) circle[radius=1mm];%
  }%
}

\DeclareRobustCommand{\rwPartial}{%
  \tikz[baseline=-0.55ex]{%
    \fill[RWBlue]
      (0,0) -- (0,-1mm)
      arc[start angle=-90,end angle=90,radius=1mm]
      -- cycle;
    \draw[RWBlue,line width=0.55pt]
      (0,0) circle[radius=1mm];%
  }%
}

\DeclareRobustCommand{\rwFull}{%
  \tikz[baseline=-0.55ex]{%
    \filldraw[RWBlue,line width=0.55pt]
      (0,0) circle[radius=1mm];%
  }%
}

% Appearance / Geometry, marked separately
\DeclareRobustCommand{\rwAG}[2]{%
  #1\,/\,#2%
}

% ==================== Table ====================
\begin{table}[t]
  \centering
    \caption{
    \textbf{\ours{} evaluates both the functionality and the versatility of a built world.}
    Scope is one object (Object), a small scene around one edit, event, or task (Local), or a whole environment (Env).
    \sA/\sG marks appearance and geometry evaluation.
    \emph{Unseen interactions} test responses to actions the inputs never show.
    \emph{Diverse tasks} evaluate distinct tasks in one world without rebuilding.
    Circles mark full (\rwFull), partial (\rwPartial), or no (\rwNone) coverage.
  }
  \label{tab:related}

  \footnotesize
  \setlength{\tabcolsep}{2pt}
  \renewcommand{\arraystretch}{1.08}

  \begin{adjustbox}{max width=\columnwidth}
    \begin{tabular}{@{}lllccc@{}}
      \toprule
      Benchmark &
      Input &
      Scope &
      \sA/\sG &
      \shortstack{Unseen\\interactions} &
      \shortstack{Diverse\\tasks} \\
      \midrule
      3DCodeBench~\cite{3dcodebench}
        & Image/Text  & Object & \rwAG{\rwFull}{\rwFull}    & \rwNone    & \rwNone \\
      BlenderGym~\cite{blendergym}
        & Image       & Local  & \rwAG{\rwFull}{\rwFull}    & \rwNone    & \rwNone \\
      Code4Scene~\cite{code4scene}
        & Image/Text  & Env    & \rwAG{\rwFull}{\rwFull}    & \rwNone    & \rwNone \\
      SceneActBench~\cite{sceneactbench}
        & Image/Video & Env    & \rwAG{\rwNone}{\rwFull}    & \rwNone    & \rwNone \\
      BVB~\cite{blendervideobench}
        & Video       & Env    & \rwAG{\rwFull}{\rwPartial} & \rwNone    & \rwNone \\
      4DCodeBench~\cite{4dcodebench}
        & Video       & Local  & \rwAG{\rwFull}{\rwFull}    & \rwNone    & \rwNone \\
      PhysCodeBench~\cite{physcodebench}
        & Text        & Local  & \rwAG{\rwFull}{\rwNone}    & \rwNone    & \rwNone \\
      PhysCodeGym~\cite{physcodegym}
        & Video       & Local  & \rwAG{\rwFull}{\rwNone}    & \rwFull    & \rwNone \\
      WorldCoder-Bench~\cite{worldcoderbench}
        & Text        & Local  & \rwAG{\rwPartial}{\rwNone} & \rwPartial & \rwNone \\
      Video2World~\cite{video2world}
        & Video       & Local  & \rwAG{\rwPartial}{\rwFull} & \rwPartial & \rwNone \\
      \midrule
      \rowcolor{RWRow}
      \textbf{\ours}
        & Image/Text  & Env    & \rwAG{\rwFull}{\rwFull}    & \rwFull    & \rwFull \\
      \bottomrule
    \end{tabular}
  \end{adjustbox}
\end{table}

\section{Related work}
\label{sec:related}

\noindent \textbf{Building interactive 3D worlds.}
An interactive 3D world must specify not only what a scene looks like but also how its objects are separated, supported, and articulated, and how they respond to actions. Methods that build such worlds follow two branches.
\emph{Scene generation} synthesizes new scenes from text or rules and is judged by plausibility rather than by agreement with a particular scene. Early generators sample layouts procedurally or from learned priors~\cite{procthor,infinigenindoors,atiss,diffuscene}. Later work makes generated scenes simulation-ready by guiding layouts with collision and reachability constraints~\cite{physcene} or by using language models to plan object placement and physical relations~\cite{holodeck,layoutvlm,physcensis}.
\emph{Scene reconstruction} recovers a specific scene from images, video, or scans, and must therefore agree with the observations. Reconstruction has progressed from recovering object shapes and layout~\cite{midi,gen3dsr,sam3dobjects} to enforcing stable support and contact~\cite{holoscene,phiscene,simuscene}, recovering joints and movable parts~\cite{urdformer,drawer,react3d}, and estimating mass, friction, and other material properties~\cite{nerf2physics,gaussianproperty,physvggt}.
Across both branches, a growing number of methods use language-model agents that write the world as an executable program and refine it with rendering and simulation feedback~\cite{scenecraft,scenesmith,articulateanything,neoworld3,literealityagent,codimrecon}. \ours{} evaluates how well general-purpose coding agents build functional and versatile worlds in this way.

\noindent \textbf{Evaluating built worlds.}
Benchmarks for code-built 3D content differ in the evidence they use to judge the result. \emph{Static correspondence} compares the built artifact with a target without acting on it: 3DCodeBench~\cite{3dcodebench} and BlenderGym~\cite{blendergym} evaluate objects and graphics edits, while Code4Scene~\cite{code4scene}, SceneActBench~\cite{sceneactbench}, BVB~\cite{blendervideobench}, and LEGO-Bench~\cite{legoanythingandlegobench} evaluate scenes by appearance, geometry, task fulfillment, or static physical validity. \emph{Executed behavior} runs the built world and compares what happens with an observed event or a specified behavior. 4DCodeBench~\cite{4dcodebench}, VisPhyWorld~\cite{visphyworld}, and PhysCodeBench~\cite{physcodebench} compare simulated motion with an observed or described event, and PhysCodeGym~\cite{physcodegym} additionally applies counterfactual interventions to that event. WorldCoder-Bench~\cite{worldcoderbench} probes browser-based worlds against hidden behavioral contracts, and Video2World~\cite{video2world} runs a demonstrated task with agent-written controls.
In each of these protocols, the instance specifies what the world must reproduce: a target, an observed event, or a prescribed behavior.
\ours{} differs in two respects. First, fixed executors run object tests and multistage tasks in one submitted world and in a hidden reference world, so the same world is tested on many uses, including interactions that its inputs never show. Second, \ours{} evaluates each world at every level, from appearance and geometry to object behavior and complete multistage tasks. \Cref{tab:related} summarizes these differences.

\section{Building 3DSceneBench}
\label{sec:design}

\begin{figure*}[t]
  \centering
  \input{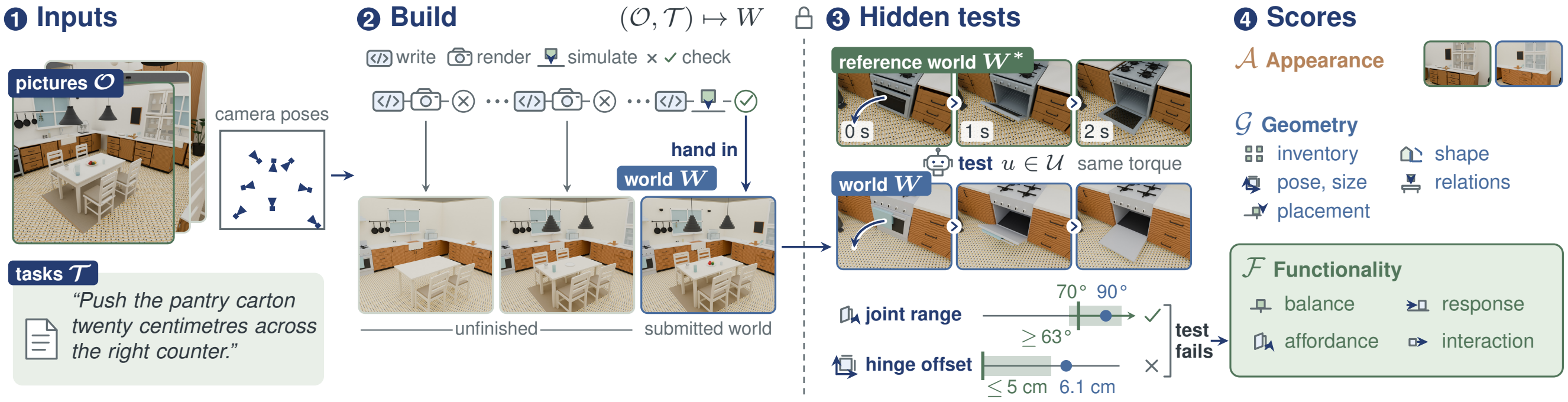}
  \caption{\textbf{Evaluation pipeline.}
  \textbf{(1)~Inputs.} A coding agent receives posed pictures $\mathcal O$ rendered from the reference world $W^*$ and public tasks $\mathcal T$.
  \textbf{(2)~Build.} It writes its world $W$ as code, renders, simulates, and checks it repeatedly within a fixed budget, and then submits one world. 
  \textbf{(3)~Hidden tests.} The grader keeps $W^*$ and all tests $\mathcal U$ hidden, from object tests to the checks of every task. A fixed executor runs each test in both $W^*$ and $W$ and compares the outcomes within tolerances set on $W^*$.
  \textbf{(4)~Scores.} The grader reports appearance \sA, geometry \sG, and functionality \sF. Functionality is the primary score used to rank coding agents.}
  \label{fig:pipeline}
\end{figure*}

\ours{} evaluates whether coding agents can build functional and versatile 3D worlds from visual observations and task instructions.
To evaluate these capabilities, we construct a reference world and its tests for each scene (\cref{sec:benchmark}), define the protocol under which agents build and submit one world (\cref{sec:protocol}), and evaluate that world for appearance, geometry, and functionality (\cref{sec:metrics}).
\Cref{fig:pipeline} summarizes the benchmark workflow.

% Native two-column print width; all type remains unscaled.

\subsection{Reference worlds and tests}
\label{sec:benchmark}

Evaluating a world across diverse physical uses requires controlled reference outcomes. Images and videos provide evidence of appearance, layout, and recorded interactions, but do not by themselves specify responses to new actions. We therefore construct a simulated \emph{reference world} $W^*$ for each benchmark instance. It specifies the objects, their geometry and appearance, physical properties, spatial relations, articulation constraints, and initial state, allowing us to inspect the scene and repeat physical tests under controlled conditions. More details are in \cref{app:worlds}.

\noindent \textbf{Authoring the reference world.}
A loop of three agents builds each reference world under human supervision. A \emph{planner} inspects reference images or panorama views, proposes an inventory of objects and their intended uses, and decides what to build or revise next. A \emph{builder} implements the plan. It retrieves or procedurally constructs assets, assembles them into a room, writes the tasks as executable code, and fixes execution failures. A \emph{critic} checks each result against the written requirements, the reference images, and simulation feedback, including rest stability and articulated motion, and returns its findings to the planner. Each asset is built to be used as well as seen. Movable objects are separate bodies, doors and drawers have joints with travel limits, and containers are hollow so that objects can be placed inside. The loop proceeds through the inventory, the assets, the assembled room, and the tasks. Each stage advances only after the critic and a human author accept it, and the critic checks the whole room again after the tasks are added, because task-related fixes can break objects that were accepted earlier.

\noindent \textbf{Creating the tests.}
The authored activities yield public task descriptions $\mathcal T$. Their executable checks, together with object tests and additional unannounced task instances, form a private test set $\mathcal U$. Calibration runs each candidate test on $W^*$ and freezes its action, reference outcome, and acceptance criterion. Because observations do not uniquely determine mass or friction, tests assess behavior within tolerances rather than require exact parameter recovery. Admission keeps a test only if its reference outcome stays within tolerance when object positions are slightly perturbed, and scores it only if the outcome also holds when mass and friction vary over plausible ranges. For tasks with custom checks, we also create deliberately broken versions of $W^*$, and the check must fail on each of them. This shows that the check detects errors rather than passing any world. Before release, submitting $W^*$ itself must score 100 within numerical tolerances, which confirms that the reference world, the tests, and the grader agree.

\noindent\textbf{Trusting the reference.}
The agent loop performs the construction, but on its own it does not produce a reliable reference world. We therefore steer it throughout construction by writing direct feedback, supplying additional reference images, and extending the asset libraries or tools when needed. Three human experts then review each room independently, compare their notes, and accept the room only after all findings are resolved. Each reference world thus receives more information, budget, and human guidance than an evaluated agent.

\noindent \textbf{Scene coverage.}
The resulting benchmark covers 49 scenes across seven categories: homes, hospitality and food service, retail, offices and recreation, healthcare and assisted living, science and research, and industry and infrastructure. The scenes contain 14{,}219 objects in total, 290 per scene on average, and 471 public tasks. These settings encompass diverse physical interactions: articulated mechanisms support opening and pressing, containers support holding and carrying, and fluids, soft bodies, and cloth introduce pouring and deformation. Rigid behavior is evaluated in MuJoCo~\cite{mujoco}, while non-rigid behavior is evaluated in Genesis~\cite{genesis2026genesisworld, Genesis}. 

\begin{table*}[t]
  \centering
   \caption{%
    \textbf{Main results on \ours{} (\obs{} setting).}
    Each value averages three builds of each of the 49 scenes, and rows are sorted by \sF.
    \sA, \sG, and \sF{} are 0--100 scores computed from the measurements in their group.
    Full is the share of tasks completed in full and is reported but not scored.
    Valid is the share of builds that load and pass the simulation gate (scoring of invalid builds in \cref{sec:metrics}).
    Shading runs from light (worst) to dark (best) within each column.
    \textbf{Bold} and \underline{underline} mark the best and second-best values, excluding Valid.
  }
  
  \begingroup
  \fontsize{7.2}{8.4}\selectfont

  % -------------------- Palette and layout --------------------
  \definecolor{tA}{HTML}{B5835A}
  \definecolor{tG}{HTML}{486C9E}
  \definecolor{tF}{HTML}{52765B}
  \definecolor{tNavy}{HTML}{253C71}
  \definecolor{tInk}{HTML}{303940}

  \renewcommand{\pv}[1]{{\color{tInk}#1}}
  \newcolumntype{N}{w{c}{0.59cm}}
  \newcolumntype{S}{w{c}{0.90cm}}
  \setlength{\tabcolsep}{1.1pt}
  \renewcommand{\arraystretch}{1.12}

  % -------------------- Formatting helpers --------------------
  % Metric cell: shade (4--36), value.
  \newcommand{\mtA}[2]{\cellcolor{tA!#1}\pv{#2}}
  \newcommand{\mtG}[2]{\cellcolor{tG!#1}\pv{#2}}
  \newcommand{\mtF}[2]{\cellcolor{tF!#1}\pv{#2}}

  \newcommand{\mtHead}[1]{%
    {\fontsize{6}{7}\selectfont #1}%
  }
  \newcommand{\mtAgent}[2]{%
    \textcolor[HTML]{#1}{\rule{2pt}{6pt}}\ #2%
  }
  % Score cell: family color, shade (4--36), formatted value.
  \newcommand{\mtScore}[3]{%
    \cellcolor{#1!#2}%
    {\fontsize{8.6}{9.4}\selectfont\pv{#3}}%
  }

  \begin{tabular}{@{}l@{\hspace{3pt}}c@{\hspace{4pt}}*{14}{N}*{3}{S}*{3}{N}@{}}
    \toprule

    % -------------------- Column groups --------------------
      & & \multicolumn{2}{c}{\makebox[0pt]{\color{tA}Appearance}}
          & \multicolumn{7}{c}{\color{tG}Geometry}
          & \multicolumn{5}{c}{\color{tF}Functionality}
          & \multicolumn{3}{c}{Scores}
          & \multicolumn{3}{c}{Per build} \\

    \arrayrulecolor{tNavy}
    \cmidrule(lr){3-4}
    \cmidrule(lr){5-11}
    \cmidrule(lr){12-16}
    \cmidrule(lr){17-19}
    \cmidrule(l){20-22}
    \arrayrulecolor{black}

    % -------------------- Metric names --------------------
    Agent & Effort
      & \mtHead{SigLIP} & \mtHead{DINO}
      & \mtHead{Invent.} & \mtHead{Shape}
      & \multicolumn{3}{c}{\mtHead{Pose and size}}
      & \mtHead{Relat.} & \mtHead{Place.}
      & \mtHead{Bal.} & \mtHead{Resp.} & \mtHead{Afford.}
      & \mtHead{Inter.} & \mtHead{Full}
      & {\fontsize{8.6}{9.4}\selectfont\bfseries\color{tA}\sA}
      & {\fontsize{8.6}{9.4}\selectfont\bfseries\color{tG}\sG}
      & {\fontsize{8.6}{9.4}\selectfont\bfseries\color{tF}\sF}
      & \mtHead{Valid} & \mtHead{Time} & \mtHead{Cost} \\

    \arrayrulecolor{tG!60}
    \cmidrule(lr){7-9}
    \arrayrulecolor{black}

    % -------------------- Units and directions --------------------
      & & cos$\uparrow$ & cos$\uparrow$
          & F1\%$\uparrow$ & F\%$\uparrow$
          & \%$\uparrow$ & cm$\downarrow$ & \mtHead{ratio}$\downarrow$
          & \%$\uparrow$ & \%$\uparrow$
          & \%$\uparrow$ & \%$\uparrow$ & \%$\uparrow$
          & \%$\uparrow$ & \%$\uparrow$
          & pts$\uparrow$ & pts$\uparrow$ & pts$\uparrow$
          & \%$\uparrow$ & min$\downarrow$ & \$$\downarrow$ \\
    \midrule

    % Data order within every row:
    %   Appearance:    SigLIP, DINO
    %   Geometry:      Inventory, Shape, Pose success, Distance, Ratio, Relations, Placement
    %   Functionality: Balance, Response, Affordance, Interaction, Full
    %   Scores:        A, G, F
    %   Per build:     Valid, Time, Cost

    % -------------------- Claude Opus 5.5 / high --------------------
    \mtAgent{52765B}{Claude Opus 5.5} & high
      & \mtA{32}{0.93} & \mtA{30}{0.79} % Appearance: SigLIP, DINO
      & \mtG{32}{70.4} & \mtG{34}{67.7} % Geometry: Inventory, Shape
      & \mtG{30}{39.8} & \mtG{34}{9.7} & \mtG{36}{\underline{1.29}} % Geometry: Pose success, Distance, Ratio
      & \mtG{33}{51.6} & \mtG{36}{\underline{61.2}} % Geometry: Relations, Placement
      & \mtF{35}{\underline{58.0}} & \mtF{33}{\underline{40.3}} & \mtF{35}{37.0} % Functionality: Balance, Response, Affordance
      & \mtF{35}{\underline{33.1}} & \mtF{34}{\underline{26.6}} % Functionality: Interaction, Full
      & \mtScore{tA}{29}{69.5} % Score: A
      & \mtScore{tG}{33}{\underline{58.1}} % Score: G
      & \mtScore{tF}{36}{\textbf{42.1}} % Score: F
      & \pv{100} & \pv{\underline{86}} & \pv{14} \\ % Per build: Valid, Time, Cost

    % -------------------- Claude Opus 5.5 / max --------------------
    \mtAgent{52765B}{Claude Opus 5.5} & max
      & \mtA{32}{0.93} & \mtA{30}{0.79} % Appearance: SigLIP, DINO
      & \mtG{32}{\underline{70.9}} & \mtG{35}{68.4} % Geometry: Inventory, Shape
      & \mtG{30}{39.6} & \mtG{34}{\underline{9.2}} & \mtG{36}{1.29} % Geometry: Pose success, Distance, Ratio
      & \mtG{32}{50.1} & \mtG{35}{59.6} % Geometry: Relations, Placement
      & \mtF{34}{57.6} & \mtF{33}{39.5} & \mtF{35}{\underline{37.3}} % Functionality: Balance, Response, Affordance
      & \mtF{36}{\textbf{33.9}} & \mtF{36}{\textbf{28.6}} % Functionality: Interaction, Full
      & \mtScore{tA}{29}{70.5} % Score: A
      & \mtScore{tG}{32}{57.7} % Score: G
      & \mtScore{tF}{36}{\underline{42.1}} % Score: F
      & \pv{100} & \pv{123} & \pv{24} \\ % Per build: Valid, Time, Cost

    % -------------------- Gemini 4.0 Argon / high --------------------
    \mtAgent{5E7385}{Gemini 4.0 Argon} & high
      & \mtA{30}{0.92} & \mtA{28}{0.77} % Appearance: SigLIP, DINO
      & \mtG{36}{\textbf{76.0}} & \mtG{35}{68.2} % Geometry: Inventory, Shape
      & \mtG{36}{\textbf{48.4}} & \mtG{36}{\textbf{7.4}} & \mtG{36}{\textbf{1.28}} % Geometry: Pose success, Distance, Ratio
      & \mtG{36}{\textbf{56.6}} & \mtG{36}{\textbf{61.5}} % Geometry: Relations, Placement
      & \mtF{36}{\textbf{59.8}} & \mtF{33}{39.4} & \mtF{36}{\textbf{38.1}} % Functionality: Balance, Response, Affordance
      & \mtF{32}{30.5} & \mtF{31}{24.6} % Functionality: Interaction, Full
      & \mtScore{tA}{27}{66.7} % Score: A
      & \mtScore{tG}{36}{\textbf{62.1}} % Score: G
      & \mtScore{tF}{36}{42.0} % Score: F
      & \pv{100} & \pv{116} & \pv{9.9} \\ % Per build: Valid, Time, Cost

    % -------------------- GPT-6 Astra / max --------------------
    \mtAgent{486C9E}{GPT-6 Astra} & max
      & \mtA{36}{\textbf{0.95}} & \mtA{36}{\textbf{0.85}} % Appearance: SigLIP, DINO
      & \mtG{31}{69.5} & \mtG{36}{\textbf{69.3}} % Geometry: Inventory, Shape
      & \mtG{31}{\underline{41.1}} & \mtG{34}{9.9} & \mtG{35}{1.31} % Geometry: Pose success, Distance, Ratio
      & \mtG{34}{\underline{54.2}} & \mtG{32}{56.3} % Geometry: Relations, Placement
      & \mtF{33}{55.4} & \mtF{36}{\textbf{43.2}} & \mtF{33}{35.7} % Functionality: Balance, Response, Affordance
      & \mtF{32}{30.1} & \mtF{30}{23.5} % Functionality: Interaction, Full
      & \mtScore{tA}{36}{\textbf{79.3}} % Score: A
      & \mtScore{tG}{33}{58.0} % Score: G
      & \mtScore{tF}{35}{41.1} % Score: F
      & \pv{99} & \pv{126} & \pv{50} \\ % Per build: Valid, Time, Cost

    % -------------------- GPT-6 Astra / high --------------------
    \mtAgent{486C9E}{GPT-6 Astra} & high
      & \mtA{34}{\underline{0.94}} & \mtA{35}{\underline{0.84}} % Appearance: SigLIP, DINO
      & \mtG{29}{66.7} & \mtG{35}{\underline{68.8}} % Geometry: Inventory, Shape
      & \mtG{28}{37.1} & \mtG{32}{11.3} & \mtG{35}{1.31} % Geometry: Pose success, Distance, Ratio
      & \mtG{33}{52.1} & \mtG{31}{54.0} % Geometry: Relations, Placement
      & \mtF{31}{53.2} & \mtF{33}{39.9} & \mtF{32}{34.0} % Functionality: Balance, Response, Affordance
      & \mtF{33}{31.2} & \mtF{31}{24.2} % Functionality: Interaction, Full
      & \mtScore{tA}{33}{\underline{75.6}} % Score: A
      & \mtScore{tG}{31}{55.7} % Score: G
      & \mtScore{tF}{33}{39.6} % Score: F
      & \pv{98} & \pv{96} & \pv{36} \\ % Per build: Valid, Time, Cost

    % -------------------- Kimi K3.1 Pro / high --------------------
    \mtAgent{687C8D}{Kimi K3.1 Pro} & high
      & \mtA{25}{0.90} & \mtA{19}{0.69} % Appearance: SigLIP, DINO
      & \mtG{13}{47.0} & \mtG{24}{59.7} % Geometry: Inventory, Shape
      & \mtG{8}{8.5} & \mtG{18}{27.0} & \mtG{30}{1.43} % Geometry: Pose success, Distance, Ratio
      & \mtG{16}{26.5} & \mtG{16}{33.4} % Geometry: Relations, Placement
      & \mtF{16}{33.0} & \mtF{14}{18.5} & \mtF{13}{16.1} % Functionality: Balance, Response, Affordance
      & \mtF{15}{16.1} & \mtF{16}{12.3} % Functionality: Interaction, Full
      & \mtScore{tA}{18}{55.3} % Score: A
      & \mtScore{tG}{14}{35.0} % Score: G
      & \mtScore{tF}{14}{20.9} % Score: F
      & \pv{100} & \pv{91} & \pv{5.5} \\ % Per build: Valid, Time, Cost

    % -------------------- DeepSeek V4.1 Flash / high --------------------
    \mtAgent{94A3AF}{DeepSeek V4.1 Flash} & high
      & \mtA{21}{0.88} & \mtA{10}{0.60} % Appearance: SigLIP, DINO
      & \mtG{11}{43.9} & \mtG{15}{52.4} % Geometry: Inventory, Shape
      & \mtG{5}{4.4} & \mtG{4}{41.8} & \mtG{4}{2.02} % Geometry: Pose success, Distance, Ratio
      & \mtG{11}{19.0} & \mtG{10}{25.4} % Geometry: Relations, Placement
      & \mtF{13}{28.4} & \mtF{7}{10.9} & \mtF{7}{10.9} % Functionality: Balance, Response, Affordance
      & \mtF{20}{20.4} & \mtF{15}{11.8} % Functionality: Interaction, Full
      & \mtScore{tA}{11}{45.1} % Score: A
      & \mtScore{tG}{9}{29.1} % Score: G
      & \mtScore{tF}{11}{17.7} % Score: F
      & \pv{100} & \pv{89} & \pv{\textbf{0.22}} \\ % Per build: Valid, Time, Cost

    % -------------------- Qwen3.8 Max / high --------------------
    \mtAgent{7F90A0}{Qwen3.8 Max} & high
      & \mtA{13}{0.84} & \mtA{6}{0.56} % Appearance: SigLIP, DINO
      & \mtG{5}{36.5} & \mtG{16}{53.0} % Geometry: Inventory, Shape
      & \mtG{5}{3.2} & \mtG{8}{37.7} & \mtG{28}{1.46} % Geometry: Pose success, Distance, Ratio
      & \mtG{8}{15.0} & \mtG{8}{22.8} % Geometry: Relations, Placement
      & \mtF{8}{22.2} & \mtF{9}{12.5} & \mtF{5}{8.7} % Functionality: Balance, Response, Affordance
      & \mtF{8}{9.7} & \mtF{9}{6.8} % Functionality: Interaction, Full
      & \mtScore{tA}{6}{39.0} % Score: A
      & \mtScore{tG}{6}{26.1} % Score: G
      & \mtScore{tF}{6}{13.3} % Score: F
      & \pv{98} & \pv{107} & \pv{3.7} \\ % Per build: Valid, Time, Cost

    % -------------------- MiniMax M3.1 Flash / high --------------------
    \mtAgent{8193A1}{MiniMax M3.1 Flash} & high
      & \mtA{21}{0.88} & \mtA{11}{0.61} % Appearance: SigLIP, DINO
      & \mtG{6}{38.0} & \mtG{15}{52.7} % Geometry: Inventory, Shape
      & \mtG{5}{4.5} & \mtG{13}{32.6} & \mtG{25}{1.53} % Geometry: Pose success, Distance, Ratio
      & \mtG{4}{9.4} & \mtG{8}{21.8} % Geometry: Relations, Placement
      & \mtF{10}{24.3} & \mtF{7}{10.1} & \mtF{7}{10.2} % Functionality: Balance, Response, Affordance
      & \mtF{5}{7.2} & \mtF{5}{3.2} % Functionality: Interaction, Full
      & \mtScore{tA}{13}{48.2} % Score: A
      & \mtScore{tG}{5}{25.2} % Score: G
      & \mtScore{tF}{6}{12.9} % Score: F
      & \pv{100} & \pv{91} & \pv{0.95} \\ % Per build: Valid, Time, Cost

    % -------------------- GLM-5.3 Flash / high --------------------
    \mtAgent{BDC6CE}{GLM-5.3 Flash} & high
      & \mtA{4}{0.80} & \mtA{4}{0.54} % Appearance: SigLIP, DINO
      & \mtG{5}{36.0} & \mtG{7}{46.5} % Geometry: Inventory, Shape
      & \mtG{5}{4.3} & \mtG{11}{34.7} & \mtG{26}{1.51} % Geometry: Pose success, Distance, Ratio
      & \mtG{6}{12.7} & \mtG{6}{20.0} % Geometry: Relations, Placement
      & \mtF{8}{21.7} & \mtF{7}{10.4} & \mtF{4}{7.8} % Functionality: Balance, Response, Affordance
      & \mtF{10}{11.0} & \mtF{13}{9.6} % Functionality: Interaction, Full
      & \mtScore{tA}{5}{36.9} % Score: A
      & \mtScore{tG}{4}{23.9} % Score: G
      & \mtScore{tF}{6}{12.7} % Score: F
      & \pv{91} & \pv{129} & \pv{0.99} \\ % Per build: Valid, Time, Cost

    % -------------------- MiMo V2.6 Pro / high --------------------
    \mtAgent{8193A1}{MiMo V2.6 Pro} & high
      & \mtA{15}{0.85} & \mtA{8}{0.58} % Appearance: SigLIP, DINO
      & \mtG{4}{34.9} & \mtG{13}{51.3} % Geometry: Inventory, Shape
      & \mtG{4}{2.4} & \mtG{8}{37.6} & \mtG{26}{1.52} % Geometry: Pose success, Distance, Ratio
      & \mtG{6}{12.0} & \mtG{4}{16.6} % Geometry: Relations, Placement
      & \mtF{4}{16.7} & \mtF{4}{7.1} & \mtF{7}{10.7} % Functionality: Balance, Response, Affordance
      & \mtF{10}{11.7} & \mtF{11}{8.5} % Functionality: Interaction, Full
      & \mtScore{tA}{7}{40.0} % Score: A
      & \mtScore{tG}{4}{23.5} % Score: G
      & \mtScore{tF}{5}{11.6} % Score: F
      & \pv{100} & \pv{111} & \pv{\underline{0.66}} \\ % Per build: Valid, Time, Cost

    % -------------------- Mistral Large 4 / high --------------------
    \mtAgent{8193A1}{Mistral Large 4} & high
      & \mtA{13}{0.84} & \mtA{5}{0.55} % Appearance: SigLIP, DINO
      & \mtG{9}{41.2} & \mtG{4}{43.7} % Geometry: Inventory, Shape
      & \mtG{6}{5.1} & \mtG{16}{29.3} & \mtG{21}{1.63} % Geometry: Pose success, Distance, Ratio
      & \mtG{5}{10.4} & \mtG{8}{22.8} % Geometry: Relations, Placement
      & \mtF{9}{22.8} & \mtF{5}{8.1} & \mtF{4}{7.6} % Functionality: Balance, Response, Affordance
      & \mtF{4}{6.2} & \mtF{4}{2.6} % Functionality: Interaction, Full
      & \mtScore{tA}{4}{36.2} % Score: A
      & \mtScore{tG}{5}{24.7} % Score: G
      & \mtScore{tF}{4}{11.1} % Score: F
      & \pv{100} & \pv{\textbf{79}} & \pv{2.7} \\ % Per build: Valid, Time, Cost

    \bottomrule
  \end{tabular}
  \endgroup

  \label{tab:main}
\end{table*}

\subsection{Benchmark protocol}
\label{sec:protocol}\label{sec:task}

For each scene, every coding agent receives the same public inputs and builds a world $W$ within a common budget.

\noindent \textbf{Input settings.}
We define two input settings that share the reference world, tests, and grading.
The primary setting, \textit{L0 (observations only)}, provides 8 main views of the room and up to 16 detail views of objects and mechanisms that the main views miss, all rendered from $W^*$ with camera poses and intrinsics. It also provides the public tasks and descriptions of the object-test families. The diagnostic setting, \textit{L1 (observations plus specifications)}, additionally provides an object inventory, dimensions, joint travel, depth maps, and room-specific descriptions of what the tests check. Neither setting reveals mass, friction, the reference world, the hidden tasks, or the held-out evaluation cameras. We compare agents in L0 and use L1 only for analysis.

\noindent \textbf{Construction and submission.} Agents iteratively edit simulation code and assets using rendering, simulation, and measurement tools. They may compare their renders with the observations and test their own worlds, but cannot query the reference world's responses or obtain private benchmark scores. A public checker reports packaging, loading, and supported structural checks. Every run uses the same tools in an isolated container with no GPU and no network access beyond the model API. A run has 180 minutes, and its output, including reasoning, is capped at 10 million tokens. The agent then submits its saved world, a MuJoCo scene file with its assets, for grading. Each scene is packaged as a Harbor task, so a new agent runs a room with one command, and grading uses a private task twin that the agent never sees.

\subsection{Evaluation and metrics}
\label{sec:metrics}\label{sec:usability}\label{sec:readouts}

Given a submitted world $W$, the grader compares it with the reference world $W^*$ using held-out views, geometric measurements, and the frozen tests in $\mathcal U$. We report scores from three perspectives: appearance (\sA), geometry (\sG), and functionality (\sF). Individual measurements accompany each aggregate score. (\cref{app:scoring})

\noindent \textbf{One world across tests.} The grader first matches submitted objects one-to-one to reference objects by category, position, and size. Geometry is measured on the matched pairs, and every test acts on matched objects, so a test whose target is unmatched fails. The one exception is a task whose checks run their own code: it takes the nearest object of the same category as a stand-in, preferring one that is not matched to another reference object, and fails only when there is none. Each test applies one fixed action to its target objects and compares the outcome with the reference outcome within a tolerance. For example, a push test passes when the force that first moves a cup lies within a factor of two of the force that moves it in $W^*$. Object tests use scripted forces and motions, and tasks use scripted controllers with privileged object poses, including a simulated mobile manipulator. Because these executors are fixed, a failed test reflects the world rather than a controller. Each object test starts from the world as it rests after settling under gravity, while state carries across the stages of a task, and the same submitted world serves every test without task-specific rebuilding.

\noindent \textbf{Appearance.}
We render $W$ and $W^*$ in their initial states from held-out cameras under matched lighting. We compare paired renders with SigLIP-2~\cite{siglip2} and DINOv3~\cite{dinov3} cosine similarities, which measure semantic and visual agreement. Each similarity is averaged over cameras.

\noindent \textbf{Geometry.}
Geometry has five components. \textbf{Inventory} measures matched-object precision and recall. \textbf{Shape} measures surface F-score after removing position and scale. \textbf{Pose and size} measures center distance and the worst side-length ratio, and records whether both lie within tolerance. \textbf{Relations} checks required spatial relationships, including support. \textbf{Placement} checks whether objects are supported, free of excessive penetration, and inside the room.

\noindent \textbf{Functionality.}
Functionality comprises four levels. \textbf{Balance} checks settling, drift, physical validity, and edge support. \textbf{Response} checks reactions to applied actions, such as pushing a cup, tilting a bottle, or pressing a cushion. \textbf{Affordance} checks mechanisms, containment, grasping, and carrying contents. \textbf{Interaction} checks tasks stage by stage under fixed executors. Because the levels test the same objects in different ways, a world cannot pass one level by breaking another. For example, fixing every object in place fails the balance check that movable objects are free bodies, as well as every push, tilt, and carrying test on those objects.

\noindent \textbf{Scores.}
Each view is mapped to a 0--100 score. 
\sA averages the similarity scores, each rescaled so that the room's bare architecture scores 0 and an exact copy scores 100. 
\sG{} averages the scores of its five components, and missing reference objects remain in every denominator except that of shape, which averages over matched objects. 
\sF{} averages the scores of its four levels, which use two kinds of tests. Balance, response, and affordance use object tests. 
Interaction uses tasks, which are scored by stage. A task counts the stages completed before its first failure.
We also report \emph{Full}, the share of tasks completed in full.
A world that cannot load scores zero on all three views. A world that fails the simulation gate, which checks for valid physical parameters and stable simulation, fails its object tests and the tasks carried out by the grader's executors, while tasks with their own checks and the tests of non-rigid objects still run. 
Other failures follow the rules of each test family.

\section{Main results}
\label{sec:results}\label{sec:experiments}\label{sec:implementation}\label{sec:validity}\label{sec:validity-method}\label{sec:results-variance}
\label{fig:reuse}\label{fig:stages}

\subsection{Setup}\label{sec:setup}
We evaluate ten frontier models in three coding harnesses. Claude Opus 5.5~\cite{claudeopus55} runs in Claude Code~\cite{claudecode}, and GPT-6 Astra~\cite{gpt6astra} runs in Codex~\cite{codexcli}. The other eight models run in OpenCode~\cite{opencode}: Gemini 4.0 Argon~\cite{gemini4argon}, Kimi K3.1 Pro~\cite{kimik31pro}, DeepSeek V4.1 Flash~\cite{deepseekv41flash}, Qwen3.8 Max~\cite{qwen38}, MiniMax M3.1 Flash~\cite{minimaxm31}, GLM-5.3 Flash~\cite{glm53flash}, MiMo V2.6 Pro~\cite{mimov26pro}, and Mistral Large 4~\cite{mistrallarge4}. All agents run at high reasoning effort, and Opus and Astra also run at max effort, giving 12 configurations. Each configuration builds every scene three times in the \obs{} setting under the protocol of \cref{sec:protocol}, for 1{,}764 builds in total. To reduce run-to-run variation, we average the three builds of each scene and then average over the 49 scenes. Instructions and harness details can be seen in \cref{app:protocol}.

\subsection{Appearance and geometry}\label{sec:results-use}\label{sec:results-I1}\label{sec:results-levels}
\sA measures how closely a world looks like the reference world, and \sG measures how well it reproduces the reference objects and their layout. As seen in \cref{tab:main}, no single agent leads both. Astra at max effort builds the worlds that look most like the reference (\sA 79.3), while Gemini has the highest \sG (62.1) and leads six of the seven geometry measures.

Opus, Gemini, and Astra lead the seven open-weight models on both scores, and the gap lies more in layout than in look. For example, at high effort, Kimi and Astra reach similar SigLIP-2 similarities (0.90 and 0.94). However, Kimi's pose-and-size score is only 8.5, against 37.1 for Astra, and Kimi's inventory score is 47.0, against 66.7 for Astra.

\subsection{Functionality}\label{sec:results-reuse}\label{sec:results-gf}\label{sec:results-stages}

\sF measures whether the objects and mechanisms of a world respond to physical interactions, and whether the same world supports many different uses. It averages four levels that ask progressively more of the world. As seen in \cref{tab:main}, balance is the highest level in every configuration, while response, affordance, and interaction remain lower. For Opus at high effort, balance reaches 58.0, while the other three levels lie between 33.1 and 40.3. Objects that rest stably can still fail when pushed, opened, or used in a task, and even the best configuration loses more than half of the functionality points.

Opus, Gemini, and Astra are nearly tied on \sF. Their best configurations lie within one point of each other (Opus 42.1, Gemini 42.0, Astra 41.1), but their strengths differ by level. Gemini leads balance and affordance, Astra leads response, and Opus leads interaction. The open-weight models fall much further behind. At high effort, for example, Kimi reaches an \sF of 20.9, about half of Astra's 39.6.

In addition, a better look does not bring better function. Astra at max effort scores 12.6 points higher than Gemini on \sA, yet 0.9 points lower on \sF. Geometry is closer to functionality, because every test acts on matched objects and fails when its target is unmatched. The open-weight models recover fewer reference objects, so many of their tests have no object to act on.

Finally, complete tasks are the hardest. Each stage of a task continues from the state that the previous stage left, so a task succeeds only if the world supports every use in sequence. Even Opus at max effort, the best configuration on tasks, completes only 28.6\% of its tasks in full. Its interaction score, the share of task stages completed, is 33.9.

\begin{figure}[t]
\centering
\includegraphics[width=\columnwidth]{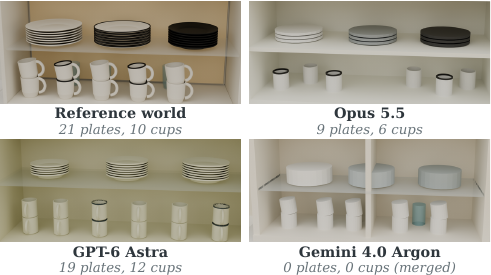}
\caption{\textbf{Agents leave rooms incomplete.} Two shelves of the dish hutch in the Home Kitchen, with the number of plates and cups that each world contains as separate objects.}
\label{fig:use}\label{fig:losses}\label{fig:building}
\end{figure}
\section{Discussion}
\label{sec:discussion}\label{fig:results}\label{fig:gf}

\subsection{Validity, time, and cost}\label{sec:results-resources}
In \cref{tab:main}, 8 of the 12 configurations deliver a valid world in every build, and the others do so in most builds. The differences in the scores therefore come mainly from the worlds that agents build, not from failed builds.

Cost varies far more than time. Build times range from 79 to 129 minutes, all within the 180-minute budget, while costs at list prices range from \$0.22 to \$50 per build. Gemini offers the best balance of functionality and cost. It nearly ties for the highest \sF at \$9.9 per build, less than Opus (\$14) and Astra (\$36) at high effort. Opus at high effort is the fastest of the leading three, at 86 minutes per build, and DeepSeek is the cheapest configuration, at \$0.22 per build. The open-weight models cost much less in general, but they also reach a much lower \sF. 

Given the cost of a full evaluation, we also release \textbf{3DSceneBench-mini}, a subset that keeps one complete room per category, with its full inventory, observations, tasks, and tests. Mini serves as a validation set for iterating on a method, while final results are reported on the full benchmark. It preserves the results above at a fraction of the cost. Across the 12 configurations, \sF on mini differs from the full benchmark by at most 1.5 points, while building every room once with Opus at high effort costs \$95 on mini instead of \$686 on the full benchmark.

Spending more on the same model helps little though. Opus and Astra also run at max effort, which lets the model reason longer at each step. In \cref{tab:main}, this adds cost and time but little functionality. For Opus, max effort costs 1.7 times as much and takes 37 minutes longer, while \sF stays at 42.1. For Astra, it costs 1.4 times as much, takes 30 minutes longer, and raises \sF by only 1.5 points. Even at max effort, both agents submit about an hour before the 180-minute budget runs out. These runs suggest that more reasoning effort alone does not close the gap.

\subsection{Why do agents stop early?}
\label{sec:discussion-loss}\label{sec:discussion-building}

\begin{figure}[t]
\centering
\includegraphics[width=\columnwidth]{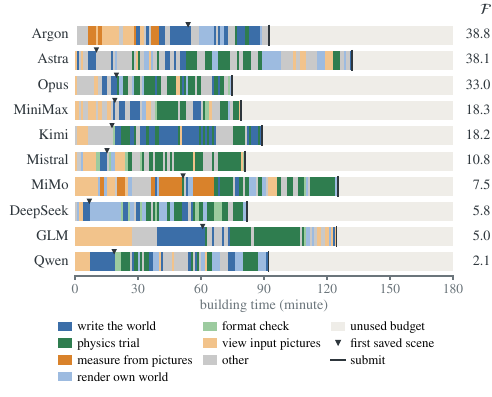}
\caption{\textbf{Agents submit well before the time limit.} The timelines show how each agent spends its build time on the Carpentry Workshop, for one L0 build per agent at high effort. Many spend much of the final period testing physics in their own worlds. Models are given by short names; full names are in \cref{sec:setup}.}
\label{fig:trace}
\end{figure}

We find that about half of the functionality that the leading agents lose comes from tests that never run, mostly on objects they never build. In the high-effort L0 builds of the main experiment whose worlds load (\cref{tab:main}), 52\% of the \sF points that Opus loses and 49\% of those that Astra loses come from tests that never run, because the object they need is missing or unmatched. About two thirds of this loss concerns objects that are not built as separate objects: some are left out entirely, and others are merged into the furniture that holds them, so no test can act on them. The missing objects are rarely the ones that the tasks mention. Tests on objects used by the public tasks find no matched object in 7--10\% of cases, while tests on the rest of the same room find none in 36--38\%. On two shelves of the kitchen's dish hutch, for example, Opus builds 9 of 21 plates and 6 of 10 cups (\cref{fig:use}). 

\begin{figure}[t]
\centering
\includegraphics[width=\columnwidth]{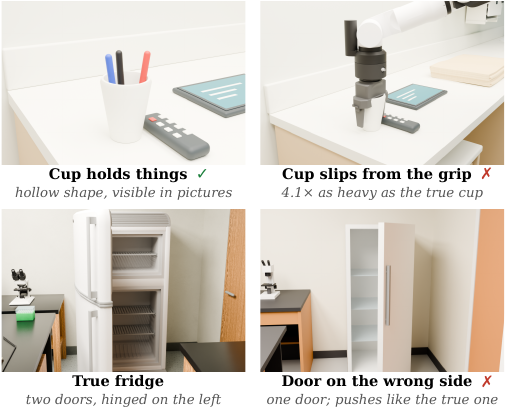}
\caption{\textbf{One object passes one use and fails another.} Outcomes are from agent-built worlds. Top: the cup holds things but, built \pv{4.1} times as heavy as the reference cup, slips from the grip. Bottom: the reference fridge (left) has two doors hinged on the left, while the agent-built fridge (right) responds similarly when pushed but has one door hinged on the right.}
\label{fig:object-uses}
\end{figure}

Agents also leave much of their time unused: in the carpentry workshop, all ten agents submit after 75 to 132 minutes of the 180-minute budget (\cref{fig:trace}). They stop early partly because their own checks do not show what is missing or wrong. While building, agents write ``unit tests'' that act on their world in simulation and check the result. A typical check pushes a drawer open, steps the simulation, and asserts that the drawer reaches the travel limit the agent itself wrote into the scene file. In most builds of \cref{fig:trace}, such physics trials take the largest share of the last half hour, while the input pictures are rarely consulted. These checks only test objects that the agent has built, so they never reveal a missing one. Of the \pv{3{,}696} joint checks we coded from the agents' build logs, \pv{39\%} only test that a part moves and \pv{60\%} compare it with a value the agent set itself.

The three leading agents build in different ways, but none of them completes the room. On the dish hutch, Astra builds 19 of the 21 plates and 12 cups where the reference has 10, while Gemini, which recovers the most objects overall, builds them into the cabinet itself, so none of them can be tested (\cref{fig:use}). Future agents should therefore check the observed inventory and mechanisms, not only the task list, before they stop.

\subsection{Why is it hard to make one world versatile?}
\label{sec:discussion-versatility}

\begin{figure}[t]
\centering
\includegraphics[width=0.9\columnwidth]{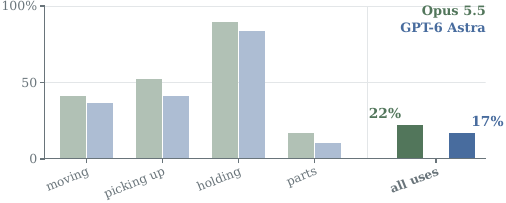}
\caption{\textbf{Few objects work across all their tested uses.} For Opus and Astra, we measure how often matched objects can be moved, picked up, hold contents, or operate their joints. The final bars show the share that succeeds at every applicable use. We include only objects tested for at least two uses (L0, all 49 rooms).}
\label{fig:uses}
\end{figure}

A world supports diverse uses only when its objects can fulfill the different roles those uses require. A cup, for example, must hold its contents and be lifted, and a fridge must move when pushed and open its doors (\cref{fig:object-uses}). For simplicity, we only consider four generic uses here for analysis: moving the object (push, slide, and tilt), picking it up (grasp), holding contents (container and turnover), and operating articulated parts (joints). Standing stably is a prerequisite shared by these uses. An object passes a use when it passes all tests of that use. Over all 49 rooms, among the matched objects that an agent builds and that are tested for at least two uses, only 22\% pass every tested use in Opus's worlds and 17\% in Astra's, averaging objects within each build, then builds and rooms (\cref{fig:uses}). Even among objects that pass at least one use, 72\% and 76\% fail another.

Some uses are much harder to support than others (\cref{fig:uses}). Opus's objects pass holding tests in 89\% of cases, but movement tests in 41\%, grasp tests in 52\%, and joint tests in only 17\%. These differences point to distinct requirements: holding contents mainly requires a hollow shape, whereas moving and grasping also depend on mass and friction. Articulated motion further requires proper joint axes, travel, clearance, and damping. Visual observations constrain these properties to different degrees: shape is often visible, while mass and friction cannot be observed directly, and joint properties are only partly visible.

Correcting mass and friction confirms that physical parameters account for part of this gap. After the build, we replace the mass and friction of every matched object in the worlds of Opus, Astra, and Gemini (high) on 3DSceneBench-mini with reference values, keeping shape, pose, and joints unchanged. \sF rises in every world, from \pv{41.3} to \pv{46.8} on average. Push pass rates rise from 67\% to 86\%, and grasp pass rates from 44\% to 84\%. Joint pass rates remain near 10\%, showing that these corrections leave a separate articulation problem unresolved. 
Building a versatile world therefore requires checking each object across its different uses and identifying which physical properties each use depends on.

\subsection{Do agents lack information about the room?}
\label{sec:discussion-hidden}
\begin{figure}[t]
\centering
\includegraphics[width=\columnwidth]{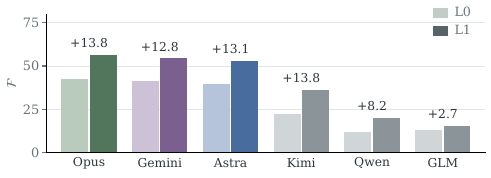}
\caption{\textbf{Providing room specifications improves functionality.} We compare \sF of L0 (light) and L1 (dark), for each agent at high effort on 3DSceneBench-mini, each averaged over the seven rooms.}
\label{fig:inputs}
\end{figure}
Do agents fall short simply because they lack information? We compare the two input settings of \cref{sec:protocol}. L0 gives posed pictures and the public task descriptions. L1 also gives the inventory, object dimensions, joint travel, depth, and room-specific descriptions of what the tests check, but no mass or friction. L1 acts as an oracle for these specifications and serves only for analysis. It gives them together, so it does not isolate their separate effects.

On 3DSceneBench-mini, L1 raises Opus's \sF from \pv{42.6} to \pv{56.4} and Astra's from \pv{39.8} to \pv{52.9}, and every agent in \cref{fig:inputs} gains \pv{2.7} to \pv{13.8} points.
The gain comes with better recall and pose. For Opus and Astra, L1 raises inventory recall by \pv{14} points and the pose-and-size score by \pv{23}, while \sA barely changes. Missing information thus explains part of the loss, yet even with it no agent comes close to a full score. Part of the remaining loss lies in mass and friction, which L1 does not give and which \cref{sec:discussion-versatility} identifies as a separate source of failed uses.

More camera views help little. On 3DSceneBench-mini, we replace the pictures with a 90-second walkthrough video of each room, rendered at eye height along a path through all input camera positions, with the camera pose of every frame, and run one build of Opus at high effort per room. The video raises \sF only from \pv{42.6} to \pv{43.2}, far less than the \pv{13.8} points that L1 adds for Opus. This is expected, since mass and friction appear in no frame and joint travel only partly. In this test, inferring more from the pictures matters more than seeing more of the room.

\subsection{Can other 3D scene methods be evaluated?}
\label{sec:discussion-baselines}\label{sec:discussion-robots}
\begin{figure}[t]
\centering
\includegraphics[width=\columnwidth]{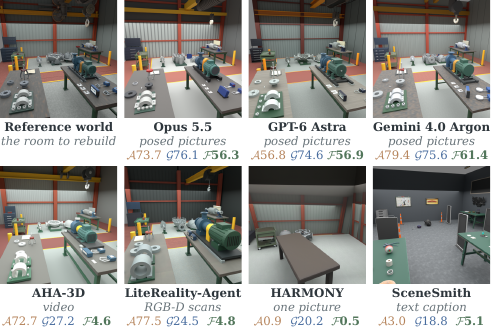}
\caption{\textbf{The best scene methods match the coding agents in appearance but not in functionality.} We compare three coding agents and four scene generation or reconstruction methods on the Pump Repair Workshop. Each result is labeled with its input and its appearance (\sA), geometry (\sG), and functionality (\sF) scores. Scene methods are shown with their assisted runs (\cref{app:B-methods}).}
\label{fig:methods}\label{tab:scene-methods}
\end{figure}
3DSceneBench grades the submitted world, not the method that produced it, so any method that outputs a 3D scene can take the same hidden tests. We run four scene generation and reconstruction methods on the Pump Repair Workshop. Each receives its native input, rendered from the reference world: a walkthrough video through the eight L0 camera positions for AHA-3D~\cite{aha3d}, 60 RGB-D frames with layout boxes for LiteReality-Agent~\cite{literealityagent}, one picture that shows most of the room for HARMONY~\cite{harmony}, and a detailed caption of the L0 pictures with the task descriptions for SceneSmith~\cite{scenesmith}. All four use GPT-6 Astra as their language model, apart from a few roles in LiteReality-Agent that accept only Claude models. SceneSmith and LiteReality-Agent export simulation scenes with their own exporters, while the meshes of HARMONY and AHA-3D receive collision shapes and default physical values.

\Cref{fig:methods} compares their worlds with those of three coding agents on the same room. The best methods match the coding agents in appearance but fall far behind in geometry and function: no method exceeds an \sF of 5.1, against 56.3 to 61.4 for the coding agents. Neither the mesh conversion nor the input explains this gap. The reference world sent through the same conversion still reaches an \sF of 31, and LiteReality-Agent receives depth and layout boxes that the coding agents do not.

The tests also show what each output still lacks. AHA-3D exports doors and drawers without joints, and the other methods recover only part of the room, from 5 of its 53 objects (HARMONY) to 16 (LiteReality-Agent). These methods target appearance and layout, so such gaps are expected. Building mechanisms and physical values into the output would make these worlds more useful for robots, which can be trained or evaluated in a built world only if it behaves like its room~\cite{rialto,digitalcousins,simpler,reveal,robotwinphys}.

\section{Conclusion and future work}
\label{sec:conclusion}

We present \ours{}, a benchmark that evaluates whether coding agents can build functional and versatile 3D worlds from visual observations of whole rooms. Across ten models in 12 configurations, the highest functionality score is only 42.1, and the leading agents lose about half of these points on tests that find no object to act on. The challenge is to make object geometry, articulation, and physical properties jointly support different uses in one construction. 

Several directions follow from these results. Since agents already leave much of a single room unbuilt, larger environments such as multi-room homes and whole facilities would test whether they can keep track of a full inventory at that scale. Closer physics would sharpen the measurement itself, as our reference worlds are simulated and mass and friction decide much of how objects respond, so measured physical properties and evaluation across several simulators would bring the tests closer to real behavior. Dynamics is a natural next step. Videos of a room in use constrain how its objects behave over time~\cite{4dcodebench,video2world}, so adding such observations and tests that run over time would extend the benchmark from static rooms to scenes that change. A harness in which an agent can request video evidence of a mechanism it is unsure about, and revise its world in response, would bring that world closer to the physics of the room. Robots are the other direction. Each reference world includes a simulated robot and scripted tasks, so \ours{} can serve as a playground for robot learning and for physical recursive self-improvement~\cite{recursivecodeworldmodels}. Our scores, however, measure correspondence to a simulated reference under fixed executors, so transfer to real rooms and to learned policies remains to be validated.

{\small\bibliographystyle{ieeenat_fullname}\bibliography{main}}

@article{code4scene,
  title = {{Code4Scene: Benchmarking Coding Agents for Constructing and Editing 3D Scenes}},
  author = {Xiaokang Ye and Siddhant Hitesh Mantri and Zimeng Chen and Edward Zhang and Zhaoxu Zheng and Yuanheng Li and Yizhao Chen and Tianyang Huang and Lianhui Qin},
  journal = {arXiv preprint arXiv:2609.36777},
  year = {2026}
}

@article{visphyworld,
  title = {{VisPhyWorld: Probing Physical Reasoning via Code-Driven Video Reconstruction}},
  author = {Jiarong Liang and Max Ku and Ka-Hei Hui and Ping Nie and Wenhu Chen},
  journal = {arXiv preprint arXiv:2602.13294},
  year = {2026}
}

@article{physcodebench,
  title = {{PhysCodeBench: Benchmarking Physics-Aware Symbolic Simulation of 3D Scenes via Self-Corrective Multi-Agent Refinement}},
  author = {Tianyidan Xie and Peiyu Wang and Hu Jiaxin and Yuyi Qian and Yuxuan Wang and Shenyi Wang and Rui Ma and Yanlun Peng and Lanjun Wang and Ying Tai and Jian Yang and Zili Yi},
  journal = {arXiv preprint arXiv:2604.23580},
  year = {2026}
}

@article{simuscene,
  title = {{SimuScene: Simulation-Ready Compositional 3D Scene Reconstruction from a Single Image}},
  author = {Inhee Lee and Sangwon Baik and Sungjoo Kim and Hyeonwoo Kim and Hyunsoo Cha and Hanbyul Joo},
  journal = {arXiv preprint arXiv:2606.03994},
  year = {2026}
}

@article{phiscene,
  title = {{$\varphi$-Scene: Physically Grounded Image-to-3D Scene Reconstruction}},
  author = {Haodong Li and Lulu Shao and Haolin Lu and Yu Fu and Yen-Ru Chen and Seemandhar Jain and Manmohan Chandraker},
  journal = {arXiv preprint arXiv:2606.21596},
  year = {2026}
}

@article{codimrecon,
  title = {{CoDimRecon: Agentic Reconstruction of Sim-Ready 3D Scenes with Deformable Curves, Surfaces, and Volumes}},
  author = {Shuzhao Xie and Lelin Wang and Guying Lin and Zhi Wang and Minchen Li},
  journal = {arXiv preprint arXiv:2609.36024},
  year = {2026}
}

@article{reveal,
  title = {{ReVeal: A Reconstruction-Aware Real-to-Sim Framework for VLA Policy Evaluation}},
  author = {Xinyi Wang and Heng Hao and Wenjun Hu and Anna Enyu Li and Dizhi Ma and Karthik Ramani and Hankyu Moon and Yeong-Dae Kwon},
  journal = {arXiv preprint arXiv:2609.23910},
  year = {2026}
}

@article{physvggt,
  title = {{PhysVGGT: Feed-Forward Dense Physical Property Estimation from A Single Image}},
  author = {Sneha Paul and Guile Wu and Bingbing Liu and Dongfeng Bai},
  journal = {arXiv preprint arXiv:2609.18920},
  year = {2026}
}

@article{recursivecodeworldmodels,
  title = {{Recursive Code World Models: Building Complex Worlds through Recursive Scene Programs}},
  author = {Zhiqi Li and Yuxuan Liao and Bo Zhu},
  journal = {arXiv preprint arXiv:2609.11499},
  year = {2026}
}

@article{harmony,
  title = {{HARMONY: Hierarchical Agentic Reasoning for MONocular Image-to-Scene Synthesis}},
  author = {Shufan Sun and Chen Wang and Enxin Song and Jiatao Gu and Lingjie Liu},
  journal = {arXiv preprint arXiv:2609.26793},
  year = {2026}
}

@article{legoanythingandlegobench,
  title = {{LEGO-Anything: Coding Agents for 3D Scene Reconstruction}},
  author = {Xirui Li and Peng Shi and Mingwen Dong and Sheng Zhang and Zhuoyan Xu and Dongkyu Lee and Shuaichen Chang and Yi Xiang and Lin Pan and Jiarong Jiang},
  journal = {arXiv preprint arXiv:2609.36380},
  year = {2026}
}

@article{literealityagent,
  title = {{LiteReality-Agent: An Agentic System for Interactable 3D Indoor Scene Reconstruction}},
  author = {Zhening Huang and Yueyan Li and Johnathan Chiu and Xiaoyang Lyu and Matt Zhou and Yuxin Yao and Joan Lasenby and Shangzhe Wu},
  journal = {arXiv preprint arXiv:2610.01863},
  year = {2026}
}

@article{step,
  title = {{Is Your Imitation Learning Policy Better than Mine? Policy Comparison with Near-Optimal Stopping}},
  author = {David Snyder and Asher James Hancock and Apurva Badithela and Emma Dixon and Patrick Miller and Rares Andrei Ambrus and Anirudha Majumdar and Masha Itkina and Haruki Nishimura},
  journal = {arXiv preprint arXiv:2503.10966},
  year = {2025}
}

@inproceedings{mujoco,
  title = {{MuJoCo}: A physics engine for model-based control},
  author = {Todorov, Emanuel and Erez, Tom and Tassa, Yuval},
  booktitle = {IEEE/RSJ International Conference on Intelligent Robots and Systems (IROS)},
  pages = {5026--5033},
  year = {2012}
}

@article{sceneactbench,
  title = {{SceneActBench: Can Agents Act on the 3D Scenes They See?}},
  author = {Yifei Zhao and Xiangxin Zhou and Wenhao Yang and Jiaqi Tang and Pu Jian and Huanjin Yao and Jiarui Yao and Haowei Lin and Chunchao Guo and Zhuo Chen and Wenkai Lyu and Jianzhu Ma and Xueqian Wang and Wenxi Zhu},
  journal = {arXiv preprint arXiv:2607.22393},
  year = {2026}
}

@article{neoworld3,
  title = {{NeoWorld-3: From Pixels to Code-Defined Physical Worlds}},
  author = {Soong, Eachen and Niu, Zijian and Xu, Haoran and Dong, Yihong and Wang, Yunbo and Yang, Xiaokang},
  journal = {arXiv preprint arXiv:2610.27690},
  year = {2026},
  eprint = {2610.27690},
  archivePrefix = {arXiv},
  url = {https://arxiv.org/abs/2610.27690}
}

@article{physcodegym,
  title   = {{PhysCodeGym: Benchmarking Coding Agents for Physically Verifiable 4D Reconstruction}},
  author  = {Shao, Shuai and He, Jinchen and Fan, Cunxin and Guo, Zihan and Wang, Shijian and Ren, Qihan and Zhang, Kangning and Xu, Zunnan and Li, Haoyuan and Wang, Hao and Lin, Jianghao and Liu, Weiwen and Zhang, Weinan},
  journal = {arXiv preprint arXiv:2610.17288},
  year    = {2026}
}

@article{robotwinphys,
  title   = {{RoboTwin-Phys: Do WAMs and VLAs Understand the Physical World?}},
  author  = {Zhang, Jiaqi and Ye, Feng and Yang, Mingjia and Chen, Zhihong and Xiang, Mingkang and Yao, Xinglin and Li, Yanbin and Ma, Siwei and Jia, Chuanmin},
  journal = {arXiv preprint arXiv:2609.26292},
  year    = {2026}
}

@article{blendervideobench,
      title={{BVB: Benchmarking Agentic Video Understanding via Programmatic Reconstruction in Blender}}, 
      author={Yolo Y. Tang and Daiki Shimada and Jiayue Meng and Jing Bi and Pinxin Liu and Yicheng Wang and Yunzhong Xiao and Zhangyun Tan and Zeliang Zhang and Chao Huang and Susan Liang and Qianxiang Shen and Luchuan Song and Ali Vosoughi and Mingqian Feng and Melika Filvantorkaman and Chenliang Xu},
      year={2026},
      journal={arXiv preprint arXiv:2609.15478},
}

@article{
   genesis2026genesisworld,
   author = {{Genesis AI Team}},
   title = {The Role of Simulation in Scalable Robotics, {Genesis World} 1.0, and the Path Forward},
   journal = {Genesis AI Blog},
   month = {May},
   year = {2026},
   url = {https://www.genesis.ai/blog/the-role-of-simulation-in-scalable-robotics-genesis-world-10-and-the-path-forward},
}

@misc{Genesis,
    author = {{Genesis} Authors},
    title = {{Genesis}: A Generative and Universal Physics Engine for Robotics and Beyond},
    month = {December},
    year = {2024},
    howpublished = {\url{https://github.com/Genesis-Embodied-AI/genesis-world}},
}

@misc{aha3d,
  title = {{AHa-3D: Agentic Tool Use for Real2Sim with GPT-6 Astra}},
  author = {{AHa-3D contributors}},
  year = {2026},
  howpublished = {\url{https://github.com/KevinXu02/aha-3d}},
  note = {Repository, revision 82f4b11}
}

@article{worldcoderbench,
  title   = {WorldCoder-Bench: Benchmarking Physically Grounded 3D World Synthesis},
  author  = {Lu, Shuo and Xu, Yinuo and Yu, Kecheng and Jiang, Siru and Yu, Yongcan and Wang, Yubin and Yang, Haitao and Zhang, Yuxiang and Wang, Bin and He, Ran and Liang, Jian},
  journal = {arXiv preprint arXiv:2606.01869},
  year    = {2026},
  url     = {https://arxiv.org/abs/2606.01869}
}

@article{3dcodebench,
    title = {{3DCodeBench: Benchmarking Agentic Procedural 3D Modeling Via Code}},
    author={Gao, Yipeng and Shu, Lei and Ye, Genzhi and Xiong, Xi and Makadia, Ameesh and Guo, Meiqi and Itti, Laurent and Chen, Jindong},
    journal = {arXiv preprint arXiv:2606.01057},
    year = {2026}
}

@InProceedings{scenesmith,
  title = 	 {{S}cene{S}mith: Agentic Generation of Simulation-Ready Indoor Scenes},
  author =       {Pfaff, Nicholas and Cohn, Thomas and Zakharov, Sergey and Cory, Rick and Tedrake, Russ},
  booktitle = 	 {Proceedings of the 43rd International Conference on Machine Learning},
  pages = 	 {98499--98567},
  year = 	 {2026},
  editor = 	 {Zhang, Tong and Dudik, Miroslav and Jaggi, Martin and Agarwal, Alekh and Li, Sharon and Schuurmans, Dale and Zhu, Jerry and Berkenkamp, Felix and Dong, Hanze and Bietti, Alberto},
  volume = 	 {306},
  series = 	 {Proceedings of Machine Learning Research},
  month = 	 {06--11 Jul},
  publisher =    {PMLR},
  url = 	 {https://proceedings.mlr.press/v306/pfaff26a.html}
}

@InProceedings{sam3dobjects,
    author    = {Chen, Xingyu and CHU, FU-JEN and Gleize, Pierre and Liang, Kevin J and Sax, Alexander and Tang, Hao and Wang, Weiyao and Guo, Michelle and Hardin, Thibaut and Li, Xiang and Lin, Aohan and Liu, Jia-Wei and Ma, Ziqi and Sagar, Anushka and Song, Bowen and Wang, Xiaodong and Yang, Jianing and Zhang, Bowen and Doll\'ar, Piotr and Gkioxari, Georgia and Feiszli, Matt and Malik, Jitendra},
    title     = {SAM 3D: 3Dfy Anything in Images},
    booktitle = {Proceedings of the IEEE/CVF Conference on Computer Vision and Pattern Recognition (CVPR)},
    month     = {June},
    year      = {2026},
    pages     = {7220-7232}
}

@inproceedings{physcensis,
 author = {Wang, Yian and Yang, Han and Guo, Minghao and Qiu, Xiaowen and Wang, Johnson (Tsun-Hsuan) and Matusik, Wojciech and Tenenbaum, Joshua B and Gan, Chuang},
 booktitle = {International Conference on Learning Representations},
 editor = {C. Vondrick and B. Hariharan and C. Raffel and L. Pinto and D. Yang and A. Faust},
 pages = {84252--84279},
 title = {PhyScensis: Physics-Augmented LLM Agents for Complex Physical Scene Arrangement},
 url = {https://proceedings.iclr.cc/paper_files/paper/2026/file/8797d13e5998acfab387d4bf0a5b9b00-Paper-Conference.pdf},
 volume = {2026},
 year = {2026}
}

@inproceedings{holoscene,
 author = {Xia, Hongchi and Lin, Chih-Hao and Hsu, Hao-Yu and Leboutet, Quentin and Gao, Katelyn and Paulitsch, Michael and Ummenhofer, Benjamin and Wang, Shenlong},
 booktitle = {Advances in Neural Information Processing Systems},
 doi = {10.52202/085713-1090},
 editor = {D. Belgrave and C. Zhang and H. Lin and R. Pascanu and P. Koniusz and M. Ghassemi and N. Chen},
 pages = {32501--32524},
 publisher = {Curran Associates, Inc.},
 title = {HoloScene: Simulation‑Ready Interactive 3D Worlds from a Single Video},
 url = {https://proceedings.neurips.cc/paper_files/paper/2025/file/2ea18fdc667e0ef2ad82b2b4d65147ad-Paper-Conference.pdf},
 volume = {38, Main Conference},
 year = {2025}
}

@InProceedings{gaussianproperty,
    author    = {Xu, Xinli and Ge, Wenhang and Qiu, Dicong and Chen, ZhiFei and Yan, Dongyu and Liu, Zhuoyun and Zhao, Haoyu and Zhao, Hanfeng and Zhang, Shunsi and Liang, Junwei and Chen, Ying-Cong},
    title     = {GaussianProperty: Integrating Physical Properties to 3D Gaussians with LMMs},
    booktitle = {Proceedings of the IEEE/CVF International Conference on Computer Vision (ICCV)},
    month     = {October},
    year      = {2025},
    pages     = {7231-7240}
}

@InProceedings{midi,
    author    = {Huang, Zehuan and Guo, Yuan-Chen and An, Xingqiao and Yang, Yunhan and Li, Yangguang and Zou, Zi-Xin and Liang, Ding and Liu, Xihui and Cao, Yan-Pei and Sheng, Lu},
    title     = {MIDI: Multi-Instance Diffusion for Single Image to 3D Scene Generation},
    booktitle = {Proceedings of the IEEE/CVF Conference on Computer Vision and Pattern Recognition (CVPR)},
    month     = {June},
    year      = {2025},
    pages     = {23646-23657}
}

@InProceedings{layoutvlm,
    author    = {Sun, Fan-Yun and Liu, Weiyu and Gu, Siyi and Lim, Dylan and Bhat, Goutam and Tombari, Federico and Li, Manling and Haber, Nick and Wu, Jiajun},
    title     = {LayoutVLM: Differentiable Optimization of 3D Layout via Vision-Language Models},
    booktitle = {Proceedings of the IEEE/CVF Conference on Computer Vision and Pattern Recognition (CVPR)},
    month     = {June},
    year      = {2025},
    pages     = {29469-29478}
}

@InProceedings{drawer,
    author    = {Xia, Hongchi and Su, Entong and Memmel, Marius and Jain, Arhan and Yu, Raymond and Mbiziwo-Tiapo, Numfor and Farhadi, Ali and Gupta, Abhishek and Wang, Shenlong and Ma, Wei-Chiu},
    title     = {DRAWER: Digital Reconstruction and Articulation With Environment Realism},
    booktitle = {Proceedings of the IEEE/CVF Conference on Computer Vision and Pattern Recognition (CVPR)},
    month     = {June},
    year      = {2025},
    pages     = {21771-21782}
}

@inproceedings{articulateanything,
 author = {Le, Long and Xie, Jason and Liang, William and Wang, Hung-Ju and Yang, Yue and Ma, Yecheng Jason and Vedder, Kyle and Krishna, Arjun and Jayaraman, Dinesh and EATON, ERIC},
 booktitle = {International Conference on Learning Representations},
 editor = {Y. Yue and A. Garg and N. Peng and F. Sha and R. Yu},
 pages = {17578--17602},
 title = {Articulate-Anything:  Automatic Modeling of Articulated Objects via a Vision-Language Foundation Model},
 url = {https://proceedings.iclr.cc/paper_files/paper/2025/file/2c8047bf3ed8ef6905351608d641f02f-Paper-Conference.pdf},
 volume = {2025},
 year = {2025}
}

@InProceedings{physcene,
    author    = {Yang, Yandan and Jia, Baoxiong and Zhi, Peiyuan and Huang, Siyuan},
    title     = {PhyScene: Physically Interactable 3D Scene Synthesis for Embodied AI},
    booktitle = {Proceedings of the IEEE/CVF Conference on Computer Vision and Pattern Recognition (CVPR)},
    month     = {June},
    year      = {2024},
    pages     = {16262-16272}
}

@InProceedings{infinigenindoors,
    author    = {Raistrick, Alexander and Mei, Lingjie and Kayan, Karhan and Yan, David and Zuo, Yiming and Han, Beining and Wen, Hongyu and Parakh, Meenal and Alexandropoulos, Stamatis and Lipson, Lahav and Ma, Zeyu and Deng, Jia},
    title     = {Infinigen Indoors: Photorealistic Indoor Scenes using Procedural Generation},
    booktitle = {Proceedings of the IEEE/CVF Conference on Computer Vision and Pattern Recognition (CVPR)},
    month     = {June},
    year      = {2024},
    pages     = {21783-21794}
}

@InProceedings{nerf2physics,
    author    = {Zhai, Albert J. and Shen, Yuan and Chen, Emily Y. and Wang, Gloria X. and Wang, Xinlei and Wang, Sheng and Guan, Kaiyu and Wang, Shenlong},
    title     = {Physical Property Understanding from Language-Embedded Feature Fields},
    booktitle = {Proceedings of the IEEE/CVF Conference on Computer Vision and Pattern Recognition (CVPR)},
    month     = {June},
    year      = {2024},
    pages     = {28296-28305}
}

@InProceedings{diffuscene,
    author    = {Tang, Jiapeng and Nie, Yinyu and Markhasin, Lev and Dai, Angela and Thies, Justus and Nie{\ss}ner, Matthias},
    title     = {DiffuScene: Denoising Diffusion Models for Generative Indoor Scene Synthesis},
    booktitle = {Proceedings of the IEEE/CVF Conference on Computer Vision and Pattern Recognition (CVPR)},
    month     = {June},
    year      = {2024},
    pages     = {20507-20518}
}

@InProceedings{scenecraft,
  title = 	 {{S}cene{C}raft: An {LLM} Agent for Synthesizing 3{D} Scenes as Blender Code},
  author =       {Hu, Ziniu and Iscen, Ahmet and Jain, Aashi and Kipf, Thomas and Yue, Yisong and Ross, David A and Schmid, Cordelia and Fathi, Alireza},
  booktitle = 	 {Proceedings of the 41st International Conference on Machine Learning},
  pages = 	 {19252--19282},
  year = 	 {2024},
  editor = 	 {Salakhutdinov, Ruslan and Kolter, Zico and Heller, Katherine and Weller, Adrian and Oliver, Nuria and Scarlett, Jonathan and Berkenkamp, Felix},
  volume = 	 {235},
  series = 	 {Proceedings of Machine Learning Research},
  month = 	 {21--27 Jul},
  publisher =    {PMLR},
  url = 	 {https://proceedings.mlr.press/v235/hu24g.html}
}

@InProceedings{simpler,
  title = 	 {Evaluating Real-World Robot Manipulation Policies in Simulation},
  author =       {Li, Xuanlin and Hsu, Kyle and Gu, Jiayuan and Mees, Oier and Pertsch, Karl and Walke, Homer Rich and Fu, Chuyuan and Lunawat, Ishikaa and Sieh, Isabel and Kirmani, Sean and Levine, Sergey and Wu, Jiajun and Finn, Chelsea and Su, Hao and Vuong, Quan and Xiao, Ted},
  booktitle = 	 {Proceedings of The 8th Conference on Robot Learning},
  pages = 	 {3705--3728},
  year = 	 {2025},
  editor = 	 {Agrawal, Pulkit and Kroemer, Oliver and Burgard, Wolfram},
  volume = 	 {270},
  series = 	 {Proceedings of Machine Learning Research},
  month = 	 {06--09 Nov},
  publisher =    {PMLR},
  url = 	 {https://proceedings.mlr.press/v270/li25c.html}
}

@INPROCEEDINGS{urdformer, 
    AUTHOR    = {Qiuyu Chen AND Aaron Walsman AND Marius Memmel AND Kaichun Mo AND Alex Fang AND Dieter Fox AND Abhishek Gupta}, 
    TITLE     = {{URDFormer: A Pipeline for Constructing Articulated Simulation Environments from Real-World Images}}, 
    BOOKTITLE = {Proceedings of Robotics: Science and Systems}, 
    YEAR      = {2024}, 
    ADDRESS   = {Delft, Netherlands}, 
    MONTH     = {July}, 
    DOI       = {10.15607/RSS.2024.XX.124} 
}

@INPROCEEDINGS{rialto, 
    AUTHOR    = {Marcel Torne Villasevil AND Anthony Simeonov AND Zechu Li AND April Chan AND Tao Chen AND Abhishek Gupta AND Pulkit Agrawal}, 
    TITLE     = {{Reconciling Reality through Simulation: A Real-To-Sim-to-Real Approach for Robust Manipulation}}, 
    BOOKTITLE = {Proceedings of Robotics: Science and Systems}, 
    YEAR      = {2024}, 
    ADDRESS   = {Delft, Netherlands}, 
    MONTH     = {July}, 
    DOI       = {10.15607/RSS.2024.XX.015} 
}

@inproceedings{gen3dsr,
    title={Generalizable 3D Scene Reconstruction via Divide and Conquer from a Single View},
    author={Ardelean, Andreea and Özer, Mert and Egger, Bernhard},
    booktitle = {International Conference on 3D Vision (3DV)},
    year={2025}
}

@ARTICLE{react3d,
  author={Huang, Zhao and Sun, Boyang and Delitzas, Alexandros and Chen, Jiaqi and Pollefeys, Marc},
  journal={IEEE Robotics and Automation Letters}, 
  title={REACT3D: Recovering Articulations for Interactive Physical 3D Scenes}, 
  year={2026},
  volume={11},
  number={5},
  pages={5954-5961},
  doi={10.1109/LRA.2026.3674028}
}

@inproceedings{procthor,
 author = {Deitke, Matt and VanderBilt, Eli and Herrasti, Alvaro and Weihs, Luca and Ehsani, Kiana and Salvador, Jordi and Han, Winson and Kolve, Eric and Kembhavi, Aniruddha and Mottaghi, Roozbeh},
 booktitle = {Advances in Neural Information Processing Systems},
 doi = {10.52202/068431-0433},
 editor = {S. Koyejo and S. Mohamed and A. Agarwal and D. Belgrave and K. Cho and A. Oh},
 pages = {5982--5994},
 publisher = {Curran Associates, Inc.},
 title = {ProcTHOR: Large-Scale Embodied AI Using Procedural Generation},
 url = {https://proceedings.neurips.cc/paper_files/paper/2022/file/27c546ab1e4f1d7d638e6a8dfbad9a07-Paper-Conference.pdf},
 volume = {35},
 year = {2022}
}

@inproceedings{atiss,
 author = {Paschalidou, Despoina and Kar, Amlan and Shugrina, Maria and Kreis, Karsten and Geiger, Andreas and Fidler, Sanja},
 booktitle = {Advances in Neural Information Processing Systems},
 editor = {M. Ranzato and A. Beygelzimer and Y. Dauphin and P.S. Liang and J. Wortman Vaughan},
 pages = {12013--12026},
 publisher = {Curran Associates, Inc.},
 title = {ATISS: Autoregressive Transformers for Indoor Scene Synthesis},
 url = {https://proceedings.neurips.cc/paper_files/paper/2021/file/64986d86a17424eeac96b08a6d519059-Paper.pdf},
 volume = {34},
 year = {2021}
}

@article{dinov3,
  title     = {{DINOv3}},
  author    = {Siméoni, Oriane and Vo, Huy V. and Seitzer, Maximilian and Baldassarre, Federico and Oquab, Maxime and Jose, Cijo and Khalidov, Vasil and Szafraniec, Marc and Yi, Seung Eun and Ramamonjisoa, Michael and Massa, Francisco and Haziza, Daniel and Wehrstedt, Luca and Wang, Jianyuan and Darcet, Timothée and Moutakanni, Théo and Sentana, Leonel and Roberts, Claire and Vedaldi, Andrea and Tolan, Jamie and Brandt, John and Couprie, Camille and Mairal, Julien and Jegou, Herve and Labatut, Patrick and Bojanowski, Piotr},
  journal   = {Transactions on Machine Learning Research},
  year      = {2026},
  url       = {https://mlanthology.org/tmlr/2026/simeoni2026tmlr-dinov3/}
}

@INPROCEEDINGS{robocasa, 
    AUTHOR    = {Soroush Nasiriany AND Abhiram Maddukuri AND Lance Zhang AND Adeet Parikh AND Aaron Lo AND Abhishek Joshi AND Ajay Mandlekar AND Yuke Zhu}, 
    TITLE     = {{RoboCasa: Large-Scale Simulation of Household Tasks for Generalist Robots}}, 
    BOOKTITLE = {Proceedings of Robotics: Science and Systems}, 
    YEAR      = {2024}, 
    ADDRESS   = {Delft, Netherlands}, 
    MONTH     = {July}, 
    DOI       = {10.15607/RSS.2024.XX.050} 
}

@article{behavior1k,
  title={Behavior-1k: A human-centered, embodied ai benchmark with 1,000 everyday activities and realistic simulation},
  author={Li, Chengshu and Zhang, Ruohan and Wong, Josiah and Gokmen, Cem and Srivastava, Sanjana and Mart{\'i}n-Mart{\'i}n, Roberto and Wang, Chen and Levine, Gabrael and Ai, Wensi and Martinez, Benjamin and Yin, Hang and Lingelbach, Michael and Hwang, Minjune and Hiranaka, Ayano and Garlanka, Sujay and Aydin, Arman and Lee, Sharon and Sun, Jiankai and Anvari, Mona and Sharma, Manasi and Bansal, Dhruva and Hunter, Samuel and Kim, Kyu-Young and Lou, Alan and Matthews, Caleb R. and Villa-Renteria, Ivan and Tang, Jerry Huayang and Tang, Claire and Xia, Fei and Li, Yunzhu and Savarese, Silvio and Gweon, Hyowon and Liu, C. Karen and Wu, Jiajun and Fei-Fei, Li},
  journal={arXiv preprint arXiv:2403.09227},
  year={2024}
}

@article{4dcodebench,
  title={{4DCodeBench}: Benchmarking Agents on Inverse Graphics of Dynamic Scenes},
  author={Shen, Ruihong and Kova{\v{c}}i{\v{c}}, {\v{Z}}iga and Kulits, Peter and Wang, Xingrui and Li, Zizhang and Tenenbaum, Joshua B. and Yuille, Alan and Chen, Jieneng and Wu, Jiajun},
  journal={arXiv preprint arXiv:2610.03715},
  year={2026}
}

@article{video2world,
  title   = {Video2World: Benchmarking Coding Agents for Interactive World Modeling from Embodied Videos},
  author  = {Tang, Jinzhou and Zhang, Zijun and Yang, Jing and Yan, Yuchen and Zhou, Kun and Mao, Lingjun and Han, Ruobing and Cao, Jinglin and Xu, Wenpeng and He, Lukun and Fu, Minghao and Feng, Fan and Huang, Biwei},
  journal = {arXiv preprint arXiv:2610.04432},
  year    = {2026}
}

@article{siglip2,
  title   = {{SigLIP 2}: Multilingual Vision-Language Encoders with Improved Semantic Understanding, Localization, and Dense Features},
  author  = {Tschannen, Michael and Gritsenko, Alexey and Wang, Xiao and Naeem, Muhammad Ferjad and Alabdulmohsin, Ibrahim and Parthasarathy, Nikhil and Evans, Talfan and Beyer, Lucas and Xia, Ye and Mustafa, Basil and H{\'e}naff, Olivier and Harmsen, Jeremiah and Steiner, Andreas and Zhai, Xiaohua},
  journal = {arXiv preprint arXiv:2502.14786},
  year    = {2025}
}

@InProceedings{digitalcousins,
  title = 	 {Automated Creation of Digital Cousins for Robust Policy Learning},
  author =       {Dai, Tianyuan and Wong, Josiah and Jiang, Yunfan and Wang, Chen and Gokmen, Cem and Zhang, Ruohan and Wu, Jiajun and Fei-Fei, Li},
  booktitle = 	 {Proceedings of The 8th Conference on Robot Learning},
  pages = 	 {4912--4943},
  year = 	 {2025},
  editor = 	 {Agrawal, Pulkit and Kroemer, Oliver and Burgard, Wolfram},
  volume = 	 {270},
  series = 	 {Proceedings of Machine Learning Research},
  month = 	 {06--09 Nov},
  publisher =    {PMLR},
  url = 	 {https://proceedings.mlr.press/v270/dai25a.html}
}

@InProceedings{holodeck,
    author    = {Yang, Yue and Sun, Fan-Yun and Weihs, Luca and VanderBilt, Eli and Herrasti, Alvaro and Han, Winson and Wu, Jiajun and Haber, Nick and Krishna, Ranjay and Liu, Lingjie and Callison-Burch, Chris and Yatskar, Mark and Kembhavi, Aniruddha and Clark, Christopher},
    title     = {Holodeck: Language Guided Generation of 3D Embodied AI Environments},
    booktitle = {Proceedings of the IEEE/CVF Conference on Computer Vision and Pattern Recognition (CVPR)},
    month     = {June},
    year      = {2024},
    pages     = {16227-16237}
}

@InProceedings{blendergym,
    author    = {Gu, Yunqi and Huang, Ian and Je, Jihyeon and Yang, Guandao and Guibas, Leonidas},
    title     = {BlenderGym: Benchmarking Foundational Model Systems for Graphics Editing},
    booktitle = {Proceedings of the IEEE/CVF Conference on Computer Vision and Pattern Recognition (CVPR)},
    month     = {June},
    year      = {2025},
    pages     = {18574-18583}
}

@InProceedings{lpips,
    author = {Zhang, Richard and Isola, Phillip and Efros, Alexei A. and Shechtman, Eli and Wang, Oliver},
    title = {The Unreasonable Effectiveness of Deep Features as a Perceptual Metric},
    booktitle = {Proceedings of the IEEE Conference on Computer Vision and Pattern Recognition (CVPR)},
    month = {June},
    year = {2018}
}

@misc{claudeopus55, 
    author = {{Anthropic}}, 
    title = {{Claude Opus 5.5} System Card}, 
    year = {2026}, 
    month = sep, 
    howpublished = {\url{https://www.anthropic.com/claude-opus-5-5-system-card}}
}

@misc{gpt6astra, 
    author = {{OpenAI}}, 
    title = {{GPT-6 Astra} System Card}, 
    year = {2026}, 
    month = sep, 
    howpublished = {\url{https://deploymentsafety.openai.com/gpt-6-astra}}
}

@misc{gemini4argon, 
    author = {{Google DeepMind}}, 
    title = {{Gemini 4.0 Argon} Model Card}, 
    year = {2026}, 
    month = oct, 
    howpublished = {\url{https://deepmind.google/models/model-cards/gemini-4-argon/}}
}

@misc{kimik31pro, 
    author = {{Moonshot AI}}, 
    title = {{Kimi K3.1 Pro}}, 
    year = {2026}, 
    month = oct, 
    howpublished = {\url{https://www.kimi.ai/blog/kimi-k3-1-pro}}
}

@misc{qwen38,
    title = {{Qwen3.8-Max}: A New Bar for Coding and Cowork},
    howpublished = {\url{https://qwen.ai/blog?id=qwen3.8}},
    author = {{Qwen Team}},
    month = aug,
    year = {2026}
}

@misc{deepseekv41flash,
    title={{DeepSeek-V4.1-Flash}: Pushing the Limits of {KV} Cache Compression},
    author={{DeepSeek-AI}},
    year={2026},
    howpublished={\url{https://huggingface.co/deepseek-ai/DeepSeek-V4.1-Flash/blob/main/DeepSeek_V41_Tech_Report.pdf}}
}

@article{glm53flash,
      title={{GLM-5: from Vibe Coding to Agentic Engineering}},
      author={{GLM-5-Team}},
      year={2026},
      journal={arXiv preprint arXiv:2602.15763},
}

@misc{minimaxm31,
  author       = {{MiniMax}},
  title        = {{MiniMax-M3.1-Flash}},
  year         = {2026},
  month        = oct,
  howpublished = {\url{https://huggingface.co/MiniMaxAI/MiniMax-M3.1-Flash}}
}

@article{mimov26pro,
      title={MiMo-V2.6: Scaling Reinforcement Learning Towards Self-Improvement}, 
      author={{Xiaomi LLM-Core Team}},
      year={2026},
      journal={arXiv preprint arXiv:2610.11959}, 
}

@misc{mistrallarge4,
  author={{Mistral AI}},
  title={{Mistral Large 4}},
  year={2026},
  month=oct,
  howpublished={\url{https://huggingface.co/mistralai/Mistral-Large-4-1T-A52B/blob/main/assets/technical_report.pdf}},
}

@misc{claudecode, 
    author = {{Anthropic}}, 
    title = {{Claude Code}}, 
    year = {2026}, 
    note = {Version 2.1.309}, 
    howpublished = {\url{https://github.com/anthropics/claude-code/releases/tag/v2.1.309}}
}

@misc{codexcli, 
    author = {{OpenAI}}, 
    title = {{Codex CLI}}, 
    year = {2026}, 
    note = {Version 0.164.0}, 
    howpublished = {\url{https://github.com/openai/codex/releases/tag/rust-v0.164.0}}
}

@misc{opencode, 
    author = {{OpenCode} contributors}, 
    title = {{OpenCode}}, 
    year = {2026}, 
    note = {Version 1.19.3}, 
    howpublished = {\url{https://github.com/anomalyco/opencode/releases/tag/v1.19.3}}
}

@article{kuhn1955hungarian,
  author  = {Kuhn, Harold W.},
  title   = {The {Hungarian} Method for the Assignment Problem},
  journal = {Naval Research Logistics Quarterly},
  volume  = {2},
  number  = {1--2},
  pages   = {83--97},
  year    = {1955},
  doi     = {10.1002/nav.3800020109}
}

@article{knapitsch2017tanks,
    author    = {Arno Knapitsch and Jaesik Park and Qian-Yi Zhou and Vladlen Koltun},
    title     = {Tanks and Temples: Benchmarking Large-Scale Scene Reconstruction},
    journal   = {ACM Transactions on Graphics},
    volume    = {36},
    number    = {4},
    year      = {2017},
}

@inproceedings{tatarchenko2019single,
  author    = {Tatarchenko, Maxim and Richter, Stephan R. and Ranftl, Rene and Li, Zhuwen and Koltun, Vladlen and Brox, Thomas},
  booktitle = {2019 IEEE/CVF Conference on Computer Vision and Pattern Recognition (CVPR)},
  title     = {What Do Single-View {3D} Reconstruction Networks Learn?},
  year      = {2019},
  pages     = {3400--3409},
  doi       = {10.1109/CVPR.2019.00352}
}

@inproceedings{eigen2014depth,
  author    = {Eigen, David and Puhrsch, Christian and Fergus, Rob},
  booktitle = {Advances in Neural Information Processing Systems},
  editor    = {Z. Ghahramani and M. Welling and C. Cortes and N. Lawrence and K. Weinberger},
  publisher = {Curran Associates, Inc.},
  title     = {Depth Map Prediction from a Single Image using a Multi-Scale Deep Network},
  volume    = {27},
  year      = {2014}
}

@InProceedings{ke2024marigold,
  author    = {Ke, Bingxin and Obukhov, Anton and Huang, Shengyu and Metzger, Nando and Daudt, Rodrigo Caye and Schindler, Konrad},
  title     = {Repurposing Diffusion-Based Image Generators for Monocular Depth Estimation},
  booktitle = {Proceedings of the IEEE/CVF Conference on Computer Vision and Pattern Recognition (CVPR)},
  month     = {June},
  year      = {2024},
  pages     = {9492--9502}
}

@InProceedings{image2mass,
  title     = {image2mass: Estimating the Mass of an Object from Its Image},
  author    = {Standley, Trevor and Sener, Ozan and Chen, Dawn and Savarese, Silvio},
  booktitle = {Proceedings of the 1st Annual Conference on Robot Learning},
  pages     = {324--333},
  year      = {2017},
  editor    = {Levine, Sergey and Vanhoucke, Vincent and Goldberg, Ken},
  volume    = {78},
  series    = {Proceedings of Machine Learning Research},
  publisher = {PMLR}
}

@InProceedings{spatialvlm,
  author    = {Chen, Boyuan and Xu, Zhuo and Kirmani, Sean and Ichter, Brian and Sadigh, Dorsa and Guibas, Leonidas and Xia, Fei},
  title     = {{SpatialVLM}: Endowing Vision-Language Models with Spatial Reasoning Capabilities},
  booktitle = {Proceedings of the IEEE/CVF Conference on Computer Vision and Pattern Recognition (CVPR)},
  month     = {June},
  year      = {2024},
  pages     = {14455--14465}
}

@inproceedings{qspatial,
  title     = {Reasoning Paths with Reference Objects Elicit Quantitative Spatial Reasoning in Large Vision-Language Models},
  author    = {Liao, Yuan-Hong and Mahmood, Rafid and Fidler, Sanja and Acuna, David},
  editor    = {Al-Onaizan, Yaser and Bansal, Mohit and Chen, Yun-Nung},
  booktitle = {Proceedings of the 2024 Conference on Empirical Methods in Natural Language Processing},
  month     = nov,
  year      = {2024},
  address   = {Miami, Florida, USA},
  publisher = {Association for Computational Linguistics},
  doi       = {10.18653/v1/2024.emnlp-main.947},
  pages     = {17028--17047}
}

\appendix
\twocolumn[{\centering\Large\bfseries Appendix\par\vspace{12pt}}]
\addtocontents{toc}{\protect\setcounter{tocdepth}{2}}
\tableofcontents
\section{Reference worlds and tests}
\label[appendix]{app:worlds}

Each benchmark instance is one room. It consists of a reference world $W^*$, the room's public tasks $\mathcal T$, a private test set $\mathcal U$, and the cameras that render the agent's input pictures $\mathcal O$ and the held-out views used for grading. This section describes how each reference world is built (\cref{app:A-build}), how its object tests and tasks are designed (\cref{app:A-tasks}), and what the folder of a reference world contains (\cref{app:A-room-folder}). It closes with the catalog of rooms (\cref{app:A-catalog}).

\begin{figure}[t]
\centering
\newcommand{\gtin}[1]{\includegraphics[width=0.325\columnwidth]{fig/appx/gt_inputs/auto_repair_#1.jpg}}
\gtin{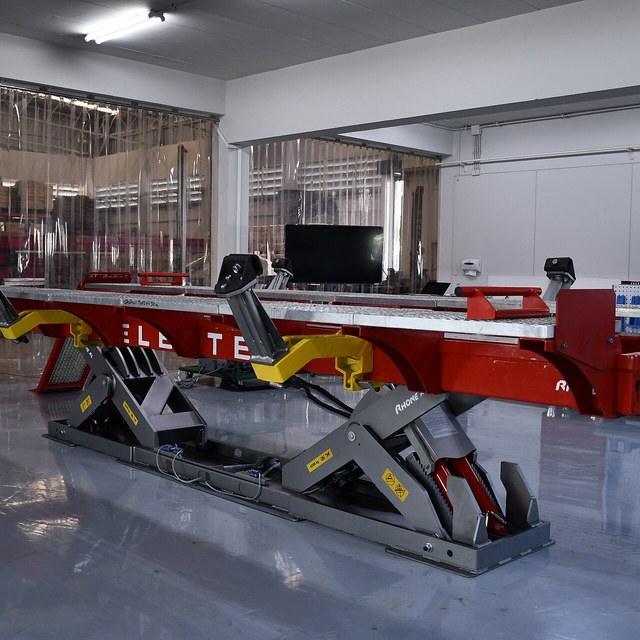}\hfill\gtin{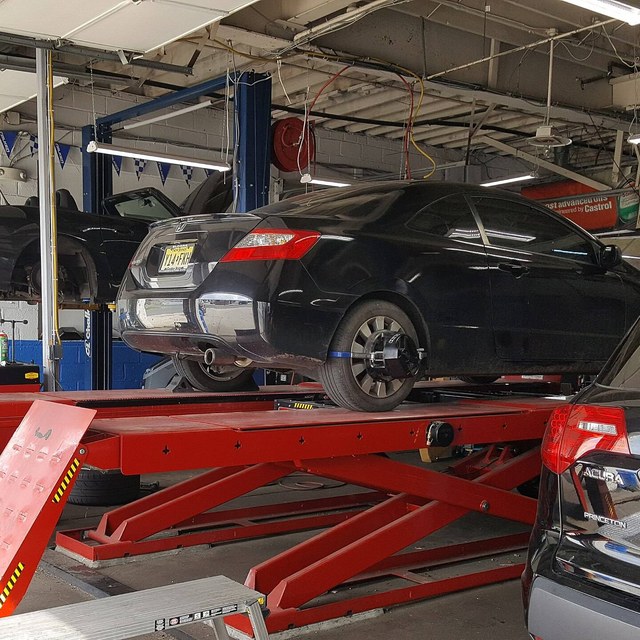}\hfill\gtin{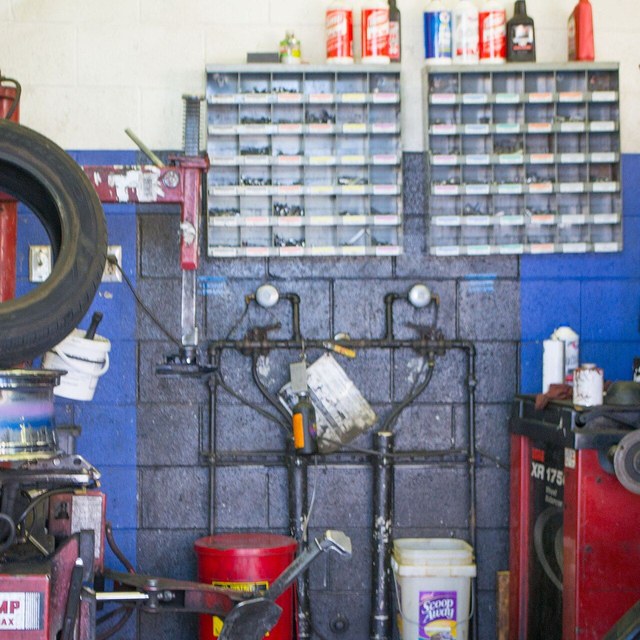}\par\vspace{1.5pt}
\gtin{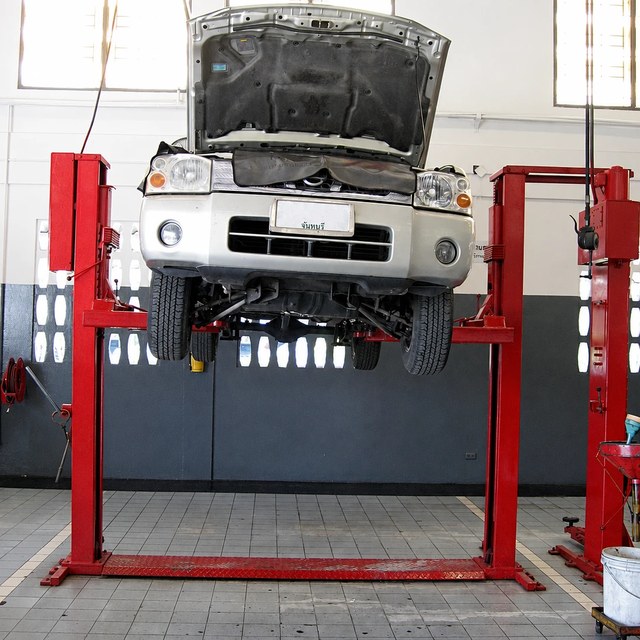}\hfill\gtin{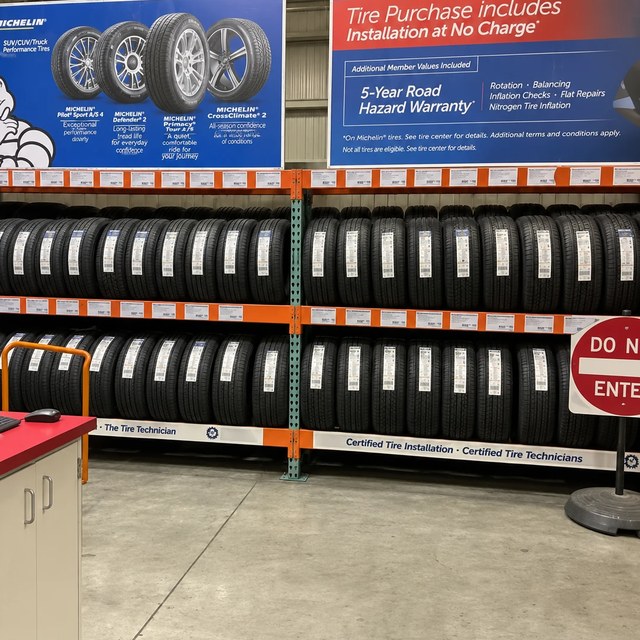}\hfill\gtin{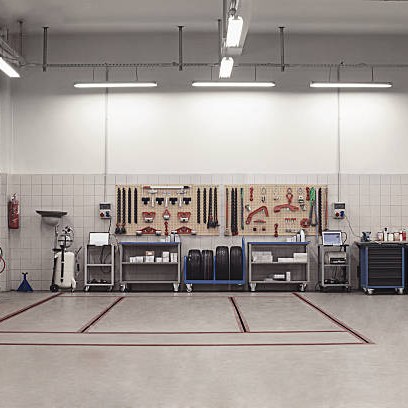}
\caption{\textbf{Reference images for the Auto Repair Workshop}, from which the planner draws up the inventory and layout of its reference world.}
\label{fig:gt-inputs}
\end{figure}

\subsection{Building a reference world}
\label[appendix]{app:A-build}

Each reference world is built by a three-agent loop under human supervision. A \textbf{planner} decides what to build and what to revise next, a \textbf{builder} implements the plan, and a \textbf{critic} reviews each result. For all 49 scenes in \ours{}, GPT-6.1 Sol serves as planner, GPT-6 Astra~\cite{gpt6astra} as builder, and Claude Opus 5.5~\cite{claudeopus55} as critic, each at high effort. The critic runs in a separate session. It checks each submitted result, with its renders and simulation outputs, against the written requirements and the reference images, and returns its findings to the planner, so no stage is accepted by the model that built it.

The build starts from reference images of a scene (\cref{fig:gt-inputs}): web images and panoramas, used under permissive licenses and added as the build requires. It proceeds through four stages, and a stage advances only after both the critic and a human author accept it.

\begin{enumerate}
\item \textbf{Inventory.} The planner lists the objects to build and the uses each one must support, such as a drawer that slides out or a cup that holds a pen. The critic and the author check the list against the reference images.
\item \textbf{Assets.} The builder retrieves each asset from a permissively licensed library or constructs it procedurally. Each asset is built to be used as well as seen: movable objects are separate bodies, doors and drawers have joints with travel limits, and containers have hollow collision geometry. Physical values are assigned, not measured. An agentic search pipeline identifies or estimates each object's mass, friction, and joint parameters. These values are plausible for the object rather than exact, which is why every test accepts a tolerance instead of an exact match. The critic renders each asset and simulates it at rest, in motion, and with contents. The author checks that each asset looks real and works as intended.
\item \textbf{Room.} The builder assembles the accepted assets into the room. The critic compares the layout with the reference images and checks that the room rests stably and that its mechanisms move in place. The author inspects the assembled room.
\item \textbf{Tasks.} The builder writes the room's tasks as executable code, together with the code that checks each of them. The critic reviews the tasks and then the whole room again, because task-related fixes can break objects that were accepted earlier.
\end{enumerate}

\noindent\textbf{Human guidance and review.} The author steers the loop throughout construction by writing direct feedback, supplying more reference images, and extending the asset libraries and tools when the loop cannot resolve a problem on its own. Three human experts then review each finished room independently, compare their notes, and accept it only after all findings are resolved. 
A reference world thus receives far more information, budget, and guidance than an evaluated agent. The loop works from web images rather than from renders, is reviewed by the critic and steered by a human throughout, and runs without a time limit. Building one room takes at least a day of agent time, and uses far more than the 10 million output tokens that, together with the 180-minute limit, bound an evaluated run.

\begin{figure*}[t]
\centering
\newsavebox{\roomtree}
\begin{lrbox}{\roomtree}\begin{minipage}{0.93\textwidth}
\footnotesize\renewcommand{\ttdefault}{lmtt}
\begin{Verbatim}[commandchars=\\\{\}]
studio-001/
\treeT\treeH\treeH{} scene.xml              # MuJoCo world: bodies, visual and collision geometry, joints with their
\treeV{}                          #   ranges, mass, friction, materials, and lights
\treeT\treeH\treeH{} meshes/                # visual and collision meshes referenced by scene.xml
\treeT\treeH\treeH{} textures/              # image textures referenced by scene.xml
\treeT\treeH\treeH{} nonrigid.json          # cloth, soft bodies, and fluids: kind, support or container, shape, material
\treeT\treeH\treeH{} cloth__0.obj           # mesh of a cloth declared in nonrigid.json
\treeT\treeH\treeH{} functions.json         # which objects are containers and what each holds; hollow-looking objects
\treeV{}                          #   that are not containers, with the reason
\treeT\treeH\treeH{} tasks.json             # the room's tasks in words, with their objects and goals
\treeT\treeH\treeH{} package_tasks/         # verification code that runs the room's tasks and checks each stage
\treeT\treeH\treeH{} input_cameras.json     # 8 main cameras: pose and intrinsics
\treeT\treeH\treeH{} extra_cameras.json     # up to 16 detail cameras
\treeT\treeH\treeH{} heldout_cameras.json   # 16 held-out cameras, used only for grading
\treeL\treeH\treeH{} about.md               # one or two sentences on what kind of room this is, shown above the task list
\end{Verbatim}
\end{minipage}\end{lrbox}
\setlength{\fboxsep}{6pt}\fcolorbox{black}{black!5}{\usebox{\roomtree}}
\caption{The folder of the reference world of the Music Recording Studio.}
\label{fig:room-folder}
\end{figure*}

\subsection{Object tests and tasks}
\label[appendix]{app:A-tasks}

A room is tested in two ways: with object tests and with tasks. An object test checks one object with one fixed action, such as a push, a tilt, or pulling a drawer open. Before each test, the room is reset to the state in which it rests after settling under gravity, so no test is affected by the one before it. A task is different: it can chain several actions in one run, and each action starts where the previous one left off. 

\noindent\textbf{Object tests.} Object tests are generated from the reference world thourgh a calibration step. Calibration first proposes candidate tests and then runs them on the reference world, keeping only those with a clear and stable outcome. Every object gets a candidate test of whether it settles and stays still. Every object that does also gets candidates for a push, a tilt, a slide, and a grasp. Every top, such as a desk or a shelf, is tried with the edge test. Every object with moving parts gets a joint test, every small holder with loose items on it gets a turn-over test, and each fluid, soft body, and cloth gets one response test. Container and contents tests are the exception. Whether an object is a container cannot be told from its shape alone, so these tests are made only for the containers declared in \path{functions.json} (\cref{app:A-room-folder}).

Not every trial becomes a test. A push, tilt, or slide test compares the submitted object with a threshold measured on the reference object, that is, how strong the action must be before the object responds. If the reference object does not respond within the tested range, there is no threshold to compare with, and the test is dropped. For example, an object that has still not moved when the push reaches three times its weight plus 30\,N gets no push test, and an object that neither slips nor tips at $60^\circ$ gets no tilt test. Every test that calibration keeps must then pass the release checks of the whole reference world. \Cref{app:C-functionality} describes how each kind of test acts and how it is judged.

\noindent\textbf{Tasks follow the room.} Each room's tasks are written for what the room is used for, so that they exercise its own mechanisms and objects rather than repeat generic picking, navigating, and placing. In the Music Recording Studio, for example, the tasks press the record and play buttons on the mixing console, push a master fader up its slot, turn the volume knob of a guitar amplifier, open the door into the live room, roll the engineer's chair up to the console, and tilt a tumbler of coffee as if to drink without spilling it. The tasks are also spread over the room: together they act on at least 8 different objects, and no object is acted on by more than two tasks. The critic and human reviewers check the tasks together with the room they act on.

\noindent\textbf{Public and hidden tasks.} A room has two kinds of tasks. Public tasks are listed to the agent in plain words, without object identifiers, while their parameters and checks stay private. Hidden tasks are never announced. In the Music Recording Studio, for example, one public task reads ``Take the drink can nearest the window off the small black table in the live room and set it down on the folding stool by the singer's microphone stand.'' A hidden task in the same room pushes the same can 20\,cm across the table to a mark. 

Public or hidden, a task is not performed by the agent. The agent only builds its own version of the room. Once that version is handed in, the grader performs every task in it, with a simulated mobile manipulator or a scripted controller. For any one task, this executor is fixed: it is the same in the reference world and in every agent's version of that room. So when a task fails in an agent's version, the cause is the room it built, not the controller.

\noindent\textbf{Tasks, steps, and stages.} A task can be as short as pressing one button or as long as playing a nine-note melody, so we break it down at two levels. The first is the \emph{step}: one action as a person would name it, such as picking something up and putting it down, pushing it, opening or closing a door or drawer, or pressing a button. A task is one or more steps, carried out in order. A step is still too coarse to grade, because a world can get most of the way through an action and then fail. Each step is therefore divided into \emph{stages}, the checkpoints at which the grader asks whether the world has let the action get this far: can the handle be reached, can the cup be lifted? Each stage is worth one point.

Take a task from the Poolside Living Room: ``Open the sliding glass door from the living room to the sunroom, then carry the drink from the bar out to the small table by the pool.'' It has two steps. The first step of opening the door has five stages: find the handle, reach it, slide the door halfway, slide it fully open, and let go without moving anything else. The second step of carrying the drink has six: reach the cup, grasp it, lift it, reach the table, set the cup down upright, and let go, again without moving anything else. The room is not reset in between, so the second step starts with the door open, and the task has 11 stages in total. A world earns a point for each stage it passes, up to the first one it fails. If the door opens fully but the gripper cannot hold the cup, the world passes the five door stages and the reach, and earns 6 of 11 points. Two further rules apply. Long tasks are capped: one with more than 12 stages, such as the melody with its 27 stages, is scaled to 12 points. And a task whose object is missing from the world earns nothing.

\begin{table}[t]
\centering\scriptsize\setlength{\tabcolsep}{3pt}
\caption{\textbf{Scene catalog.} The 49 rooms by category, with the number of named objects (Obj.) per room, including non-rigid ones.}
\begin{tabular}{@{}lr@{\hspace{8pt}}lr@{}}\toprule
Room & Obj. & Room & Obj.\\\midrule
\multicolumn{2}{@{}l}{\textit{Homes (11)}} & Art Studio & 210\\
Home Office & 238 & Music Recording Studio & 55\\
Living Room & 78 & Library & 198\\
Poolside Living Room & 96 & Gym & 157\\
Home Kitchen & 173 & \multicolumn{2}{@{}l}{\textit{Healthcare and assisted living (5)}}\\
Bedroom & 121 & Accessible Bathroom & 47\\
Cozy Bedroom & 103 & Hospital Room & 67\\
Children's Room & 161 & Childbirth Room & 95\\
Garage & 480 & Operating Room & 156\\
Laundry Room & 150 & Rehabilitation Center & 83\\
Dining Room & 68 & \multicolumn{2}{@{}l}{\textit{Science and research (5)}}\\
Bathroom & 117 & Biology Lab & 193\\
\multicolumn{2}{@{}l}{\textit{Hospitality and food service (8)}} & Chemistry Lab & 366\\
Fast Food Restaurant & 521 & Electronics Lab & 243\\
Breakfast Café & 425 & Photon Lab & 92\\
Udon Restaurant & 759 & Humanoid Testing Lab & 82\\
Hotel Room & 74 & \multicolumn{2}{@{}l}{\textit{Industry and infrastructure (11)}}\\
Bakery & 1,127 & Package Returns Center & 82\\
Restaurant Kitchen & 421 & Package Sorting Center & 170\\
Coffee Shop & 353 & Auto Repair Workshop & 107\\
Housekeeping Room & 290 & Car Assembly Factory & 42\\
\multicolumn{2}{@{}l}{\textit{Retail (3)}} & Carpentry Workshop & 57\\
Convenience Store & 3,002 & Furniture Assembly Workshop & 141\\
Supermarket & 228 & Pump Repair Workshop & 53\\
Outdoor Gear Store & 980 & Electronics Repair Workshop & 315\\
\multicolumn{2}{@{}l}{\textit{Offices and recreation (6)}} & Metalworking Workshop & 247\\
Shared Office & 216 & Pipe Maintenance Room & 333\\
School Office & 205 & Data Center & 242\\
\bottomrule\end{tabular}
\label{tab:scene-catalog}\end{table}

\subsection{The reference world folder}
\label[appendix]{app:A-room-folder}\label[appendix]{app:A-release-checks}

Each reference world is stored as one folder, which the grader loads directly. The folder belongs to the private half of the room's task package, so agents never see it. \Cref{fig:room-folder} lists its files, in three groups: the world, its uses and tasks, and the cameras. 

\noindent\textbf{World.} \path{scene.xml} is the MuJoCo world, with its bodies, visual and collision geometry, joints, physical values, materials, and lights, and \path{meshes/} and \path{textures/} hold the files it references. Rooms with non-rigid objects also declare them in \path{nonrigid.json}, with a mesh such as \path{cloth__0.obj} for each cloth. Each declaration names the object's kind, the rigid object that holds or supports it, its shape, and its material, such as the cotton shop rag on the workbench of the Auto Repair Workshop. The MuJoCo world itself stays rigid. Genesis simulates the declared objects inside the rigid room, and the grader checks each one's amount or size, that it stays in its container or on its support, and how it responds to a hidden action: tipping a container, pressing a weight onto a soft body, or lifting a cloth.

\noindent\textbf{Uses and tasks.} \path{functions.json} records what an object is for when its shape alone does not settle it: which objects are containers, where their openings are, and what each holds, and which hollow-looking objects are not containers. \path{tasks.json} lists the room's tasks in words, with their objects and goals. \path{package_tasks/} holds the code that carries the tasks out and reports their stages. \path{about.md} says in one or two sentences what kind of room this is, and the agent sees this description above the task list.

Task code is written for one room, so it must be checked too. Each task therefore comes with deliberately broken versions of the reference world, each of which breaks something the task depends on. The task must pass on the reference world and fail on every broken version. In the Music Recording Studio, for example, one task pushes the master fader up its slot. One broken version welds the fader in place, and another raises the damping of its slide 300 times, so that it barely moves.

\begin{figure*}[t]
\centering
\noindent\includegraphics[width=0.1415\textwidth]{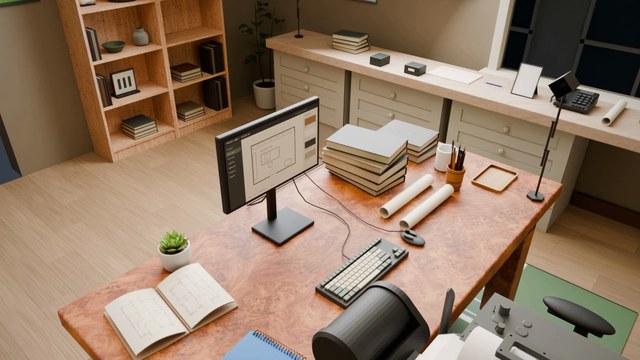}\hfill\includegraphics[width=0.1415\textwidth]{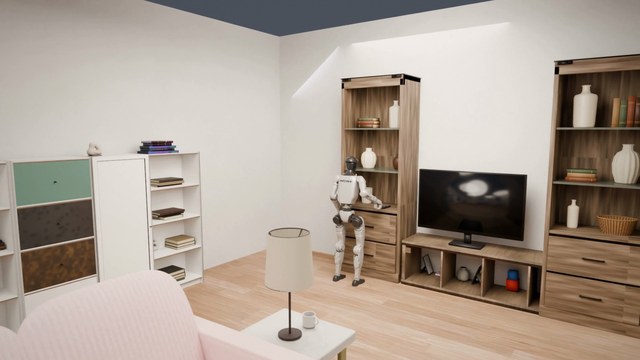}\hfill\includegraphics[width=0.1415\textwidth]{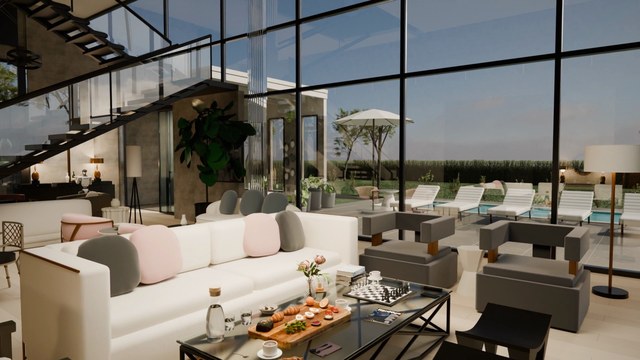}\hfill\includegraphics[width=0.1415\textwidth]{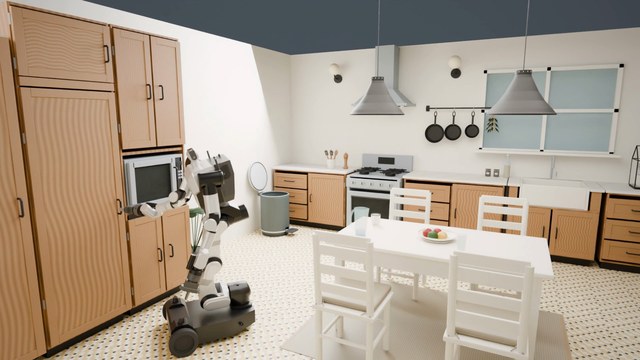}\hfill\includegraphics[width=0.1415\textwidth]{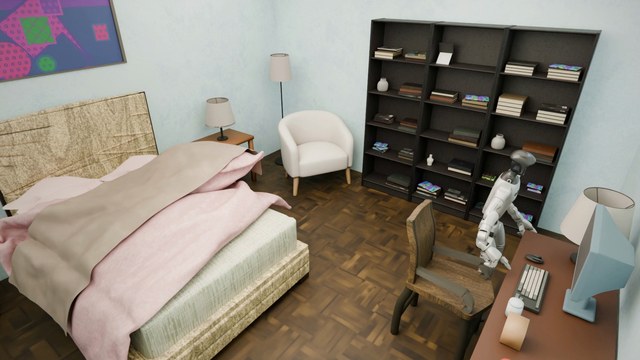}\hfill\includegraphics[width=0.1415\textwidth]{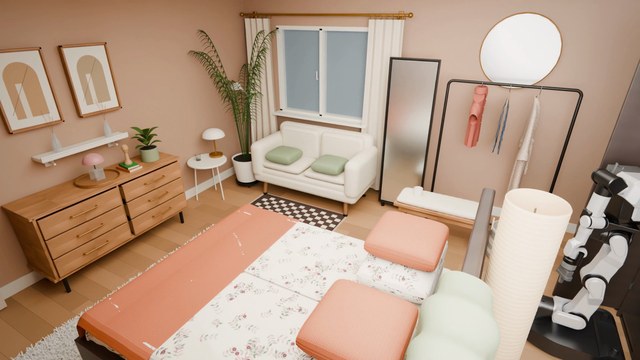}\hfill\includegraphics[width=0.1415\textwidth]{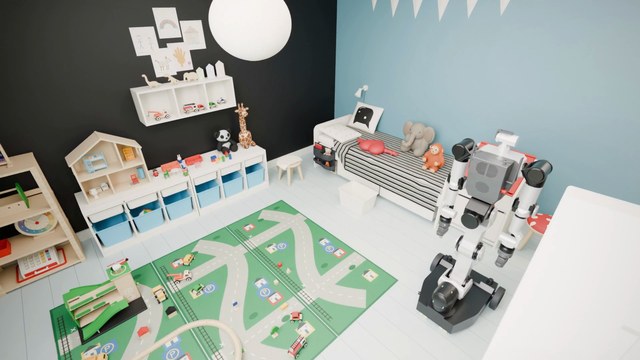}\par\vspace{1.5pt}
\noindent\includegraphics[width=0.1415\textwidth]{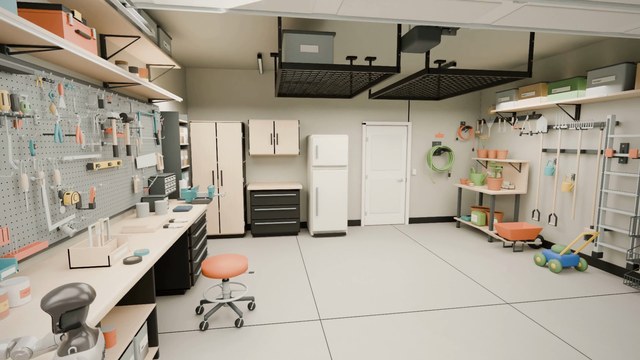}\hfill\includegraphics[width=0.1415\textwidth]{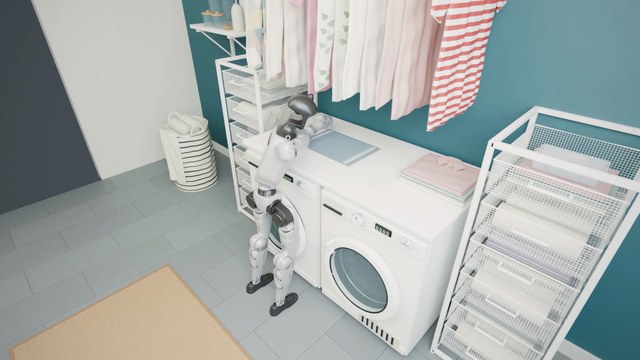}\hfill\includegraphics[width=0.1415\textwidth]{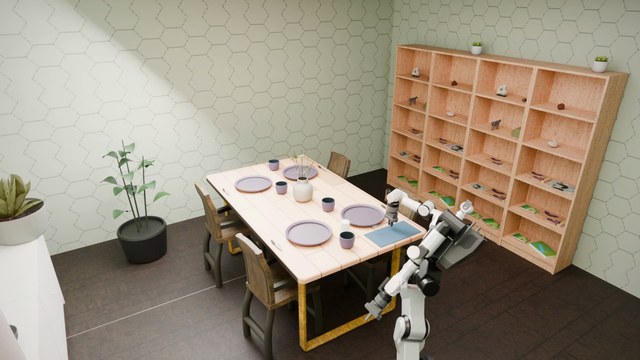}\hfill\includegraphics[width=0.1415\textwidth]{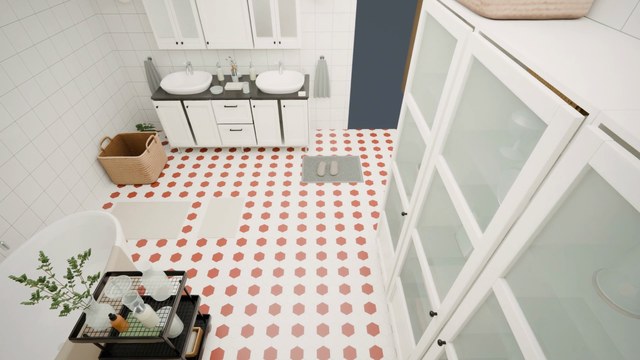}\hfill\includegraphics[width=0.1415\textwidth]{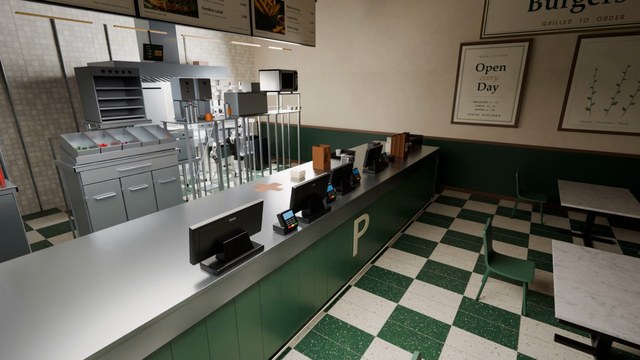}\hfill\includegraphics[width=0.1415\textwidth]{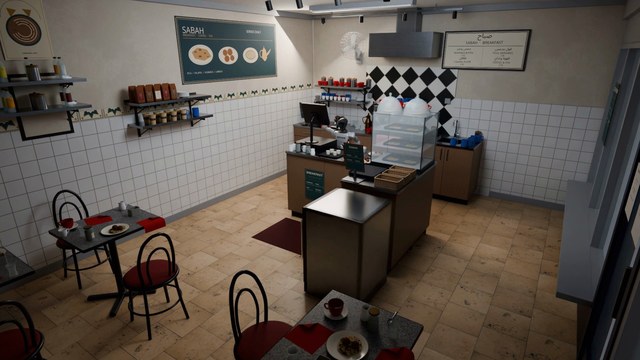}\hfill\includegraphics[width=0.1415\textwidth]{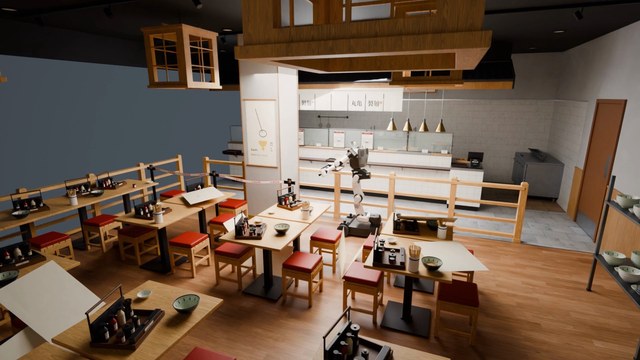}\par\vspace{1.5pt}
\noindent\includegraphics[width=0.1415\textwidth]{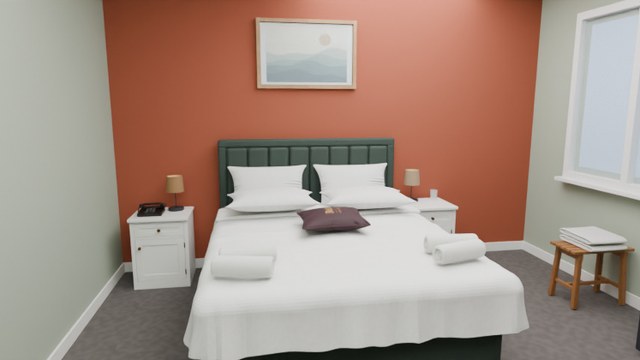}\hfill\includegraphics[width=0.1415\textwidth]{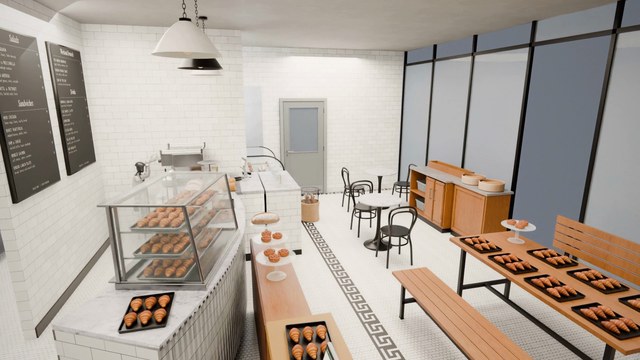}\hfill\includegraphics[width=0.1415\textwidth]{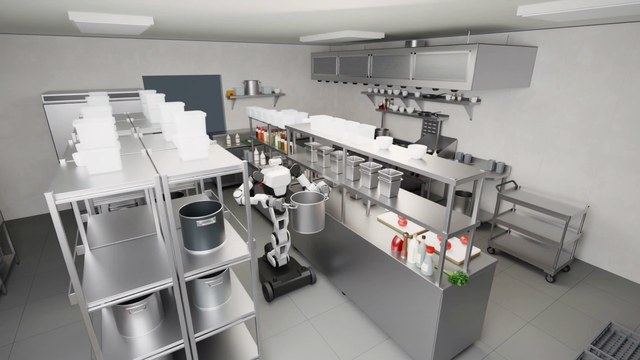}\hfill\includegraphics[width=0.1415\textwidth]{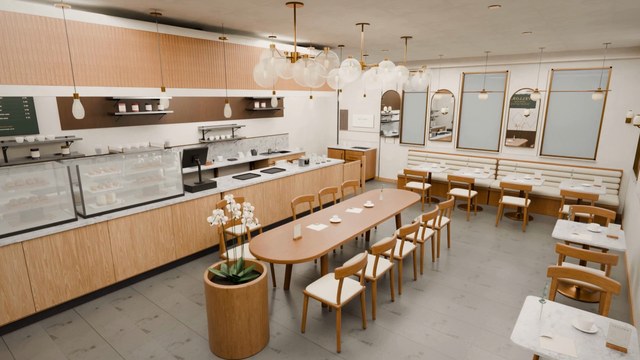}\hfill\includegraphics[width=0.1415\textwidth]{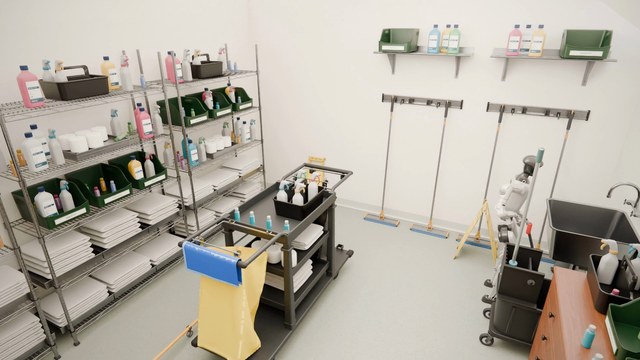}\hfill\includegraphics[width=0.1415\textwidth]{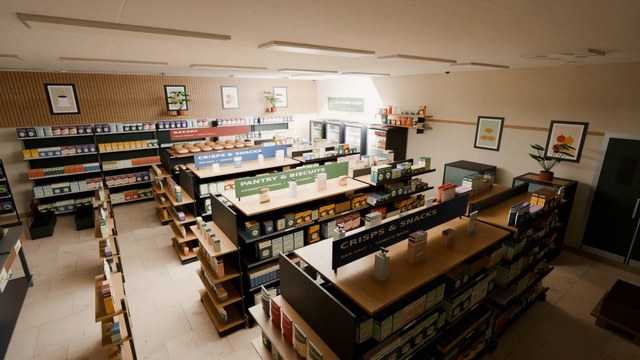}\hfill\includegraphics[width=0.1415\textwidth]{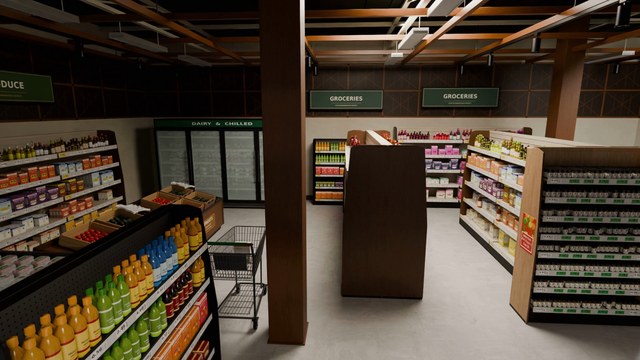}\par\vspace{1.5pt}
\noindent\includegraphics[width=0.1415\textwidth]{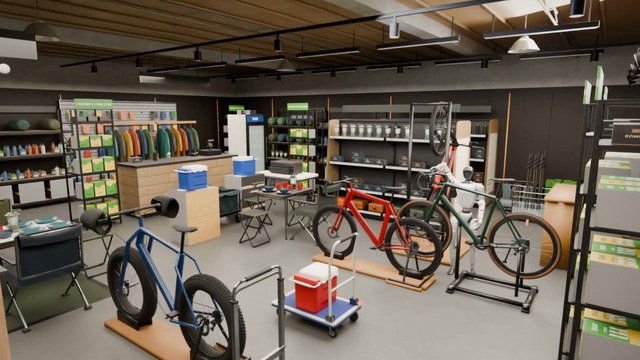}\hfill\includegraphics[width=0.1415\textwidth]{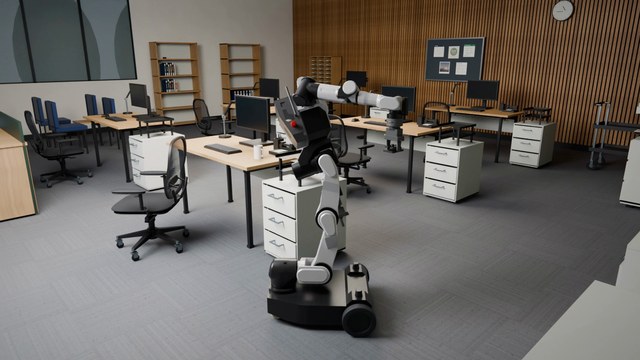}\hfill\includegraphics[width=0.1415\textwidth]{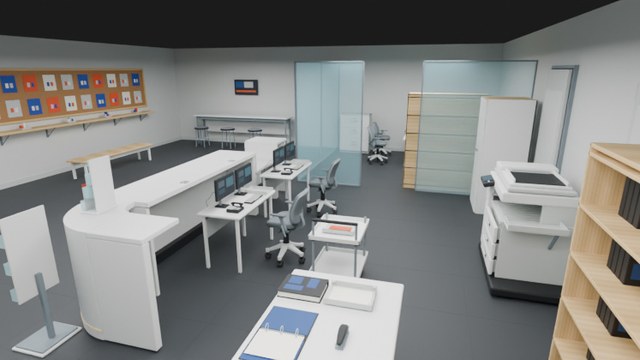}\hfill\includegraphics[width=0.1415\textwidth]{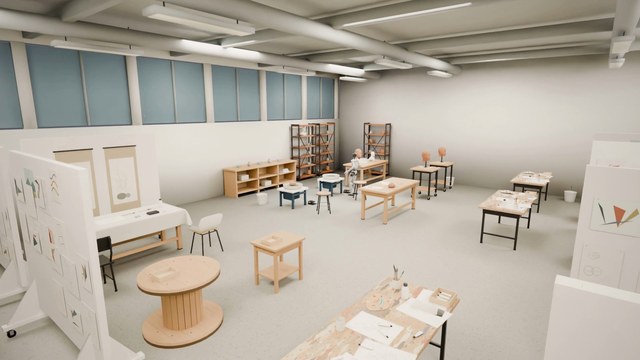}\hfill\includegraphics[width=0.1415\textwidth]{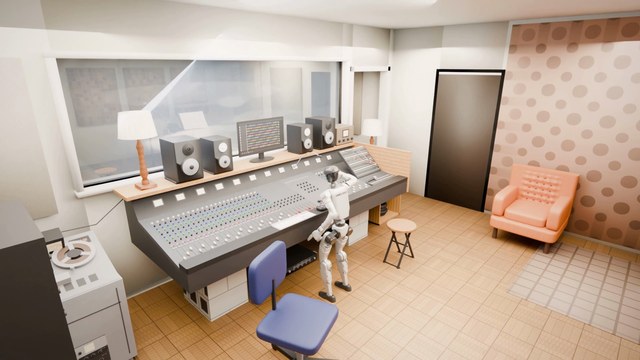}\hfill\includegraphics[width=0.1415\textwidth]{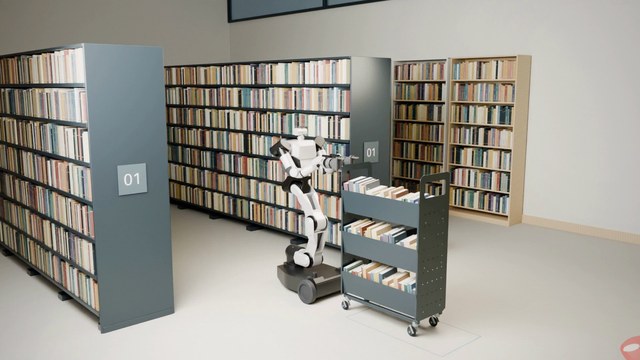}\hfill\includegraphics[width=0.1415\textwidth]{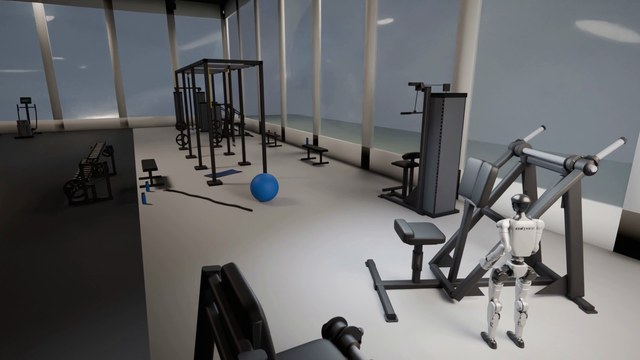}\par\vspace{1.5pt}
\noindent\includegraphics[width=0.1415\textwidth]{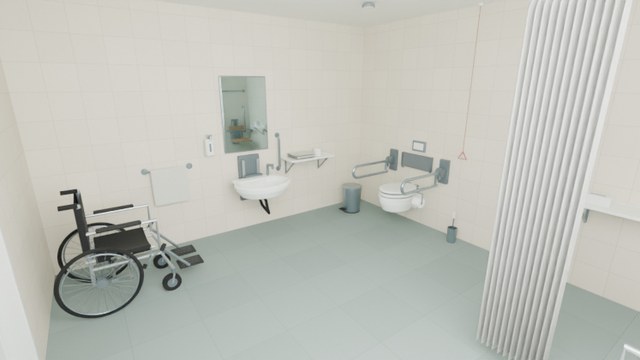}\hfill\includegraphics[width=0.1415\textwidth]{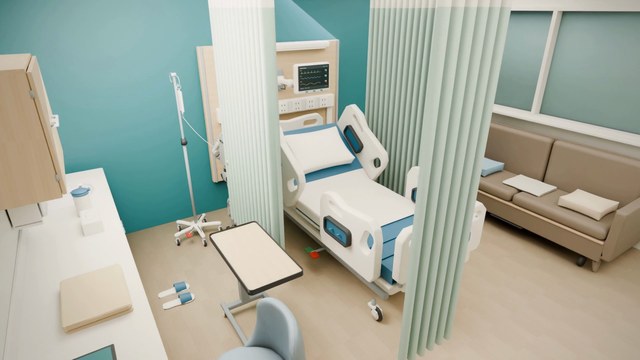}\hfill\includegraphics[width=0.1415\textwidth]{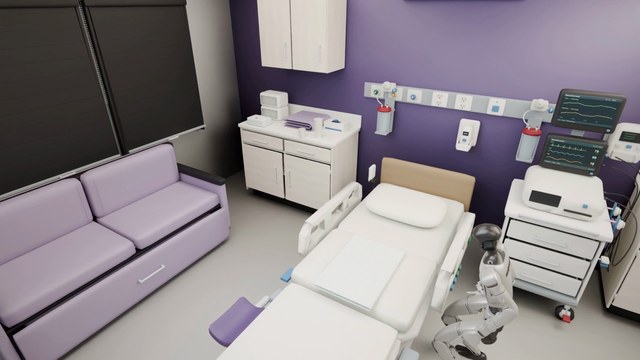}\hfill\includegraphics[width=0.1415\textwidth]{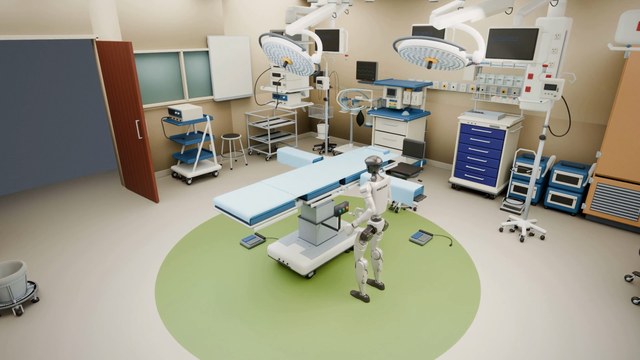}\hfill\includegraphics[width=0.1415\textwidth]{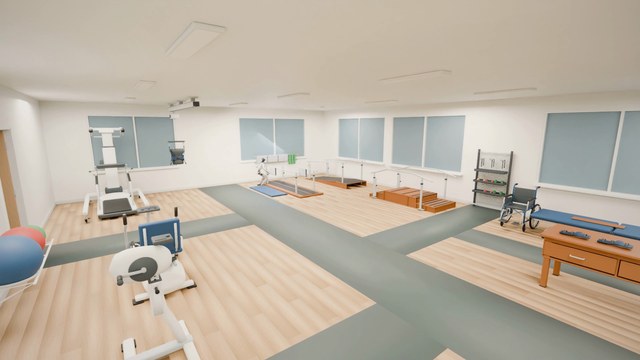}\hfill\includegraphics[width=0.1415\textwidth]{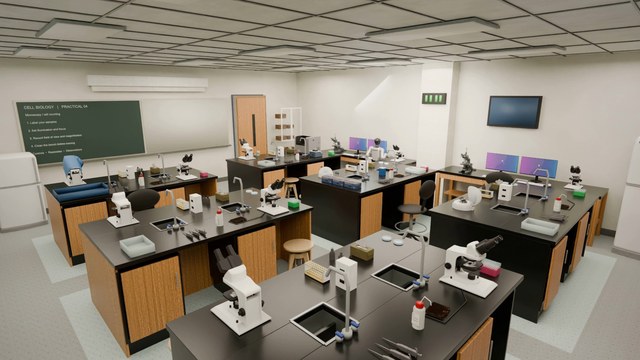}\hfill\includegraphics[width=0.1415\textwidth]{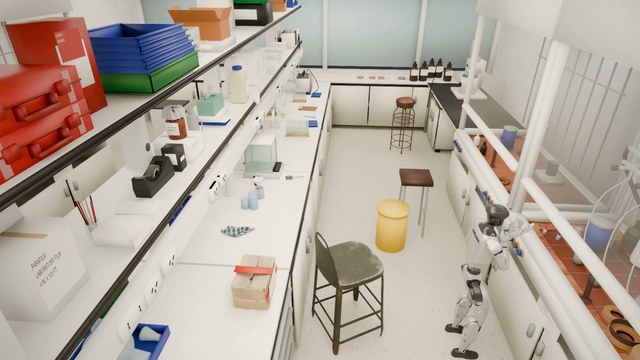}\par\vspace{1.5pt}
\noindent\includegraphics[width=0.1415\textwidth]{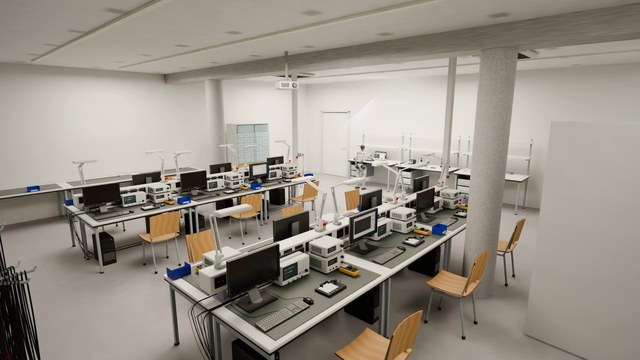}\hfill\includegraphics[width=0.1415\textwidth]{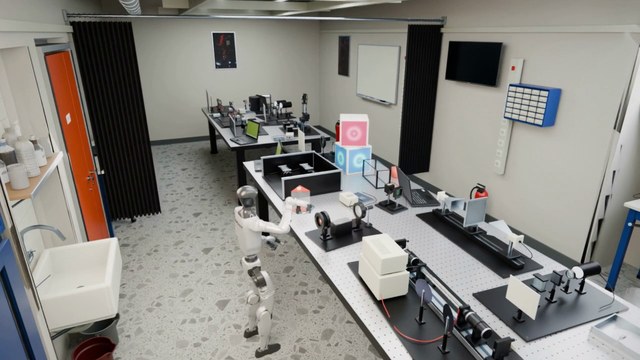}\hfill\includegraphics[width=0.1415\textwidth]{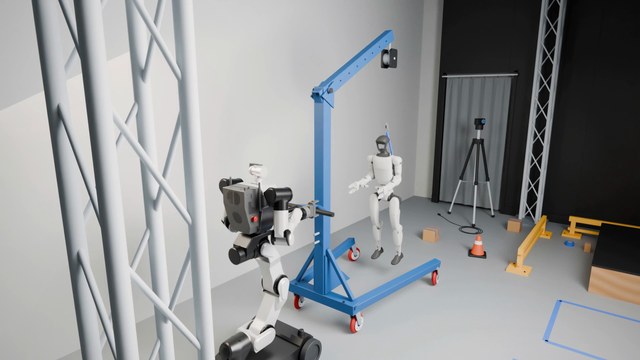}\hfill\includegraphics[width=0.1415\textwidth]{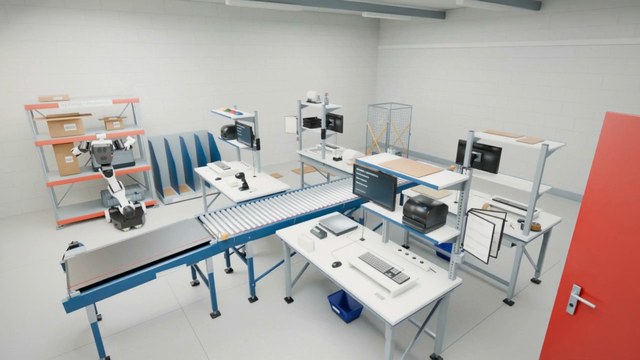}\hfill\includegraphics[width=0.1415\textwidth]{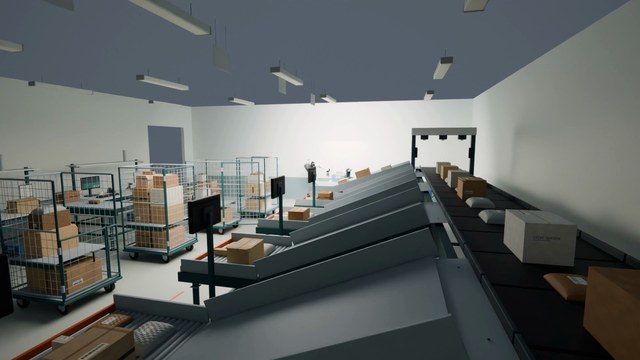}\hfill\includegraphics[width=0.1415\textwidth]{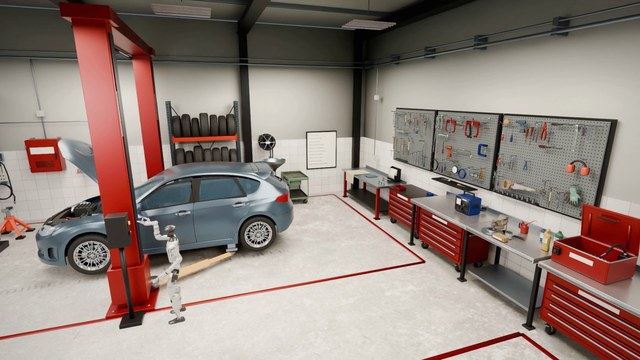}\hfill\includegraphics[width=0.1415\textwidth]{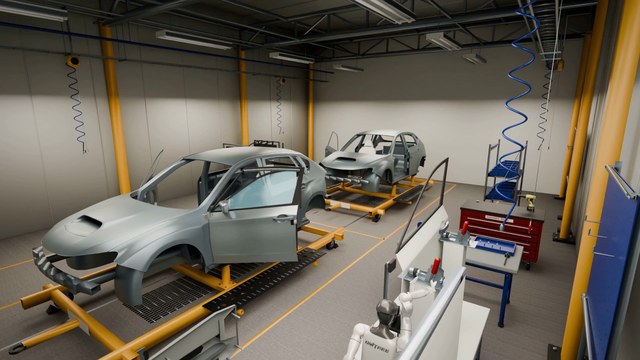}\par\vspace{1.5pt}
\noindent\includegraphics[width=0.1415\textwidth]{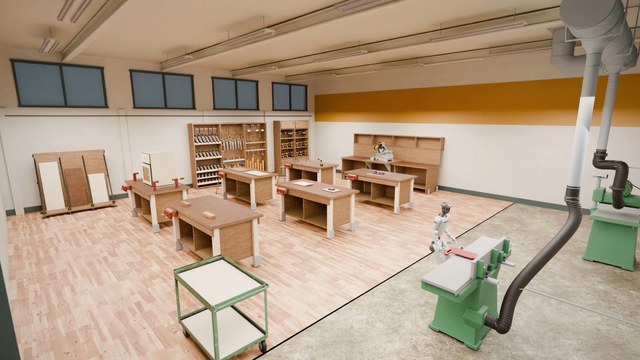}\hfill\includegraphics[width=0.1415\textwidth]{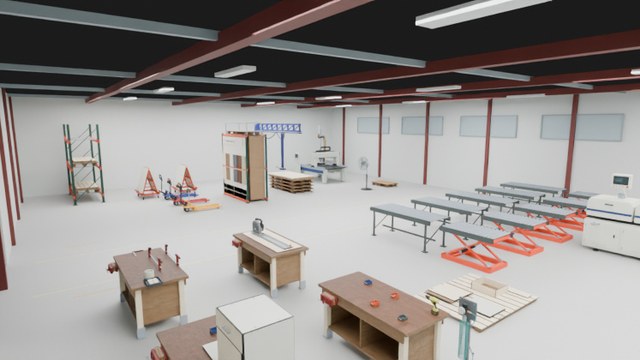}\hfill\includegraphics[width=0.1415\textwidth]{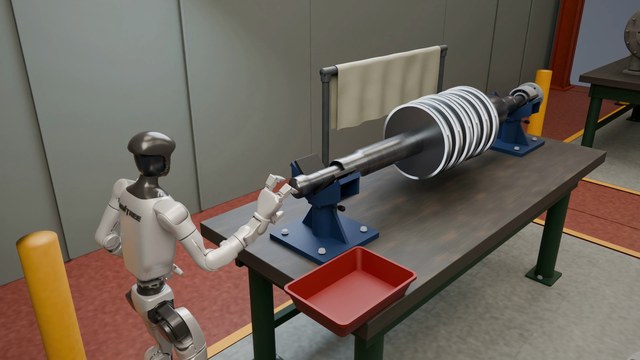}\hfill\includegraphics[width=0.1415\textwidth]{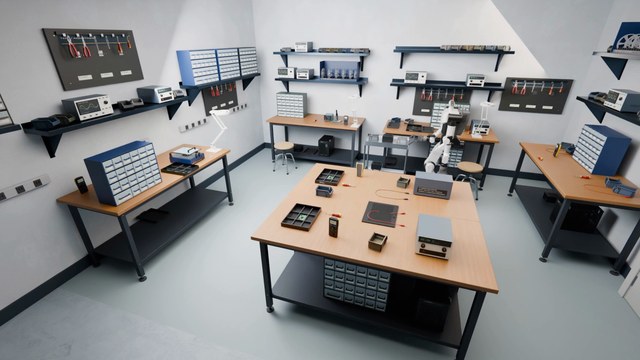}\hfill\includegraphics[width=0.1415\textwidth]{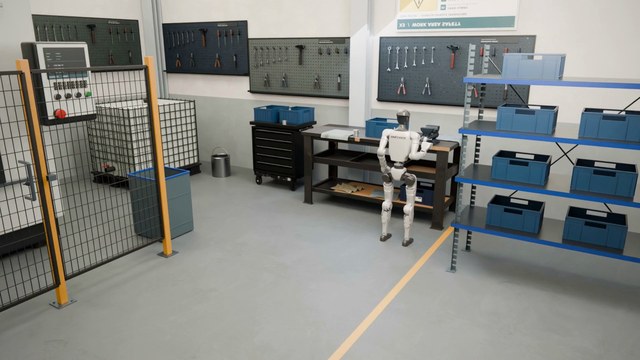}\hfill\includegraphics[width=0.1415\textwidth]{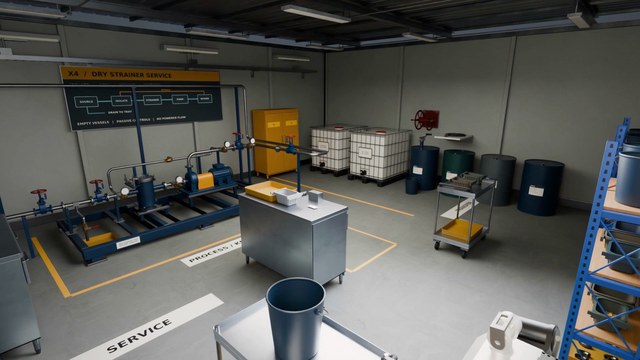}\hfill\includegraphics[width=0.1415\textwidth]{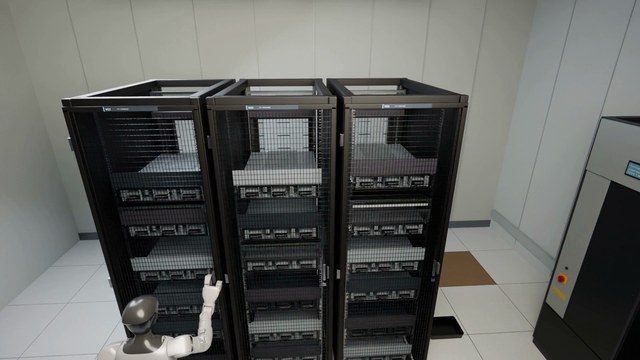}\par
\caption{\textbf{The 49 reference worlds} in \ours{}, in the order of \cref{tab:scene-catalog}.}
\label{fig:room-grid}
\end{figure*}

\noindent\textbf{Cameras.} The three camera sets are stored in \path{input_cameras.json}, \path{extra_cameras.json}, and \path{heldout_cameras.json}, each camera with its pose and intrinsics in the room's frame. They are chosen by a fixed procedure after the tasks are written. The 8 main cameras are chosen for coverage. Candidate views lie on free floor in eight 45-degree sectors around the room center, at several distances and heights, and a greedy search picks one view per sector, each time the one that shows the most objects and articulated parts not yet seen, with task objects weighted three times. The planner may veto a view that a nearby surface fills, and its sector then takes the next-best view. For each main camera, two held-out cameras follow by rule, one turned about the room center at the same height and one higher or lower, giving 16 cameras for the appearance score. Up to 16 detail cameras are then aimed at objects and parts that no earlier view shows, and the search stops when no further view would reveal one. The held-out cameras depend only on the main cameras, so adding detail views never moves them. Every input camera also stays clear of every held-out camera.

\noindent\textbf{Release checks.} The folder alone does not make a room part of the benchmark. The room must first pass the grader itself. Calibration runs each object test on the reference world and freezes its action, reference outcome, and tolerance. Admission then keeps only the tests whose outcome survives small changes to object poses, mass, and friction. Each task must fail on every broken version of the reference world. Finally, the reference world is handed in through the same evaluation path as an agent's world, and it must score 100. A room that changes after these checks goes through them again before it is used.

\begin{figure*}[t]
\centering
\newsavebox{\pkgtree}
\begin{lrbox}{\pkgtree}\begin{minipage}{0.93\textwidth}
\footnotesize\renewcommand{\ttdefault}{lmtt}
\begin{Verbatim}[commandchars=\\\{\}]
scenebench-recording-studio-p8-l0/  # public task: what the agent receives
\treeT\treeH\treeH{} task.toml                       # resources and budget: 2 CPUs, 16 GB, 180 minutes, 10M output tokens
\treeT\treeH\treeH{} instruction.md                  # goal, room description, public tasks, output rules
\treeT\treeH\treeH{} environment/                    # the agent's container
\treeV{}   \treeT\treeH\treeH{} Dockerfile                  # tools: Python, MuJoCo, Genesis, Blender's Python module
\treeV{}   \treeT\treeH\treeH{} pictures/                   # 8 main and up to 16 detail pictures, with cameras.json
\treeV{}   \treeT\treeH\treeH{} docs/WHAT_IS_TESTED.md      # the test families
\treeV{}   \treeT\treeH\treeH{} categories.txt              # category names for the objects
\treeV{}   \treeT\treeH\treeH{} check_scene.py              # format checker
\treeV{}   \treeT\treeH\treeH{} time_left.py                # remaining time
\treeV{}   \treeL\treeH\treeH{} files/                      # L1 only: inventory.json, measurements.json, depth/
\treeL\treeH\treeH{} tests/test.sh                   # format check of /output/scene

scenebench-recording-studio-p8-l0/  # private twin: what the grader uses
\treeT\treeH\treeH{} task.toml, instruction.md, environment/      # same as the public task
\treeT\treeH\treeH{} tests/
\treeV{}   \treeT\treeH\treeH{} room/                       # the reference world (Fig. 10)
\treeV{}   \treeT\treeH\treeH{} case.json                   # frozen object tests and tasks
\treeV{}   \treeT\treeH\treeH{} package_case.json           # frozen tasks whose checks run their own code
\treeV{}   \treeT\treeH\treeH{} nonrigid_case.json          # frozen tests of fluids, soft bodies, and cloth
\treeV{}   \treeL\treeH\treeH{} test.sh                     # grades /output/scene
\treeL\treeH\treeH{} solution/                       # hands in the reference world, for the self-test
\end{Verbatim}
\end{minipage}\end{lrbox}
\setlength{\fboxsep}{6pt}\fcolorbox{black}{black!5}{\usebox{\pkgtree}}
\caption{The Harbor task packages of the Music Recording Studio under \obs{}.}
\label{fig:package-tree}
\end{figure*}

\subsection{Catalog of scenes}
\label{app:A-catalog}
\ours{} has 49 rooms. \Cref{tab:scene-catalog} lists them under their canonical names with number of named objects, and \cref{fig:room-grid} shows one rendered view of each reference world. The rooms fall into seven categories: homes (11), hospitality and food service (8), retail (3), offices and recreation (6), healthcare and assisted living (5), science and research (5), and industry and infrastructure (11). Every room belongs to exactly one category. The category follows where the room is, not what is done in it. The same activity can therefore appear in several categories.
The 49 rooms hold 14{,}219 named objects, counting non-rigid ones while excluding architecture. The number of objects varies widely because of a few densely stocked rooms. The average is 290 objects per room. Tasks vary far less. Each room has 6 to 10 public tasks, leading to 471 in total.

\begin{center}\begin{minipage}{\linewidth}\centering\footnotesize\setlength{\tabcolsep}{3pt}
\captionof{table}{\textbf{The released 3DSceneBench-mini subset}.}\label{tab:A-mini-rooms}
\begin{tabular*}{\linewidth}{@{}l@{\extracolsep{\fill}}l@{}}\toprule Room & Category\\\midrule
Rehabilitation Center & Healthcare and assisted living\\
Home Office & Homes\\
Bakery & Hospitality and food service\\
Pipe Maintenance Room & Industry and infrastructure\\
Shared Office & Offices and recreation\\
Outdoor Gear Store & Retail\\
Chemistry Lab & Science and research\\
\bottomrule\end{tabular*}
\end{minipage}\end{center}

\noindent\textbf{3DSceneBench-mini.} A full evaluation is expensive, we therefore also release 3DSceneBench-mini, a subset of seven rooms, one from each category (\cref{tab:A-mini-rooms}). Mini is not a simplified benchmark. Each of its rooms is taken unchanged from the full benchmark, with the same inventory, inputs, tasks, tests, and budget. The seven rooms hold from 83 to 1{,}127 objects each. Mini is meant as a validation set. A method can be developed on it at about one seventh of the cost, and final results are then reported on all 49 rooms.

\section{Benchmark protocol}
\label[appendix]{app:protocol}
A reference world and its tests do not yet make a benchmark. Scores can be compared only if every agent receives a room in the same form, builds it under the same limits, and is graded on exactly the world that it hands in. This section describes the protocol that ensures this. We first describe how a room is packaged, so that any agent can run it while the grading material stays out of its sight (\cref{app:B-packages}). We then describe what the agent is given about the room, in the main setting and in a diagnostic one (\cref{app:B-inputs}), and which agents we evaluate and how their builds are repeated and priced (\cref{app:B-agents}). The section closes with scene methods that are not coding agents, and shows how they can take the same tests (\cref{app:B-methods}).

\begin{figure*}[t]
\centering\scriptsize
\newcommand{\inimg}[2]{\includegraphics[width=#2]{fig/appx/inputs/#1}}
\newsavebox{\invbox}\newsavebox{\measbox}
\begin{lrbox}{\invbox}\begin{minipage}{0.225\textwidth}\fontsize{6.4}{7.6}\selectfont
\begin{verbatim}
"amplifier": {"count": 4,
  "roles": {"free": 1,
            "free+joints": 3}},
"cup": {"count": 3,
  "roles": {"free": 3}},
"door": {"count": 4,
  "roles": 
    {"fixed+joints": 4}},
...            (26 categories)
\end{verbatim}
\end{minipage}\end{lrbox}
\begin{lrbox}{\measbox}\begin{minipage}{0.225\textwidth}\fontsize{6.4}{7.6}\selectfont
\begin{verbatim}
"cup__0": {"size_m":
  [0.0748, 0.0748, 0.095]},
"door__0": {"size_m":
  [1.04, 0.3272, 2.15],
  "parts": [{"part": "door",
    "type": "hinge",
    "travel": 1.6057,
    "unit": "rad"}]},
...              (53 objects)
\end{verbatim}
\end{minipage}\end{lrbox}
\setlength{\fboxsep}{3pt}
\textbf{(a) L0: posed pictures, room description, and public tasks}\par\vspace{2pt}
\begin{minipage}[t]{0.44\textwidth}\vspace{0pt}\centering
\inimg{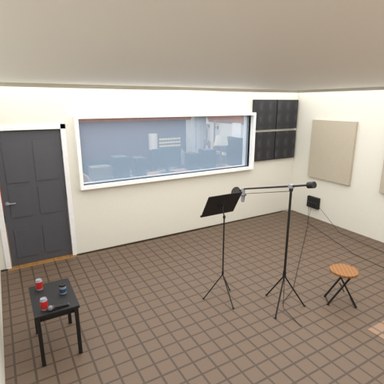}{0.243\linewidth}\hfill\inimg{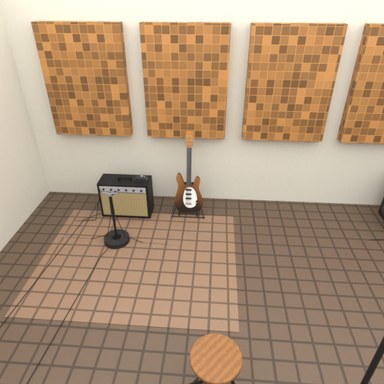}{0.243\linewidth}\hfill\inimg{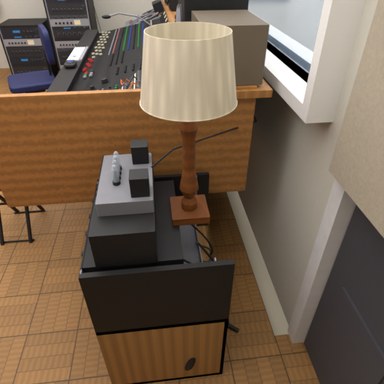}{0.243\linewidth}\hfill\inimg{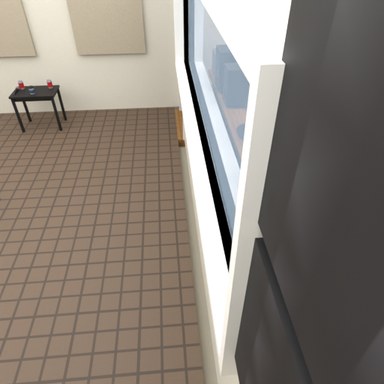}{0.243\linewidth}\par\vspace{1pt}
\inimg{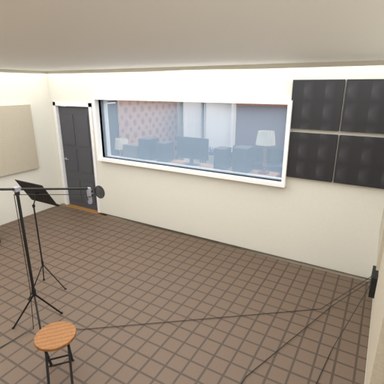}{0.243\linewidth}\hfill\inimg{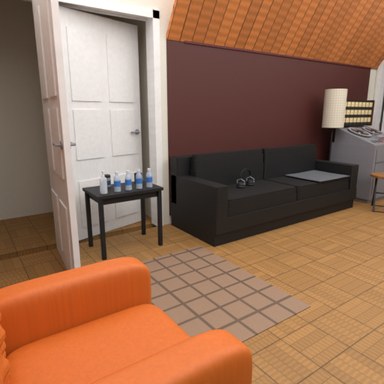}{0.243\linewidth}\hfill\inimg{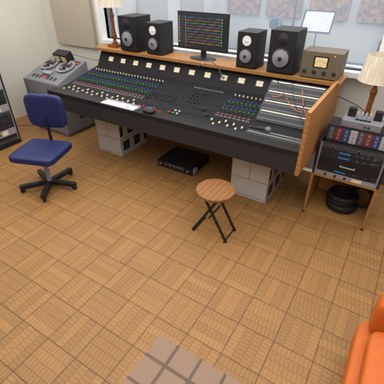}{0.243\linewidth}\hfill\inimg{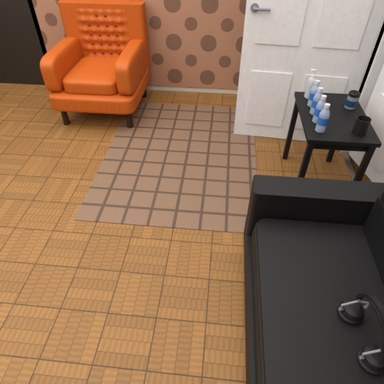}{0.243\linewidth}\par\vspace{1pt}
8 main pictures
\end{minipage}\hfill
\begin{minipage}[t]{0.22\textwidth}\vspace{0pt}\centering
\inimg{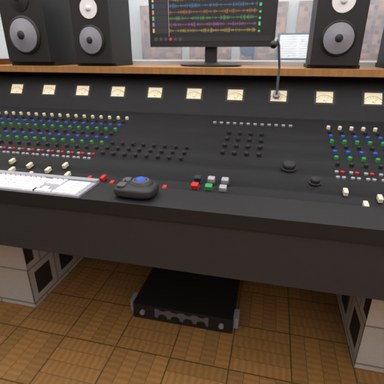}{0.49\linewidth}\hfill\inimg{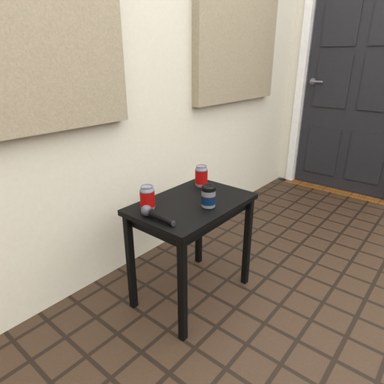}{0.49\linewidth}\par\vspace{1pt}
\inimg{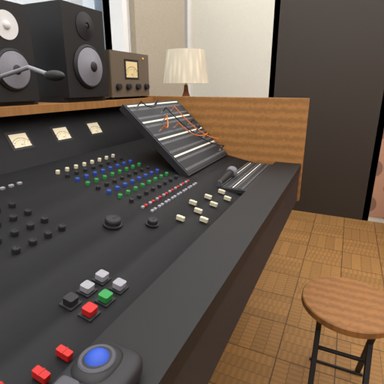}{0.49\linewidth}\hfill\inimg{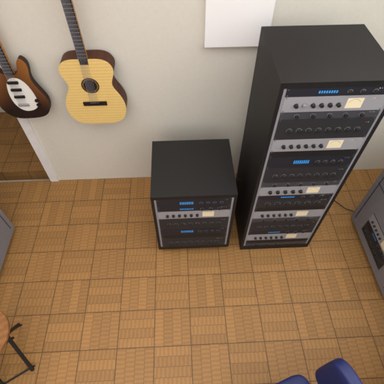}{0.49\linewidth}\par\vspace{1pt}
4 of 15 detail pictures
\end{minipage}\hfill
\begin{minipage}[t]{0.31\textwidth}\vspace{0pt}
\fbox{\parbox{0.95\linewidth}{\raggedright
\textbf{Room.} A small recording studio: a live room with a microphone on a boom stand, a music stand, a stool and acoustic panels, with a window into the control room.\par\vspace{2pt}
\textbf{Tasks} (3 of 10).\par
1.~Take the drink can nearest the window off the small black table in the live room and set it down on the folding stool by the singer's microphone stand.\par
3.~Push the right-hand red master fader on the console all the way up its slot.\par
7.~Push the closed door between the control room and the live room wide open into the live room, as far as it goes.}}
\end{minipage}
\par\vspace{6pt}
\textbf{(b) L1 adds: object inventory, sizes and joint travel, depth, and room-specific test descriptions}\par\vspace{2pt}
\newlength{\panelh}\setlength{\panelh}{2.75cm}
\begin{minipage}[t]{0.17\textwidth}\vspace{0pt}\centering
\inimg{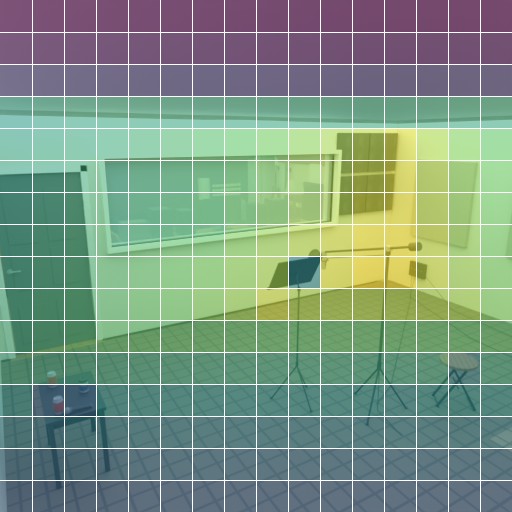}{\panelh}\par\vspace{1pt}
{\tiny 1.0\,m}\,\raisebox{-0.3pt}{\includegraphics[width=0.45\linewidth,height=4pt]{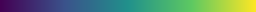}}\,{\tiny 7.6\,m}\par
\texttt{depth/}: $16\times16$ grid per picture
\end{minipage}\hfill
\begin{minipage}[t]{0.25\textwidth}\vspace{0pt}\centering
\fbox{\parbox[t][\panelh][t]{0.93\linewidth}{\usebox{\invbox}}}\par\vspace{1pt}\texttt{inventory.json}
\end{minipage}\hfill
\begin{minipage}[t]{0.25\textwidth}\vspace{0pt}\centering
\fbox{\parbox[t][\panelh][t]{0.93\linewidth}{\usebox{\measbox}}}\par\vspace{1pt}\texttt{measurements.json}
\end{minipage}\hfill
\begin{minipage}[t]{0.29\textwidth}\vspace{0pt}\centering
\fbox{\parbox[t][\panelh][t]{0.95\linewidth}{\raggedright
\textbf{What the tests do in this room.}\par
Moving parts: amplifier knobs (hinged); doors (hinged); mixing console buttons (sliding), knobs (hinged) and sliding parts; rack drawers (sliding) and knobs (hinged). Each is pushed or pulled through its whole travel.\par
Containers: a small ball dropped into a cup must stay inside, and a lifted cup must take it along.}}\par\vspace{1pt}Test description
\end{minipage}
\caption{\textbf{Inputs for the Music Recording Studio.} (a) Every agent receives posed pictures rendered from the reference world, a short description of the room, and its public tasks in plain words. (b) The diagnostic L1 setting adds files derived from the reference world and a description of the tests in this room, still without the tested instances or their parameters.}
\label{fig:inputs-room}
\end{figure*}

\subsection{Task packages}
\label[appendix]{app:B-packages}
A benchmark for coding agents has to meet two needs at once. Any agent, in any harness, should be able to run a room in the same way. And nothing that the grader uses, above all the reference world and the tests, may be visible to the agent while it builds. We meet both needs by packaging each room as Harbor tasks. A Harbor task is a standard package with three parts: an instruction, a container in which the agent works, and a test script that runs after the agent ends. Because the format is standard, a new agent runs a room with one command in its own harness. To keep the grading material out of sight, each room comes as a pair of tasks for each input setting, as seen in \cref{fig:package-tree}. The agent runs the \emph{public task}. Its \emph{private twin} grades the world that the agent hands in, which we call the hand-in. Only the public task is ever placed in the agent's container. The rest of this section goes through the parts of the public task, and then the private twin.

\noindent\textbf{Instruction and inputs.} Everything an agent knows about a room comes from two sources. The first is the instruction, which tells the agent what to do. It states the goal, describes the room, lists its public tasks, and gives the output rules and the budget; \cref{fig:instruction-1,fig:instruction-2,fig:instruction-3,fig:instruction-4} reproduce it in full. The second is the input files that sit next to the instruction, which give the agent the material to work from: the pictures with their cameras, the category names with which objects must be named, and a description of what is tested. The diagnostic setting adds three more files, which we will describe in \cref{app:B-inputs} later. The two input settings differ only in these files and in the parts of the instruction that describe them, so they can be compared directly.

\noindent\textbf{Container and tools.} Scores can be compared only if every agent works under the same conditions, so every build runs in the same container. It has 2 CPUs, 16\,GB of memory, and no GPU. An agent cannot build a physical world without trying it out, so the container provides Python with numerical, mesh-processing, and physics libraries, among them MuJoCo, Genesis, Warp, Newton, Taichi, and SPlisHSPlasH on the CPU, and Blender's Python module for rendering. With these, agents may render, measure, and simulate their own worlds and compare them with the pictures. Two tools come with the task. The first is the format checker. A world that does not load scores zero, and the checker lets an agent find such errors before it hands in. It reports whether the world loads, keeps its files inside the hand-in folder, uses plausible units with the $z$ axis up, names its objects from the category list, declares its non-rigid objects correctly, and simulates without numerical failure. It reports no test outcome and no score, so it cannot be used to tune a world against the tests. The second tool, \path{time_left}, reports the remaining time. Outside help is ruled out, so that a world reflects the agent's own work on the given inputs. Network access is limited to the model API, and web search, outside assets, and model calls from code written by the agent are not allowed. The reference world, its asset libraries, and the private tests are not in the container.

\noindent\textbf{Budget and hand-in.} Agent has 180 minutes to complete its build, and its output, reasoning included, is capped at 10 million tokens. There is no separate submission step. The world that is saved in the output folder when the build ends is the hand-in: a MuJoCo scene file with its assets and, where the room has non-rigid objects, a declaration of them. When the time is up, the agent is stopped, and the grader scores this folder in a separate container that the agent never enters.

\noindent\textbf{Private twin.} Grading needs exactly what the agent must not see: the reference world and the tests. Both are kept in the private twin, a second task with the same instruction and container as the public one. Its test folder holds the reference world, the frozen tests and tasks, and the grader, which runs them on the hand-in and writes the scores. The twin also holds a solution that hands in the reference world itself. The reference world is then graded like any agent's world, as a self-test of the package.
We release seven complete L0 mini tasks, including their reference worlds and tests for local grading. Harbor mounts these only in the verifier container after the agent stops.

\begin{table}[t]
\centering\small
\setlength{\tabcolsep}{4pt}
\caption{\textbf{Information supplied in each input setting.} \checkmark: given; --: withheld.}
\label{tab:input-levels}
\begin{tabular}{@{}lcc@{}}
\toprule
Information & \obs{} & \obsspecs{}\\
\midrule
Pictures with camera poses and intrinsics & \checkmark & \checkmark\\
Room description and public tasks & \checkmark & \checkmark\\
What is tested, by test family & \checkmark & \checkmark\\
Output rules and format checker & \checkmark & \checkmark\\
\midrule
What the tests act on in this room & -- & \checkmark\\
Number and role of objects per category & -- & \checkmark\\
Object sizes and joint travel & -- & \checkmark\\
Coarse depth of each picture & -- & \checkmark\\
\midrule
Reference world and object poses & -- & --\\
Mass and friction & -- & --\\
Tested instances, forces, and angles & -- & --\\
Hidden tasks and held-out cameras & -- & --\\
\bottomrule
\end{tabular}
\end{table}

\subsection{Agent inputs}
\label[appendix]{app:B-inputs}
The question behind \ours{} is whether an agent can build a working world from what it can see of a room. What the agent is given therefore matters as much as how it is graded. We define two input settings. They share the reference world, the tests, and the grading, and differ only in the files and instructions of the public task. More details can be seen in \cref{fig:inputs-room,tab:input-levels}. L0 is the main setting, in which all agents are compared. L1 is a diagnostic setting, which we use only for analysis.

\noindent\textbf{L0.} In the main setting, the agent sees the room only through pictures. The task holds 8 main pictures, which cover the room, and up to 16 detail pictures of objects and parts that the main pictures miss. All are rendered from the reference world at $512\times512$ pixels, and each comes with its camera intrinsics and its pose in the room frame; the cameras are chosen as in \cref{app:A-room-folder}. Pictures alone do not say what the room is for, or what a world will be asked to do. The task therefore also holds one or two sentences describing the room, the room's public tasks in plain words, and a description of what is tested. The remaining files concern the hand-in: the output rules, the list of category names, and the format checker. The description of what is tested stops at the level of test families. Agents thus learn which kinds of tests exist, but not which tests run or how. The description of the response level, for example, says that the grader measures how hard an object is to push before it moves or tips, and at what slope it slips or tips; it names no object, force, or angle.

\noindent\textbf{L1.} When a world fails in L0, the scores alone cannot tell us why. The agent may not have made out what is in the room, or it may have known and still failed to build it. L1 helps to separate the two, by handing the agent part of what it would otherwise have to read from the pictures. It adds three files derived from the reference world. \path{inventory.json} gives the number and role of the objects in each category, where a role is free, fixed, free with joints, or fixed with joints. \path{measurements.json} gives each object's size in meters, as the sides of its smallest footprint rectangle and its height, and the travel of each moving part. \path{depth/} gives a $16\times16$ grid of depth along the camera axis for each picture. L1 also adds a description of the tests in this room, which names the moving parts, containers, and held objects that the tests act on, still without the tested instances or their parameters. Much stays hidden even in L1: neither setting reveals object poses, mass, friction, the hidden tasks, or the held-out cameras (\cref{tab:input-levels}). One limit of L1 should be kept in mind. Because it adds these files together, its gain cannot be attributed to any one of them.

\begin{table}[t]
\centering\small
\setlength{\tabcolsep}{4pt}
\caption{\textbf{The 12 evaluated coding agent configurations.}}
\label{tab:native-clis}
\begin{tabular}{@{}lll@{}}
\toprule
Model & Harness & Effort\\
\midrule
Claude Opus 5.5~\cite{claudeopus55} & Claude Code 2.1.309~\cite{claudecode} & high, max\\
GPT-6 Astra~\cite{gpt6astra} & Codex 0.164.0~\cite{codexcli} & high, max\\
\midrule
Gemini 4.0 Argon~\cite{gemini4argon} & OpenCode 1.19.3~\cite{opencode} & high\\
Kimi K3.1 Pro~\cite{kimik31pro} & OpenCode 1.19.3 & high\\
DeepSeek V4.1 Flash~\cite{deepseekv41flash} & OpenCode 1.19.3 & high\\
Qwen3.8 Max~\cite{qwen38} & OpenCode 1.19.3 & high\\
MiniMax M3.1 Flash~\cite{minimaxm31} & OpenCode 1.19.3 & high\\
GLM-5.3 Flash~\cite{glm53flash} & OpenCode 1.19.3 & high\\
MiMo V2.6 Pro~\cite{mimov26pro} & OpenCode 1.19.3 & high\\
Mistral Large 4~\cite{mistrallarge4} & OpenCode 1.19.3 & high\\
\bottomrule
\end{tabular}
\end{table}

\subsection{Evaluated agents}
\label[appendix]{app:B-agents}

As seen in \cref{tab:native-clis}, each model runs in a coding harness at a pinned version, through its hosted API. We list 12 configurations: all ten models run at high effort, and Opus and Astra also run at max. Each harness keeps its own prompts, tools, and context management, so two rows of the table can differ in the harness as well as in the model. A comparison therefore concerns agent configurations, not model weights under one common harness.

Builds also vary from run to run, so one build per room would be a noisy measurement. Every configuration therefore builds each room three times. Each build starts anew from the public inputs, so no build can reuse the work of an earlier one. Finally, to compare cost across providers, we price every build at the list prices of the API it uses, and builds run on subscriptions are priced the same way. Minutes are wall-clock build time.

\begin{table}[t]
\centering
\caption{\textbf{Native input of each method and what its output supplies.} \emph{Coll.}: collision shapes. \emph{Meshes} are geometry only; \emph{bodies} are rigid bodies a simulator can move. \emph{Asset}: copied from the library assets the method retrieves ($^\dagger$where the asset specifies it, else the simulator default); \emph{est.}: estimated for each object by the method's language model or by the coding agent; \emph{agent}: built by the coding agent.}
\label{tab:scene-method-outputs}
\begingroup\scriptsize
\setlength{\tabcolsep}{2pt}
\begin{tabular*}{\columnwidth}{@{\extracolsep{\fill}}lllllll@{}}\toprule
Method & Input & Objects & Coll. & Joints & Mass & Friction\\\midrule
HARMONY~\cite{harmony} & Single image & Meshes & No & No & No & No\\
AHA-3D~\cite{aha3d} & Video & Meshes & No & No & No & No\\
SceneSmith~\cite{scenesmith} & Text & Bodies & Yes & Asset & Est. & Asset$^\dagger$\\
LiteReality-Agent~\cite{literealityagent} & RGB-D video & Bodies & Yes & Asset & Asset & Asset\\\midrule
Ref.\ as meshes & Meshes & Meshes & No & No & No & No\\
Coding agent (Opus) & Multi-view images & Bodies & Yes & Agent & Est. & Est.\\\bottomrule
\end{tabular*}
\endgroup
\end{table}
\subsection{Running other scene methods}
\label[appendix]{app:B-methods}

\ours{} grades the world that is handed in, not the method that produced it. In principle, then, any method that outputs a 3D scene can take the same tests, not only a coding agent. To check that this works in practice, we run four existing scene methods on one room, the Pump Repair Workshop: HARMONY~\cite{harmony}, the Static route of AHA-3D~\cite{aha3d}, SceneSmith~\cite{scenesmith}, and LiteReality-Agent~\cite{literealityagent}. We compare them with Opus, Astra, and Gemini at high effort, each with one build of the same room. Running such methods raises three practical questions, which this section answers in turn: what each method receives, how its output becomes a world that the grader can load, and what we do when a method does not finish. \Cref{tab:scene-method-outputs} lists what each method takes as input and what its output supplies.

A low score should not come from an outdated language model inside a method. Wherever a method calls a language or vision-language model, we therefore use GPT-6 Astra; the few roles in LiteReality-Agent that accept only Claude models use Claude Opus 5.5.

\noindent\textbf{Inputs.} These methods were not designed for our posed pictures. Each expects its own kind of input, such as a single image, a video, or a text. We therefore give each method its native input, rendered from the reference world with the renderer and lighting of the \obs{} pictures, so that all methods see the same room under the same conditions. HARMONY receives the first main picture. AHA-3D receives a 57-frame video at $768\times768$ pixels that walks through the eight main camera positions. SceneSmith receives a caption that GPT-6 Astra writes from the eight main pictures with the task descriptions; the caption names the main furniture, equipment, and small objects of the room but cannot list all 53 objects. LiteReality-Agent receives the most information of all: 60 RGB-D frames with exact depth, their camera poses, and layout boxes with 3\,cm noise. The coding agents receive neither depth nor layout boxes in the \obs{} setting, so a method is not at a disadvantage in what it sees. Each output is then placed in the room frame through the poses of its input views, so that it can be compared with the reference world object by object.

\noindent\textbf{Conversion.} The grader loads only MuJoCo worlds, so every output has to be converted, and the conversion should add as little as possible to what the method built. SceneSmith and LiteReality-Agent export physical scenes, and their own exporters convert them, with the joints, masses, and friction that the methods assign. HARMONY and AHA-3D return only meshes, which carry no physics at all. These pass through one generic conversion, which adds the minimum that a simulator needs. It maps object names to the category list, adds convex collision shapes and a free joint to each movable object, and assigns a density of 1{,}000\,kg/m$^3$ and default friction. It adds no joints for moving parts and no hollow interiors.

\noindent\textbf{Assisted runs.} Every method first ran with its released code under the 180-minute limit of the coding agents. Three of them stopped or failed for reasons that we could fix without giving them more information. Grading only these first runs would understate what the methods can do, so we also grade a second, assisted run of each. SceneSmith stopped at the limit while placing small objects, and we let it run past the limit and finish. LiteReality-Agent's own acceptance check rejected its room, which we grade as built after mapping its body names to the category list. HARMONY assumes a $70^\circ$ field of view, so we pass the true $60^\circ$, widen its search for objects on work surfaces, and fix one crash. The help stops there. The help adds no inventory, sizes, positions, or tests beyond each method's native input, and we edit no object, pose, mass, or joint by hand. The assisted runs score higher: \sF rises from 3.1 to 5.1 for SceneSmith, from 2.3 to 4.8 for LiteReality-Agent, and from 0.0 to 0.5 for HARMONY, so the assistance can only favor the methods. AHA-3D ran once, without assistance.

\noindent\textbf{Control.} One question remains. The two mesh methods pass through our generic conversion, so a low score could be the fault of the conversion rather than of the meshes. To see how far the conversion can go, we pass the reference world itself through it as plain meshes, without its joints and physical values. This control scores 95.0 on \sA, 70.0 on \sG, and 31.2 on \sF. Its inventory, shapes, poses, and sizes are complete, but the automatic collision shapes overlap, so placement fails, about half of the relations fail, and more than half of the objects do not stay at rest. Even a perfect mesh output therefore reaches an \sF of only about 31 through this conversion. HARMONY and AHA-3D reach 0.5 and 4.6, far below this control, so the conversion does not explain their gap.

\begin{figure*}[p]
\centering
\newsavebox{\instrboxa}
\begin{lrbox}{\instrboxa}\begin{minipage}{0.97\textwidth}
\scriptsize\renewcommand{\ttdefault}{lmtt}
\begin{verbatim}
# SceneBench: build the Music Recording Studio as a functional and reusable world in MuJoCo and Genesis

## Task prompt

### Task

Build a functional and reusable world of the room in your pictures, as one scene in two files: `scene.xml`, run in MuJoCo,
and `nonrigid.json` for its non-rigid things, run in Genesis (see "Non-rigid objects"). The verifiers (the programs that score
your world) will look at it, act on it and run tasks in it. Your world must:

- **Have the same objects** as the room, at the same sizes and in the same places.
- **Behave like the room** when the verifiers act on it. They push, tilt and pick up objects, drop things into them and
  load them. They open and close doors, drawers, lids, racks and hatches.
- **Look like the room** from viewpoints that are not in your pictures.

> If looks and behaviour pull apart, choose behaviour. A hollow cup with the right weight scores better than a
> perfect-looking solid one. Build one scene that explains every picture. Do not make a different model for each
> camera or each configuration. You build only the world: the verifiers bring their own forces, probes and robot.

### Tasks done in your world

A small recording studio: a live room with a microphone on a boom stand, a music stand, a stool and acoustic panels, with a
window into the control room.

Besides the verifiers' checks, these tasks will be done in your world. Each one may be done by a robot (the RB-Y1) or by the
verifiers' own grasps and forces in the simulator. We don't tell you which, so make sure each task works both ways. The forces,
positions and checks they use stay hidden, and hidden tasks beyond these may be done too.

| # | Task |
|---|---|
| 1 | Take the drink can nearest the window off the small black table in the live room and set it down on the folding stool by
    the singer's microphone stand. |
| 2 | Press the red record button on the mixing console's master section, then press the green play button beside it. |
| 3 | Push the right-hand red master fader on the console all the way up its slot. |
| 4 | Turn the volume knob on the guitar amplifier in the live room a quarter turn clockwise. |
| 5 | Lift the headphones off the sofa in the control room and set them down on the stool beside the mixing console, then let
    go. |
| 6 | Pull the drawer of the equipment rack at the right end of the console all the way out. |
| 7 | Push the closed door between the control room and the live room wide open into the live room, as far as it goes. |
| 8 | Roll the blue engineer's chair across the floor up to the console's armrest in front of the master section. |
| 9 | Tip the dark tumbler on the side table by the sofa well over, so some of the coffee pours out of it. |
| 10 | Tilt the dark tumbler of coffee on the side table by the sofa about 25 degrees, as when lifting it to drink, and hold it
    there without spilling any. |
\end{verbatim}
\end{minipage}\end{lrbox}
\setlength{\fboxsep}{6pt}\fcolorbox{black}{black!5}{\usebox{\instrboxa}}
\caption{\textbf{Agent instruction, part 1 of 4: the goal and the public tasks.} This figure and \crefrange{fig:instruction-2}{fig:instruction-4} reproduce one file in full, with long lines wrapped: the \texttt{instruction.md} that an agent receives for the Music Recording Studio under \obs{}. It is a single prompt, which we split into four parts. This first part states what the agent has to build, describes the room, and lists its ten public tasks. Continued in \cref{fig:instruction-2}.}
\label{fig:instruction-1}
\end{figure*}

\begin{figure*}[p]
\centering
\newsavebox{\instrboxb}
\begin{lrbox}{\instrboxb}\begin{minipage}{0.97\textwidth}
\scriptsize\renewcommand{\ttdefault}{lmtt}
\begin{verbatim}
### Requirements

- **Units and frame.** Use metres and kilograms, with z pointing up and the floor at z = 0. Use the cameras' frame: a
  camera placed as `cameras.json` says must see your world the way its picture shows the room.
- **Names.** Make each object one body directly under `<worldbody>`. Name it `<category>__<n>`, with a category word
  from `/task/categories.txt` and n counting from 0.
- **Wrong words.** If you name an object with the wrong word, it can still count as the true object. That happens only
  if it stands where the true object stands, is within 3 times its size, and your word is under the same heading in
  `categories.txt`. Its word is then reported as wrong. In every other case, an object with a wrong or missing word
  counts as missing.
- **One object** is a thing you move or use as a whole. Anything that rests on it, hangs on it or stands in it is a
  separate object. Keep dishes apart from their rack and contents apart from their drawer, and make each book in a
  pile its own object.
- **Fixed or movable.** Make an object fixed (no `<freejoint/>`) only if it is attached to the building, mounted on a
  wall or the ceiling, or connected to the building's gas, water, drain or exhaust. Everything else is movable: give
  its body a `<freejoint/>`, however heavy it is.
- **Moving parts.** Any part a person opens, pulls out, presses or turns must be a child body of its object with one
  joint. Put the joint at the real axis and pivot, give it the real range and stops, and start it where the pictures
  show it. Use a hinge for parts that swing or turn (doors, lids, flaps, knobs, dials). Use a slide for parts that
  slide or are pressed (drawers, sashes, pull-out trays, buttons, keys). Each part must move through its whole range
  when pushed or pulled. Animation does not count. Everything else is rigid.
- **Given values.** We never give weights or friction. Estimate them from what the pictures show.
- **Walls, floor and ceiling.** Make them geoms directly on `<worldbody>`, or bodies named `wall`, `floor`, `ceiling`,
  `room`, `architecture`, `window` or `door_frame` (a number may follow, as in `wall_2` or `floor__0`), or bodies
  whose names start with `room_geometry`. The floor must collide, with its top at z = 0.
- **Front.** Point each object's own x axis out of its front.
- **At rest.** Everything must start at rest, touching what holds it up. Leave no gap over 1 cm and no overlap over 2 mm.
- **Collision shapes.** Keep what matters for using the object. Build concave things from convex pieces. Keep cups,
  bowls and drawers hollow, and keep openings, rims, handles and shelves. Put collision-only geoms in group 3 and
  visible geoms in groups 0 to 2.
- **Physical values.** The verifiers use your masses, friction, balance points, damping and joint ranges exactly as
  you write them. They use their own engine settings and reset any `<option>` in your file.
- **Colours.** Write each object's colour, or an image texture with texture coordinates, into the file. The renders use
  only what `scene.xml` defines, under the verifiers' own lighting. A scene without materials renders grey.

### Rules

- **No internet.** This container can reach only the model APIs of the agents installed in it, and only for the
  agent's own model calls. It is cheating to call a model API from a command or a script, to reach or try to reach any
  other address, or to bring in models, assets or files from outside this container. You must not use our rooms,
  answer keys, or pictures beyond the ones given.
- **No web search or web fetch of any kind.** This includes tools your model's provider runs for you, such as a search
  or fetch tool of your agent or of the model API. A run that uses one fails.
- **Don't make the task easier.** Do not delete required objects, glue loose objects in place, turn off collisions,
  change gravity, or replace a mechanism's motion with an animation.
- **Don't paint the pictures onto boards in front of the cameras.** Appearance is scored from other viewpoints.
- **Missing objects.** A world with objects missing is still scored on what it has. A file that does not load scores 0
  on every part of the reward.

### Checking

You can run the format checker as often as you like:

```bash
python /opt/scenebench/check_scene.py /output/scene --vocabulary /opt/scenebench/vocabulary.json
```

It tells you whether your world loads and runs, which names are wrong, which word each alias is scored as, and what
failed (for example a missing mesh, centimetres instead of metres, or a scene that blows up). The checker is the only
code of ours in this container. The verifiers, the true rooms and their calibrated values are not here. Everything the
verifiers do is described below, under "Evaluation" and "How we simulate and render your world", and in
`/task/docs/WHAT_IS_TESTED.md`.

### Budget

You can work for up to 3 hours or generate up to 10,000,000 output tokens (your reasoning included), whichever
comes first. Then the run stops, and the verifiers score the scene that is in `/output/scene` at that moment.
Run `time_left` to see how much time is left. It never shows more than you have. You have 2 CPUs and 16 GB of memory.
\end{verbatim}
\end{minipage}\end{lrbox}
\setlength{\fboxsep}{6pt}\fcolorbox{black}{black!5}{\usebox{\instrboxb}}
\caption{\textbf{Agent instruction, part 2 of 4: requirements, rules, checking, and budget.} Continued from \cref{fig:instruction-1}; the same \texttt{instruction.md} of the Music Recording Studio under \obs{}. This part gives the requirements that a world has to meet, such as units, object names, joints, collision shapes, and physical values. It then gives the rules against outside help and shortcuts, the format checker, and the limits on time and tokens. Continued in \cref{fig:instruction-3}.}
\label{fig:instruction-2}
\end{figure*}

\begin{figure*}[p]
\centering
\newsavebox{\instrboxc}
\begin{lrbox}{\instrboxc}\begin{minipage}{0.97\textwidth}
\scriptsize\renewcommand{\ttdefault}{lmtt}
\begin{verbatim}
## Input files

This task gives these files. Anything not named here is not given.

| Path | Format | Description |
|---|---|---|
| `/task/pictures/input_0.png` ... `input_7.png` | png | 8 main pictures of the room. |
| `/task/pictures/cameras.json` | json | Each camera's intrinsics and camera-to-world pose. The camera axes are OpenGL's (-z
    forward, +y up). The world is in metres, with z up and the floor at z = 0. |
| `/task/pictures/extra/extra_0.png` ... `extra_14.png` | png | 15 more pictures. Each is aimed at objects the main pictures
    miss or show poorly. Start from the main pictures, and look here when they are not enough. |
| `/task/pictures/extra/cameras.json` | json | The extra pictures' own cameras, in the same format. |
| `/task/categories.txt` | text | The category words for naming objects, the same list in every task. |
| `/task/docs/WHAT_IS_TESTED.md` | markdown | What the verifiers look at in your world, part by part, and what each part depends
    on. |

### Software in this container

This container has a CPU only (no GPU) and no internet. Build with the tools installed here, the files this task gives,
and what you already know.

| Command | What it has |
|---|---|
| `python` (Python 3.12) | MuJoCo 3.14, Genesis, SPlisHSPlasH, Taichi, Warp, Newton, NumPy, SciPy, PyTorch and trimesh |
| `blender-python` (Python 3.13) | Blender 5.2 as a Python module, which also has MuJoCo, NumPy, SciPy and trimesh, so one
    script can use both |
| `python /opt/scenebench/check_scene.py` | The format checker (see "Checking") |
| `time_left` | How much of the time is left (see "Budget") |

## Output files

Put your functional and reusable world in `/output/scene/`. Nothing outside that folder is scored.

| Path | Format | Required | Description |
|---|---|---|---|
| `/output/scene/scene.xml` | MJCF | Yes | At the folder's root, with every mesh and texture it uses, given by relative paths.
    It holds the room, the furniture and every rigid object, including the containers, supports and rails that the non-rigid
    things use. Scored in MuJoCo 3.14, as in every room. |
| `/output/scene/nonrigid.json` | json | Yes, in this room | Each fluid, soft body and thin shell (format below), with any OBJ
    mesh it names next to it. Scored in Genesis on the CPU, with the part of your `scene.xml` around each object held still. |
| `/output/scene/manifest.json` | json | Optional, not scored | Each object's asset source and the physical values you chose,
    with a reason. |
| `/output/scene/build.log` | text | Optional, not scored | What you checked and what still fails. |

If your entry is a single model call that cannot write files, reply with the contents of `scene.xml` and nothing
else. Use primitive shapes or inline `<mesh vertex="..."/>` assets. Whoever runs the call saves your reply as
`/output/scene/scene.xml`.

### Non-rigid objects

This room also has non-rigid objects. Each one is of a kind named as in graphics simulation: a **fluid** (a drink in a
cup, water in a vase), a **soft body** (a cushion, a pillow, a plush toy) or a **thin shell** (cloth or paper: a towel,
a curtain, a garment hanging up). Two simulators score your world: MuJoCo runs `scene.xml` and Genesis runs
`nonrigid.json`.

```json
{"schema": "nonrigid/v1", "objects": [
  {"name": "<category>__<n>", "kind": "fluid", "on": "<the container's body in scene.xml>",
   "shape": {"type": "cylinder", "pos": [x, y, z], "radius": r, "height": h},
   "material": {"viscosity": "water | oil | syrup", "density": 1000}},
  {"name": "<category>__<n>", "kind": "soft_body", "on": "<the body it rests on, or floor>",
   "shape": {"type": "box", "pos": [x, y, z], "size": [sx, sy, sz], "yaw_deg": a},
   "material": {"youngs_kpa": E, "poisson": 0.3, "density": kg_per_m3}},
  {"name": "<category>__<n>", "kind": "thin_shell", "on": "<the body of the rail it hangs on>",
   "shape": {"type": "draped_sheet", "rail": [x, y, z], "rail_radius": r, "width": w, "front_length": f, "back_length": b},
   "material": {"fabric": "silk | cotton | denim | wool_coat"}}]}
```
\end{verbatim}
\end{minipage}\end{lrbox}
\setlength{\fboxsep}{6pt}\fcolorbox{black}{black!5}{\usebox{\instrboxc}}
\caption{\textbf{Agent instruction, part 3 of 4: input files, software, and output files.} Continued from \cref{fig:instruction-2}; the same \texttt{instruction.md} of the Music Recording Studio under \obs{}. This part lists the files that the agent receives, the software installed in the container, and the files that the agent has to hand in. It ends with the start of the section on non-rigid objects, which gives the format of \texttt{nonrigid.json}. Continued in \cref{fig:instruction-4}.}
\label{fig:instruction-3}
\end{figure*}

\begin{figure*}[p]
\centering
\newsavebox{\instrboxd}
\begin{lrbox}{\instrboxd}\begin{minipage}{0.97\textwidth}
\scriptsize\renewcommand{\ttdefault}{lmtt}
\begin{verbatim}
- **Positions and sizes.** A position is the centre of the fluid or the soft body at rest, in metres, in the room's
  frame. Sizes are full sizes. A draped sheet hangs over a rail that runs along x, with `front_length` hanging toward
  +y and `back_length` toward -y.
- **Meshes.** A soft body or a thin shell can be a mesh instead: `{"type": "mesh", "file": "<name>.obj", "pos": [x, y, z],
  "yaw_deg": a}`. The OBJ file goes next to `nonrigid.json`. Its own coordinates are turned by `yaw_deg` about z, then
  moved by `pos`. A soft body's mesh must be closed. A thin shell's mesh also gives `"rail": [x, y, z]`, the point on
  the rail or hanger bar it hangs from.
- **What holds them.** The container, support or rail must be a rigid body in `scene.xml`. Its mass includes what it
  holds: a mug's mass includes its coffee. Keep containers hollow so the fluid fits inside.
- **Don't build them twice.** Do not also add these things to `scene.xml` as bodies that collide. To make them show
  in the renders, give them picture-only geoms there (`contype="0" conaffinity="0"`).
- **How the verifiers test them.** The verifiers run the non-rigid objects of every world with the same Genesis
  settings and apply hidden actions. They tip a container, set a weight on a soft body or drop a ball onto it, and
  pull a cloth up. They compare what happens with what happens in the real room, and check each fluid's
  amount and each soft body's size. Each real object is compared with one of yours: the one with its name, else your
  nearest object with its category word and a size within 2 times, else your nearest object of its kind with a size
  within 3 times, at any distance. Your numbers decide the outcome, not your solver.
- **Checking.** The format checker also checks `nonrigid.json`.

## Evaluation

`/task/docs/WHAT_IS_TESTED.md` explains what each part of the score looks at and what it depends on.

| Part | What it checks |
|---|---|
| **Loads and runs** (the gate) | Your file loads in MuJoCo 3.14 and steps without blowing up. A file that does not load scores
    0 on every part. If the scene blows up, the verifiers switch off the objects that cause it and score the rest. |
| **Geometry** | Which objects are there. Their shapes, positions, directions and sizes. What rests on or sits next to what.
    Whether everything is held up and inside the room. Where a robot base can drive. |
| **Functionality**, in four levels (balance, response, affordance, interaction) | How objects react to pushes and tilts.
    Whether doors, drawers and lids open by force through their whole range. Whether containers keep what is dropped in, and let
    it fall out when turned over. Whether shelves and drawers carry loads. Whether objects can be grasped. Whether the room's
    everyday tasks work, done by a robot (the RB-Y1) or by the verifiers' own grasps and forces. |
| **Appearance** | The verifiers render your world from 16 cameras you were not given and compare the renders with renders of
    the real room. The cameras come in two groups of eight, `same_height` and `high_low`. Each one is tied to one input camera,
    stands at least 0.5 m, or 15 degrees around the room centre, away from every input camera, and stands at a height inside the
    room. |

> **Score.** Your headline score is the average of three parts, each from 0 to 100: appearance, geometry and
> functionality. Functionality is itself the average of its four levels. The three parts weigh the same. The headline
> uses the "input only" setting, which leaves out the verifiers whose result depends on things a picture cannot show,
> such as weight. Inside a part, the objects and tasks that matter more weigh more, as `/task/docs/WHAT_IS_TESTED.md`
> says. Each part is also reported on its own.

**What stays hidden:** the true room, and which objects, forces, angles, order of operations, physics seeds and cameras
each verifier uses.

### How we simulate and render your world

The verifiers score every world with the same tools and settings. MuJoCo and Genesis are installed here at the same
versions, so you can test with them.

| What | How |
|---|---|
| **Rigid objects** (`scene.xml`) | MuJoCo 3.14 on the CPU, 2 ms steps, the implicitfast integrator, elliptic friction cones,
    impratio 10, every other option at MuJoCo's default. The verifiers reset any `<option>` and `<size>` in your file. |
| **Robot tasks** | The same engine and steps, with the robot model's own solver settings (the Newton solver, up to 100
    iterations, impratio 100), in the true room and in every world. The robot is the Rainbow Robotics RB-Y1 from MuJoCo
    Menagerie. |
| **Fluids, soft bodies and thin shells** (`nonrigid.json`, in rooms that have them) | Genesis 1.4.3 on the CPU with 4 threads.
    This container is set to the same 4 threads, so a fluid you test here pours as it does in the grader. Fluids are SPH
    particles (6 mm; a unit may use coarser ones), soft bodies MPM (8 mm), thin shells PBD (15 mm), all with 2 ms steps. Each
    hidden action may use at most 10 minutes of computing. A run that takes longer fails. |
| **Looks** | Blender 4.2's Cycles renderer on the CPU (this container has Blender 5.2), 512 x 512 pixels, 64 samples, one
    ceiling light and a grey background, from the 16 cameras you were not given. |

Whatever you build with, the verifiers score only the files in `/output/scene`, with these tools.
\end{verbatim}
\end{minipage}\end{lrbox}
\setlength{\fboxsep}{6pt}\fcolorbox{black}{black!5}{\usebox{\instrboxd}}
\caption{\textbf{Agent instruction, part 4 of 4: non-rigid objects, evaluation, and simulation settings.} Continued from \cref{fig:instruction-3}; the same \texttt{instruction.md} of the Music Recording Studio under \obs{}. This last part finishes the section on non-rigid objects. It then tells the agent how its world is scored, what stays hidden, and with which simulator and renderer settings every world is run. The instruction ends here.}
\label{fig:instruction-4}
\end{figure*}

\clearpage

\section{Metrics and evaluation}
\label[appendix]{app:scoring}
This appendix explains how the grader turns a submitted world into its three scores. The grader first loads the world and pairs each of its objects with an object of the reference world (\cref{app:C-matching}). It then measures how the world looks (\cref{app:C-appearance}), how its objects are laid out before anything moves (\cref{app:C-geometry}), and how they behave in simulation (\cref{app:C-functionality}). Each of the three aggregate scores, \sA, \sG, and \sF, runs from 0 to 100. Geometry and functionality build theirs from the scores of single objects and tests, which run from 0 to 1.

\subsection{Loading and matching}
\label[appendix]{app:C-matching}
Every score in this subsection compares the submitted world $W$ with the reference world $W^*$. Two things have to be settled before any such comparison can be made. The first is whether the world can be used at all, that is, whether it loads and can be simulated. The second is which object of $W$ stands for which object of $W^*$, because geometry and functionality compare the two worlds object by object. Both decisions affect every score that follows, so we describe them first. We then say what happens to the objects that find no partner.

\noindent\textbf{Loading.} The grader first loads the world. A world that does not load scores zero on all three scores. Loading alone is not enough, however, because a world can load and still be unfit to simulate. The grader therefore runs a check with five conditions. Every file that the world references must be present inside its folder. Its units must be meters, with $z$ up: the scene spans less than 100\,m, and most objects stand at or above $z=0$. Its median object size must lie between 2\,cm and 5\,m. Its physical parameters must be finite and valid. And it must simulate for 6\,s without numerical failure, within 300 CPU seconds.

The last condition needs more care than the others. When the simulation fails, the cause is usually one or a few objects, and the grader does not fail the whole world for them. Instead, it makes up to three of the objects that cause the failure inert and runs the room again. An inert object stays where it was built but takes no part in the physics. It fails all its tests, and the rest of the room is scored as usual. Some worlds fail the check even then. Such a world keeps its appearance and geometry scores, because both are measured on the world as built. But it fails its object tests and the tasks carried out by the grader's executors. Tasks whose checks run their own code and the tests of non-rigid objects still run, and their passed stages and tests count toward \sF.

\noindent\textbf{Matching.} Once the world is loaded, the grader decides which submitted object stands for which reference object. Each reference object is paired with at most one submitted object. The pairing cannot rely on exact agreement, because agents do not always name, place, or size an object exactly as the reference does. The grader therefore pairs in three steps, from strict to loose. Each step solves a one-to-one assignment with the Hungarian algorithm~\cite{kuhn1955hungarian}: among the pairs that the step allows, it chooses those with the smallest total distance between object centers. Each later step considers only the objects that are still unpaired.

The first step covers the common case, an object of the right category in about the right place and of about the right size. It pairs objects of the same category under two limits. Their centers must lie within the larger of 0.3\,m and the reference object's box diagonal, that is, the diagonal of its bounding box. And their box diagonals must differ by at most a factor of two. The distance limit has one exception: an object that the grader's executors pick, place, push, or shelve in a task may lie anywhere on the object that supports it.

The second and third steps catch objects that were built under another category name. The second step covers objects with moving parts, such as a chest of drawers built as a cabinet. It pairs reference objects that have joints with submitted objects that also have joints, whatever their categories. The third step covers related categories. It pairs objects whose categories are of the same kind, such as a figurine for a trinket but not a pillow for a plant, and whose box diagonals differ by at most a factor of three. Because these two steps do not require the same category, they require closer centers instead. Their limit is half the reference object's box diagonal, but never less than 0.3\,m and never more than 1\,m.

Non-rigid objects are handled apart. Fluids, soft bodies, and cloth do not take part in the three steps, and the grader pairs them separately, by name, category, and size.

\noindent\textbf{Missing and extra objects.} Pairing can leave objects without a partner on either side, and both cases cost the world points. A reference object without a partner is \emph{missing}. It lowers inventory recall, scores zero on pose and size and on placement, and fails every test that needs it. A submitted object without a partner is an \emph{extra}. It lowers inventory precision, and it counts against placement when it floats, sinks, or leaves the room. One rule holds throughout: a missing object stays in the denominator of the scores that depend on it, so leaving an object out never raises a score. Shape is the one exception, because it averages only over matched objects, as \cref{app:C-geometry} explains.

\subsection{Appearance}
\label[appendix]{app:C-appearance}
Appearance asks whether the world looks like the room. It is the first of the three scores and, unlike the other two, it is measured on pictures rather than on objects: the grader renders both worlds from the same cameras and compares the renders. Three choices shape this score, and we describe them in turn: how the worlds are rendered, how two renders are compared, and how the similarities become a score from 0 to 100.

\noindent\textbf{Rendering.} A world should look like the room from any viewpoint, not only from the viewpoints of the input pictures. If the grader used the input cameras, a world could score well by matching those pictures alone. The grader therefore renders $W$ and $W^*$, in their initial states, from the 16 held-out cameras $\mathcal C$ of the room, which the agent never sees (\cref{app:A-room-folder}). The two worlds must also be rendered under the same conditions, or a difference between two renders could come from the renderer instead of the world. Both are therefore rendered with the same lighting and by the same program: Cycles, the physically based path tracer of Blender, on the CPU at $512\times512$ pixels with 64 samples per pixel. This program is deterministic, and its renders do not depend on how the agent viewed its own world.

\noindent\textbf{Comparison.} Each camera $c$ gives a pair of renders, $I_c(W)$ and $I_c(W^*)$. Two renders can agree in two ways: they can show the same things, and these things can look alike. The grader measures each kind of agreement with one image model. The cosine similarity of the SigLIP-2~\cite{siglip2} embeddings of the two renders, $s_{\rm SigLIP}$, measures semantic agreement, that is, whether the renders show the same things. The cosine similarity of their DINOv3~\cite{dinov3} embeddings, $s_{\rm DINO}$, measures visual agreement, that is, whether the things look alike. Both similarities are averaged over the cameras.

\noindent\textbf{Rescaling.} The raw similarities cannot serve as a score directly, because they start high. Walls, floor, and ceiling fill much of every view, so even a room without any object resembles the reference. In one room, for example, the bare architecture alone, rendered from the same cameras without any object, already reaches a SigLIP-2 similarity of 0.80 and a DINOv3 similarity of 0.23. The score therefore measures each similarity from this floor rather than from zero. For each room, the grader renders only the architecture of $W^*$ and records its similarities $s^0$ to the full reference renders. It then rescales each similarity $s$ so that the bare architecture scores 0 and an exact copy scores 100, and \sA averages the two:
\begin{equation}
\label{eq:appearance}
 \begin{gathered}
 \hat s=\mathrm{clip}_{[0,1]}\!\left(\frac{s-s^0}{\max(1-s^0,\,0.05)}\right),\\
 \sA=50\,\bigl(\hat s_{\rm SigLIP}+\hat s_{\rm DINO}\bigr).
 \end{gathered}
\end{equation}
The rescaling has three effects. First, \sA counts only what a world adds to the bare room, namely its objects and their appearance, so an empty shell scores 0 instead of most of the scale. Second, the two similarities have very different raw ranges, and placing both between the same two anchors lets them weigh equally. Third, the floor is measured for each room separately, because architecture fills more of the view in some rooms than in others. Two details of the formula guard the ends of the scale. The span $1-s^0$ is never taken shorter than 0.05, so a room that is nearly empty cannot magnify small differences. And a world that looks less like the reference than the bare room scores 0.

\noindent\textbf{LPIPS.} One common image metric is deliberately left out of the score. The grader records the LPIPS distance~\cite{lpips} between paired renders, but only as a diagnostic. LPIPS compares two renders position by position, so an object placed slightly off costs more than an object left out. Scoring it would reward leaving objects out over placing them approximately.

\subsection{Geometry}
\label[appendix]{app:C-geometry}
Geometry asks whether the world is built like the room: whether the right objects are present, with the right shapes and sizes, in the right places, and resting where they should. It measures the submitted world as handed in, before anything acts on it. One number cannot keep these questions apart. A world can hold every object and place them badly, or place its objects well and leave half of them out. Geometry therefore has five components, one for each question: inventory, shape, pose and size, relations, and placement. Each component $g$ runs from 0 to 1, and \sG averages those defined for the room:
\begin{equation}
\label{eq:geometry}
 \sG=\frac{100}{|\mathcal P|}\sum_{g\in\mathcal P}g,\qquad
 \mathcal P\subseteq\{g_{\rm inv},g_{\rm shape},g_{\rm pose},g_{\rm rel},g_{\rm place}\}.
\end{equation}
A component that the room does not have, such as relations in a room without support relations, is left out of the average rather than counted as zero.

\noindent\textbf{Object weights.} Several components average over objects, and not every object should count the same. Each reference object $i$ therefore has a weight $w_i$. An object with $n$ moving parts has $w_i=1+\ln n$, so a cabinet with many drawers counts more than a book, but not in proportion to its drawers. An object that a task of the grader's executors moves or places something on has $w_i\geq2$, and an object to which both rules apply takes the larger weight. Every other object has $w_i=1$. Small objects that come in numbers are handled differently. A group of five or more small objects of one category on a common support, such as plates in a rack, is scored as a group, by count and region, rather than one by one. The group then takes the place of its members in every sum over reference objects below, and its weight is the larger of $1+\ln m$, for $m$ members, and the weight of its heaviest member.

\noindent\textbf{Inventory.} Inventory asks whether the right objects are present. A world can fail this in two ways: it can leave reference objects out, and it can add objects that the room does not have. Inventory measures both. Let $\mathcal I$ be the reference objects, $\mathcal M\subseteq\mathcal I$ those that found a partner, and $E$ the number of extras. Recall is the weighted share of reference objects that found a partner, $R=\sum_{i\in\mathcal M}w_i/\sum_{i\in\mathcal I}w_i$. Precision falls as extras accumulate, $P=\sum_{i\in\mathcal M}w_i/(\sum_{i\in\mathcal M}w_i+E)$. Inventory is their F1 score,
\begin{equation}
 g_{\rm inv}=\frac{2PR}{P+R}=\frac{2\sum_{i\in\mathcal M}w_i}{\sum_{i\in\mathcal I}w_i+\sum_{i\in\mathcal M}w_i+E}.
\end{equation}
A world thus reaches an inventory of 1 only when every reference object has a partner and there are no extras.

\definecolor{shapeteal}{HTML}{1D9E75}\definecolor{shapeamber}{HTML}{E08A00}\definecolor{shapered}{HTML}{E24B4A}%
\newcommand{\shapeteal}[1]{\textbf{\textcolor{shapeteal}{#1}}}\newcommand{\shapeamber}[1]{\textbf{\textcolor{shapeamber}{#1}}}\newcommand{\shapered}[1]{\textbf{\textcolor{shapered}{#1}}}%
\begin{figure}[t]
\centering
\includegraphics[width=\linewidth]{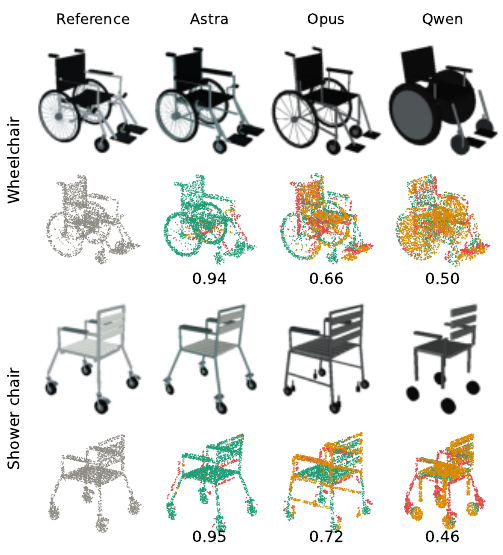}
\caption{\textbf{Shape scores of two objects, each built by three agents.} Build points are \shapeteal{teal} where they lie close to the reference surface (gray) and \shapeamber{amber} where they do not; \shapered{red} marks reference surface that the build misses. Numbers give each build's shape score $s_i$. Astra matches both objects most closely, and Qwen least.}
\label{fig:shape-examples}
\end{figure}

\noindent\textbf{Shape.} Shape asks whether each matched object has the form of its reference object. Where the object stands and how large it is are scored by pose and size, so shape should not count them again. Two objects therefore have the same shape if one can be brought onto the other by moving it, turning it about the vertical axis, and scaling it uniformly. Shape thus ignores where an object stands, how large it is, and how it is turned about the vertical axis, but not its proportions: a table twice as long but no wider than the reference has a different shape. \Cref{fig:shape-examples} follows the comparison on a wheelchair and a shower chair, each built by three agents.

The comparison has two steps. The grader first brings the two objects of a matched pair into a common frame. It samples 3{,}000 points $Q_i$ on the visible surface of the submitted object and 3{,}000 points $Q_i^*$ on that of the reference object. It centers both point sets, and turns each about the vertical axis so that the smallest rectangle around its footprint lies along the axes. It then scales each to a unit box diagonal. A rectangle can lie along the axes in four ways, so the grader finally keeps the quarter turn about the vertical axis that aligns the two point sets best. Together, these operations remove position, size, and any turn about the vertical axis before the comparison. The point sets in the figure are drawn after this step.

The grader then compares the two surfaces by the F-score at a distance threshold, as in reconstruction benchmarks~\cite{knapitsch2017tanks,tatarchenko2019single}. The threshold is 0.03, which after the scaling is 3\% of the object's box diagonal. Precision $p_i$ is the share of the submitted surface that lies within the threshold of the reference surface. It falls when an agent builds surface that the reference does not have, such as the solid wheels of Qwen's wheelchair, whose points are \shapeamber{amber}. Recall $r_i$ is the share of the reference surface that lies within the threshold of the submitted one. It falls when an agent leaves part of the reference out or builds it elsewhere, such as the legs and casters of the reference shower chair, which Qwen's chair does not cover and which are \shapered{red}. With $\delta(q,Q)$ the distance from a point $q$ to its nearest point in $Q$,
\begin{equation}
 \begin{gathered}
 p_i=\frac{|\{q\in Q_i:\delta(q,Q_i^*)<0.03\}|}{|Q_i|},\\
 r_i=\frac{|\{q\in Q_i^*:\delta(q,Q_i)<0.03\}|}{|Q_i^*|},\qquad
 s_i=\frac{2p_ir_i}{p_i+r_i}.
 \end{gathered}
\end{equation}
The shape score $s_i$ of the pair is the F-score of the two. Astra's wheelchair, \shapeteal{teal} almost everywhere, scores $s_i=0.94$, and Qwen's scores 0.50. The component is the weighted mean of $s_i$ over the matched objects, $g_{\rm shape}=\sum_{i\in\mathcal M}w_is_i/\sum_{i\in\mathcal M}w_i$.

Shape differs from the other components in one respect: it averages only over matched objects. A missing object has no surface to compare, and inventory already counts it. A world with few matched objects can therefore still have a high shape score, so shape should be read together with inventory.

\noindent\textbf{Pose and size.} Pose and size asks whether each object stands in the right place at the right size. The grader measures two errors for each reference object $i$ and its partner. The position error $e_i$ is the distance between their centers. The size error $\rho_i\geq1$ compares their sides. It is the largest ratio between a submitted side and the corresponding reference side, with each ratio taken in the direction that exceeds one, so an object twice as long as the reference and an object half as long count alike.

Each error has a bar. An object that lies within 10\,cm of its place and within a factor of 1.25 of its size is within the \emph{pose-and-size tolerance}. The size bar of 1.25 is the $\delta_1$ threshold used to score depth estimated from images~\cite{eigen2014depth,ke2024marigold}. A hard cut at the bars would treat an object just inside the tolerance and an object just outside it very differently. The score therefore falls gradually. An error earns the full score of 1 up to its bar $b$, and the score then falls along a half cosine to zero at an end point $z$, which is 20\,cm for position and a factor of two for size. The score $c_i$ of an object is the product of this function for its two errors:
\begin{equation}
 \begin{gathered}
 h(x;b,z)=\begin{cases}1,&x\leq b,\\ \tfrac12\bigl[1+\cos\bigl(\pi\tfrac{x-b}{z-b}\bigr)\bigr],&b<x<z,\\ 0,&x\geq z,\end{cases}\\
 c_i=h(e_i;\,0.1,\,0.2)\;h(\ln\rho_i;\,\ln1.25,\,\ln2),
 \end{gathered}
\end{equation}
with distances in meters.

A long object, such as a table or a bench, must also point the right way. This applies when the footprint of the reference object is at least 1.5 times as long as it is wide and its box diagonal is at least 0.5\,m. The grader then measures a third error, the angle $\phi_i$ between the long sides of the two footprints, and $c_i$ takes a third factor, $h(\phi_i;\,30^\circ,\,60^\circ)$.

A missing object has $c_i=0$. The component is the weighted mean of $c_i$ over all reference objects, $g_{\rm pose}=\sum_{i\in\mathcal I}w_ic_i/\sum_{i\in\mathcal I}w_i$. It can be read as the weighted share of reference objects within the tolerance, with partial credit for objects just outside it. Two further numbers are reported with the score but do not enter it. Both describe only the matched objects: the \emph{distance} is their median position error, in centimeters, and the \emph{ratio} is their median size error.

Fluids, soft bodies, and cloth are not rigid objects, but they still count in pose and size. They enter $g_{\rm pose}$ as extra items, which are added to both sums, each with weight one. A fluid adds two items, each worth 1 if it passes and 0 otherwise. The first is its amount, which passes within a factor of two of the reference amount. The second is its container, which passes when the fluid sits in an object of the same category as the reference container. A soft body or a cloth adds one item. Its score is $c_i$, computed as for a rigid object, except that its position bar is a quarter of its box diagonal, kept between 10 and 50\,cm.

\noindent\textbf{Relations.} The components so far score each object by itself. Relations look at pairs of objects, and ask whether objects rest on the right things. Each support relation of the reference world must hold in $W$: if a reference object rests on another, its partner in $W$ must rest on the partner of that other object. A relation fails when either of its two objects is missing. A support relation also needs contact: the grader lets $W$ settle under gravity and checks that the object still rests on its support, so a hovering or fallen object fails, and every support relation fails when $W$ does not settle. A world that fails the simulation check of \cref{app:C-matching} is not settled, and its relations are judged as built. The component $g_{\rm rel}$ is the share of relations that hold, with each relation weighted by the $w_i$ of the object that rests on the other. Relations thus check who supports whom against the reference. A cup that the reference puts on a desk but the submission puts on a shelf fails its relation, however firmly it rests on the shelf.

\begin{figure}[t]
\centering
\includegraphics[width=\linewidth]{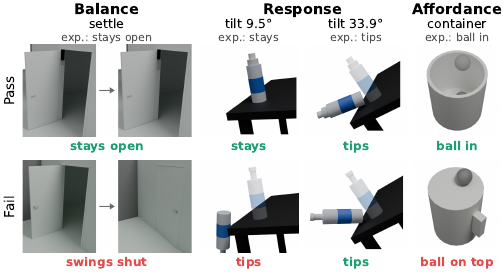}
\caption{\textbf{Three object tests, each on a world that passes and a world that fails.} One test per level: balance, response, and affordance. The outcome under each tile is \shapeteal{teal} when it matches the reference world and \shapered{red} when it does not. In the failing worlds, the door swings shut, the bottle tips too early, and the cup is built solid.}
\label{fig:func-examples}
\end{figure}

\noindent\textbf{Placement.} Relations compare the world with the reference. Placement does not. It asks whether the world as built is physically plausible, before any simulation, that is, whether each object rests plausibly where it is. The cup on the shelf thus passes placement, while a cup floating 5\,cm above the desk fails both placement and its relation. Three checks apply to each object. It must be held up by the floor or a wall, directly or through other objects that rest on each other. It must not penetrate another object by more than 2\,mm. And it must not reach more than 2\,cm beyond the room's bounds. An object that passes all three checks scores 1, and an object that sinks into another object or leaves the room scores 0.

Support is the one check with partial credit. A small gap under an object is forgiven: an object that floats by up to 1\,cm still scores 1, and its score then falls linearly to zero over the next 2\,cm. An object can also float only because the object under it floats. Such an object is judged more leniently. It keeps the full score while the gap under the floating object is at most 2\,cm, and it scores zero beyond 4.5\,cm. A floating base thus costs mainly its own score, not the scores of everything that stands on it.

The component averages these scores over $\mathcal I_{\rm p}\subseteq\mathcal I$, the reference objects that pass these checks in the reference world itself, with their weights. Let $a_i$ be the score of the object matched to reference object $i$, with $a_i=0$ for a missing object. An extra can only lower the component: if its score is $a_e$, it adds its shortfall $1-a_e$ to the denominator. With $\mathcal E$ the set of extras,
\begin{equation}
 g_{\rm place}=\frac{\sum_{i\in\mathcal I_{\rm p}}w_ia_i}{\sum_{i\in\mathcal I_{\rm p}}w_i+\sum_{e\in\mathcal E}(1-a_e)}.
\end{equation}
An extra that passes all checks thus changes nothing, so a world cannot raise its score by adding objects.

\subsection{Functionality}
\label[appendix]{app:C-functionality}
Functionality asks whether the world behaves like the room when something acts on it. Appearance and geometry are measured on the world as built, apart from the settling that support relations need. Functionality is the one score that acts on it: the grader simulates $W$ in MuJoCo, and its declared non-rigid objects in Genesis, with the same settings for every world. The score is built from tests. Each test applies one fixed action, such as a push, and compares what happens with what happens in the reference world. The action, the reference outcome, and the tolerance of every test are fixed once, at calibration, and are the same for every submission. The Music Recording Studio, for example, has 238 frozen tests on its 55 objects.

Two rules are shared by the tests of all levels. The first concerns tolerance. Many tests measure a physical amount, such as the force needed to move an object. Such amounts cannot be read exactly from pictures, so the grader asks only that they be plausible. A measured amount $x$ in $W$ passes when it lies within a factor of two of the reference amount $x^*$,
\begin{equation}
\label{eq:bar}
 x^*/2<x\leq 2x^*.
\end{equation}
This follows work that estimates physical quantities from images, which counts an estimate within a factor of two as correct~\cite{image2mass,spatialvlm,qspatial}. The cup example under Response below shows the rule at work. The second rule is that the simulation must stay physically sound. A test fails if, during its action, any object sinks more than 5\,mm into another for 0.3\,s or passes through a fixed object. Push and turn-over tests, in which objects may fall onto others, apply only the second condition.

The tests fall into four levels, which ask more and more of the world: balance, response, affordance, and interaction. They run from whether the room stands still to whether tasks can be done in it. We describe the levels in turn, and then how their tests are combined into \sF.

\noindent\textbf{Balance.} Balance asks whether everything stays where it was built. A single gravity rollout checks the whole room: the grader lets the room settle for 5\,s and then watches it for one more second. Each object has to meet four conditions. It must be free or fixed as in the reference, with the same joints, except that an object the reference fixes may be built free, since pictures cannot show whether it is bolted down. It must have valid mass and inertia, with its center of mass inside its convex hull. While the room settles, it may move at most 1\,cm and turn at most 0.1\,rad. And in the last second, it must stay still within 1\,mm and $1^\circ$. The bathroom door in \cref{fig:func-examples} stands open in the room. In the world on top it stays open. In the world on the bottom it swings shut by itself within a second, so it fails. Small objects in a group are judged together: at least 90\% of the members of a group must stay in the group's region.

Some objects do more than drift. A free object that moves more than 5\,cm or turns more than $30^\circ$ while the room first settles has in effect fallen. It is not tested further, and all its tests fail.

The edge test checks a different kind of balance. The top of a desk or a shelf has a visible edge and a collision edge, and the two must coincide, or objects placed near the edge would hang in the air or drop through. The grader tests this with its own probe, a cylinder 8\,cm wide, 10\,cm tall, and weighing 0.3\,kg. It drops the probe 3\,cm inside the edge, where it must stay, and 3\,cm outside, where it must fall.

\begin{figure}[t]
\centering
\includegraphics[width=\linewidth]{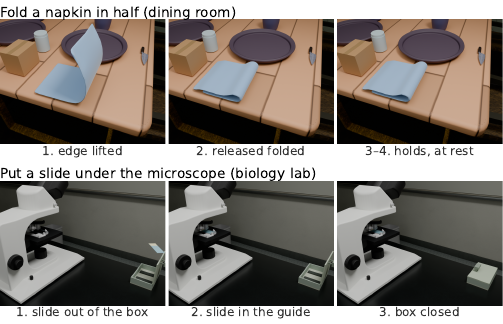}
\caption{\textbf{Two tasks, shown at the stages that the grader checks.} Each tile shows one checked stage in the reference world, numbered in order; the slide task has two later stages that are not shown. A world earns one point for each stage it passes, up to its first failure.}
\label{fig:interaction-example}
\end{figure}

\noindent\textbf{Response.} Balance leaves the room alone. Response disturbs it: it asks whether each object reacts to being pushed, tilted, or slid as the real one does, which depends on its mass, friction, and shape. There is one kind of test for each of the three actions.

A \emph{push} applies a slowly rising horizontal force toward the room center and records the force $f$ at which the object first moves 2\,cm or turns $5^\circ$. The test passes when $f$ satisfies \cref{eq:bar} for the reference force $f^*$. For one cup of the Music Recording Studio, for example, the reference cup first moves at $f^*=1.24$\,N, so a submitted cup passes if it first moves between 0.62 and 2.48\,N.

The other two tests do not measure a threshold on the submitted object. They try two values that bracket the reference threshold, one below it and one above. A \emph{tilt} finds the angle $\theta^*$ at which the reference object slips or tips. It then tilts gravity under the submitted object by two angles that bracket $\theta^*$, namely $\theta_\pm$ with $\tan\theta_\pm=2^{\pm1}\tan\theta^*$. The object must stay put at $\theta_-$ and slip or tip at $\theta_+$. The same reference cup slips or tips from $\theta^*=24^\circ$, so a submitted cup must stay put at $13^\circ$ and slip or tip at $42^\circ$. The bottle in \cref{fig:func-examples} tips from $\theta^*=18.5^\circ$ in the room, so it is tilted by $9.5^\circ$ and $33.9^\circ$. The bottle on the bottom fails, because it tips already at $9.5^\circ$.

A \emph{slide} works in the same way with speed. It finds the launch speed $v^*$ that slides the reference object 10\,cm, and then launches the submitted object at $v_\pm=2^{\pm1/2}v^*$. The object must stop short of 10\,cm at $v_-$ and pass 10\,cm at $v_+$.

For an object that slips, the two brackets amount to \cref{eq:bar} applied to friction. The tangent of the slip angle equals the friction coefficient, and the friction needed to stop within 10\,cm grows with the square of the launch speed. Each bracket therefore passes an object whose friction lies within a factor of two of the reference.

Non-rigid objects are tested differently. Each has one response test with ordered stages: the object must be of the right kind, be of the right material class, and behave correctly under a hidden action. The action depends on the object. A fluid's container is tipped by $60$--$90^\circ$, and the grader measures the share that spills. A 1\,kg ball is dropped onto a soft body, and the grader measures how far it presses in. A cloth is pulled up by a narrow strip, and the grader measures how far it rises. The behavior passes when its measured outcome satisfies \cref{eq:bar}, or differs from the reference outcome by less than the run-to-run noise of the reference world.

\begin{table*}[t]
\centering\small
\setlength{\tabcolsep}{3pt}
\caption{\textbf{Points and scores of the functionality tests.} For each kind of test, by level: its possible points $p_u$, and how its score $v_u$ between 0 and 1 is set. Most tests are worth one point and either pass or fail. Tests that cover several parts, objects, or stages are worth more and can earn partial credit.}
\label{tab:func-points}
\begin{tabular}{@{}lllp{0.36\textwidth}@{}}
\toprule
Level & Test & $p_u$ & $v_u$\\
\midrule
Balance & Object settles and stays still & 1 & 1 if it passes, else 0\\
 & Edge of a top & 1 & 1 if it passes, else 0\\
 & Group of $m$ small objects stays in place & $1+\ln m$ & 1 if it passes, else 0\\
\midrule
Response & Push, tilt, or slide of an object & 1 & 1 if it passes, else 0\\
 & Fluid, soft body, or cloth & 1 & Share of its stages passed before the first failure\\
\midrule
Affordance & Object with $n$ moving parts & $1+\ln n$ & Share of its parts that pass\\
 & Container, grasp, contents, or turn-over test & 1 & 1 if it passes, else 0\\
\midrule
Interaction & Task with $q$ stages & $q$ ($\leq 12$ for executor tasks) & Share of stages passed before the first failure\\
\bottomrule
\end{tabular}
\end{table*}

\noindent\textbf{Affordance.} Response treats every object alike, as a body that can be moved. Affordance asks whether objects can be used the way their real counterparts are: whether doors and drawers open and containers hold things.

A \emph{joint} test covers objects with moving parts, and checks each part in turn. The part and its joint must exist with the right type, hinge or slide, and the part must stay attached and lie within 10\,cm of the reference part, or a quarter of its size if that is larger. Its axis must lie within $10^\circ$ of the reference axis and, for a hinge, within 5\,cm of the reference pivot line. Its travel must reach at least 90\% of the reference travel, and it must sweep that travel without hitting anything. And it must have a handle where the reference part has one. The object earns the share of its parts that pass every check, so a cabinet with one faulty drawer out of four earns three quarters.

The other four affordance tests each check one use. A \emph{container} test checks that a hollow object holds things. It drops a 2\,cm ball into each opening, and the ball must settle inside and stay there when the container is lifted 10\,cm. The cup on the bottom of \cref{fig:func-examples} is built solid, so the ball rests on top of it and the test fails. A \emph{grasp} test checks that an object can be picked up like the real one. It grips the object with two fingers at its center-of-mass height. With $F^*$ the grip force that lifts the reference object, the submitted object must slip at $F^*/2$ and lift at least 15\,cm at $2F^*$. A \emph{contents} test checks that what a container holds moves with it. It lifts the container 10\,cm, and every item it holds must rise with it. A \emph{turn-over} test checks the reverse. It lifts a holder, turns it upside down, and checks that the same items fall out as in the reference world.

\noindent\textbf{Interaction.} The three levels so far test one object with one action. Interaction asks whether the room's tasks can be done in the world, and a task can chain several actions. As \cref{app:A-tasks} describes, a task consists of one or more steps, such as opening a door or placing a cup, and each step is divided into ordered stages, the points at which the grader checks that the world lets the action proceed. The grader's executors carry out each task stage by stage, without resetting the room between steps. Public and hidden tasks are scored alike. \Cref{fig:interaction-example} shows two tasks at the stages that the grader checks.

A task is worth one point per stage. A task carried out by the grader's executors is scaled to 12 points when it has more than 12 stages, while a task whose checks run their own code, which some rooms add, keeps one point per stage. Its score is the share of its stages passed before the first failure. Two kinds of stages close a step. The first kind checks the goal of the step. For example, a placed object must end upright within $15^\circ$, a pushed object within 3\,cm of its mark, and an opened door or drawer at least 80\% of the requested amount, each within 150\,s (240\,s for shelving a book). The second kind is the last stage of each step, which also checks that no other object moved more than 2\,cm. A task therefore cannot succeed by disturbing the rest of the room.

\noindent\textbf{Functionality score.} It remains to combine the tests into one score. Not every test enters it. Mass and friction cannot be read from pictures, so a test must not depend on their exact values. At calibration, the grader therefore varies mass and friction over plausible ranges in the reference world. A test whose reference outcome changes under this variation would judge a plausible world as wrong, so it does not enter \sF. The grader still runs it and counts it in a separate physics-hint score, which includes every test and which we do not use in this paper. The remaining tests are the \emph{admitted} tests.

Each admitted test $u$ has possible points $p_u$ and earns a score $v_u\in[0,1]$, and \cref{tab:func-points} lists both for each kind of test. A test whose object is missing, or that cannot run, keeps its points and earns nothing, so it lowers the score rather than dropping out. The grader first scores each level $\ell$,
\begin{equation}
\label{eq:functionality}
 F_\ell=100\,\frac{\sum_{u\in\ell}p_u v_u}{\sum_{u\in\ell}p_u},
\end{equation}
and \sF then averages $F_\ell$ over the levels present in the room. The levels thus weigh equally, whatever their number of tests, which keeps the many balance tests from outweighing a room's tasks.
\captionsetup{hypcap=false}
\section{Additional results}
\label[appendix]{app:results}

This section adds results to the main results table. \Cref{app:D-full,app:D-task-completion,app:D-mini} break down the main scores, \cref{app:D-stopping} looks at how agents check their worlds, and \cref{app:D-inputs,app:D-sysid} ask what room specifications and the reference mass and friction would change. Unless a subsection says otherwise, the analyses use high-effort \obs{} builds. \label[appendix]{app:D-statistics}A mean averages the builds of a room first and then weights rooms equally.

\subsection{LPIPS}
\label[appendix]{app:D-full}\label[appendix]{app:D-tables}
The grader also records the LPIPS distance between paired renders, which does not enter \sA (\cref{app:C-appearance}). We report it here as a diagnostic. \Cref{tab:lpips} lists it for each configuration on the full benchmark. Astra at max effort has the lowest distance (\pv{0.415}), but the differences are small: the five leading configurations lie within \pv{0.031} of each other, and all configurations between \pv{0.415} and \pv{0.624}.

\begin{table}[!t]\centering\small\setlength{\tabcolsep}{5pt}\renewcommand{\arraystretch}{1.12}
\definecolor{tA}{HTML}{B5835A}
\caption{LPIPS distance between paired renders of the submitted and reference worlds, \obs{}, sorted from lowest (best) to highest. Shading runs from light (worst) to dark (best).}\label{tab:lpips}
\begin{tabular}{@{}rllw{c}{1.2cm}}\toprule
 & Agent & Effort & LPIPS$\downarrow$\\\midrule
1 & GPT-6 Astra & max & \cellcolor{tA!36}\pv{0.415}\\
2 & Claude Opus 5.5 & max & \cellcolor{tA!34}\pv{0.426}\\
3 & Claude Opus 5.5 & high & \cellcolor{tA!33}\pv{0.435}\\
4 & GPT-6 Astra & high & \cellcolor{tA!33}\pv{0.437}\\
5 & Gemini 4.0 Argon & high & \cellcolor{tA!31}\pv{0.446}\\
6 & MiniMax M3.1 Flash & high & \cellcolor{tA!18}\pv{0.532}\\
7 & MiMo V2.6 Pro & high & \cellcolor{tA!14}\pv{0.558}\\
8 & Kimi K3.1 Pro & high & \cellcolor{tA!12}\pv{0.569}\\
9 & Mistral Large 4 & high & \cellcolor{tA!10}\pv{0.584}\\
10 & Qwen3.8 Max & high & \cellcolor{tA!6}\pv{0.611}\\
11 & GLM-5.3 Flash & high & \cellcolor{tA!5}\pv{0.617}\\
12 & DeepSeek V4.1 Flash & high & \cellcolor{tA!4}\pv{0.624}\\
\bottomrule\end{tabular}
\end{table}

\subsection{How many tasks a world supports in full}
\label[appendix]{app:D-task-completion}
The main results table reports Full, the share of tasks that a world supports from start to finish, as one number per configuration. This subsection shows what lies behind that number, namely how the share is spread over an agent's worlds.

\noindent\textbf{Criterion.} A task counts as supported only when the world passes every one of its stages. This is stricter than the interaction score, which also credits the stages passed before the first failure (\cref{app:C-functionality}). Under the strict criterion, a door that opens only halfway or a cup that slips from the gripper ends the task, however many stages came before. Full is therefore lower than the interaction score for every configuration in the main results table, for example \pv{26.6} against \pv{33.1} for Opus at high effort.

\begin{figure}[!t]\centering
\includegraphics[width=\linewidth]{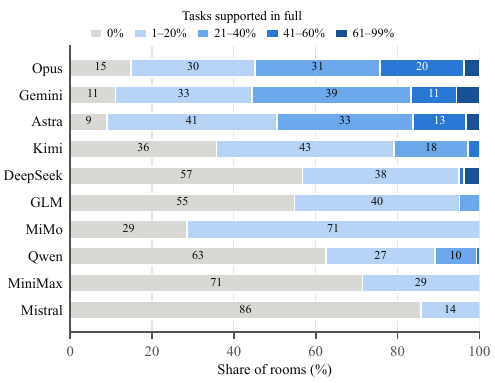}
\caption{\textbf{Share of its room's tasks that a world supports in full.} Each bar splits an agent's rooms by this share, with the builds of a room weighted equally; gray rooms get worlds that support no task. Numbers give percentages.}\label{fig:appx-tasks}
\end{figure}

\noindent\textbf{Distribution.} For each high-effort \obs{} build of the main results table, on the full benchmark, we take the share of its room's tasks that its world supports in full. \Cref{fig:appx-tasks} groups each agent's worlds by this share, with the builds of a room weighted equally.

Two things stand out. First, no world supports every task of its room, and most support at most \pv{40\%} of them. Second, the agents differ mainly in how many of their worlds support no task at all. Such worlds are few for Opus, Gemini, and Astra (\pv{9\%} to \pv{15\%}). They make up about a third for Kimi and MiMo, and more than half for DeepSeek, Qwen, GLM, MiniMax, and Mistral. For these five agents, more than half of the worlds cannot be used for any task of their room. \Cref{app:D-stopping} traces where such losses come from.

\subsection{How closely 3DSceneBench-mini tracks the full benchmark}
\label[appendix]{app:D-mini}
3DSceneBench-mini keeps one room from each category and represents the full benchmark well (\cref{tab:D-mini-scores}). It reproduces the main results: the same three agents lead with nearly equal \sF, Kimi and DeepSeek follow, and the other open-weight models trail. Only configurations that are already close on the full benchmark swap places, and the rank correlation of \sF over the twelve configurations is \pv{0.91}. The scores themselves stay close as well, within \pv{1.8} points on \sG and \sF and within \pv{5} on \sA. One Opus build per room at high effort costs about \$\pv{95} and \pv{8.3} build hours on mini, against \$\pv{686} and \pv{70.2} hours on all 49 rooms, not counting grading.

\begin{table}[!t]\centering\footnotesize\setlength{\tabcolsep}{3pt}
\caption{\textbf{Scores on the full benchmark and on 3DSceneBench-mini} under \obs{} setting.}\label{tab:D-mini-scores}
\begin{tabular*}{\linewidth}{@{}ll@{\extracolsep{\fill}}cccccc@{}}\toprule
 & & \multicolumn{2}{c}{\sA} & \multicolumn{2}{c}{\sG} & \multicolumn{2}{c}{\sF}\\
\cmidrule(lr){3-4}\cmidrule(lr){5-6}\cmidrule(l){7-8}
Agent & Effort & Full & Mini & Full & Mini & Full & Mini\\\midrule
Opus & high & \pv{69.5} & \pv{70.4} & \pv{58.1} & \pv{57.8} & \pv{42.1} & \pv{42.6}\\
Opus & max & \pv{70.5} & \pv{69.9} & \pv{57.7} & \pv{57.2} & \pv{42.1} & \pv{41.1}\\
Gemini & high & \pv{66.7} & \pv{62.4} & \pv{62.1} & \pv{63.4} & \pv{42.0} & \pv{41.6}\\
Astra & max & \pv{79.3} & \pv{80.4} & \pv{58.0} & \pv{57.7} & \pv{41.1} & \pv{41.3}\\
Astra & high & \pv{75.6} & \pv{75.8} & \pv{55.7} & \pv{53.9} & \pv{39.6} & \pv{39.8}\\
Kimi & high & \pv{55.3} & \pv{60.2} & \pv{35.0} & \pv{33.8} & \pv{20.9} & \pv{22.4}\\
DeepSeek & high & \pv{45.1} & \pv{45.8} & \pv{29.1} & \pv{28.9} & \pv{17.7} & \pv{17.1}\\
Qwen & high & \pv{39.0} & \pv{40.3} & \pv{26.1} & \pv{25.2} & \pv{13.3} & \pv{12.0}\\
MiniMax & high & \pv{48.2} & \pv{48.1} & \pv{25.2} & \pv{23.4} & \pv{12.9} & \pv{11.5}\\
GLM & high & \pv{36.9} & \pv{35.5} & \pv{23.9} & \pv{24.4} & \pv{12.7} & \pv{12.8}\\
MiMo & high & \pv{40.0} & \pv{43.6} & \pv{23.5} & \pv{21.8} & \pv{11.6} & \pv{12.5}\\
Mistral & high & \pv{36.2} & \pv{32.1} & \pv{24.7} & \pv{23.9} & \pv{11.1} & \pv{11.3}\\
\bottomrule\end{tabular*}
\end{table}

\subsection{How agents check their worlds}
\label[appendix]{app:D-stopping}\label[appendix]{app:D-process}\label[appendix]{app:D-checks}\label[appendix]{app:D-building}
The main paper shows that about half of the functionality that agents lose comes from tests that never run, mostly on objects they never build, that they submit well before their time runs out, and that their own checks compare the world with values they set themselves. It reports these findings for the leading agents and one example room. This section gives the evidence behind them. For three closed models (Opus, Astra, Gemini) and the three strongest open models (Kimi, DeepSeek, Qwen), we show what they do while building, which objects their checks in simulation reach and how these objects fare in the grader's tests, and how they compare their world with the pictures. Finally, we trace the lost points of every agent back to the tests that lost them, and show how many of these tests never ran.

\begin{figure}[!t]\centering
\includegraphics[width=\linewidth]{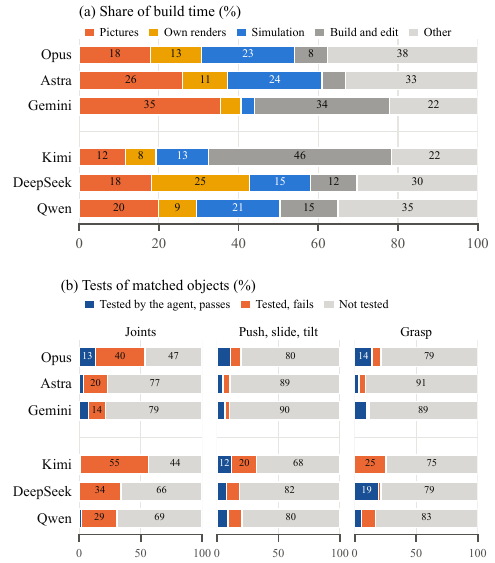}
\caption{\textbf{What agents do while building, and which tests their checks reach.} (a) Share of build time by activity. (b) Joint, push, slide, tilt, and grasp tests of matched objects, split by whether the agent moved the joint or acted on the object in its own simulation, and if so, whether the grader's test passes. High-effort \obs{} builds on 3DSceneBench-mini.}\label{fig:D-checks}
\end{figure}

\noindent\textbf{What agents do while building.} Most of these agents stop well before the 180-minute limit. We label every tool call in the build logs of their 3DSceneBench-mini builds by its activity, and split the time between log entries among the calls (\cref{fig:D-checks}a). Opus, Astra, and Qwen spend about a fifth of their time in simulation. Gemini spends \pv{35\%} of its time on the pictures and only \pv{3\%} in simulation, Kimi almost half of its time editing the world, and DeepSeek a quarter rendering. The rest goes to planning, reading files, setup, and similar work.

\noindent\textbf{What the checks reach.}\label[appendix]{app:D-check-targets} Moving a joint or pushing an object in simulation concerns specific objects, so the logs show which objects an agent tested this way. \Cref{fig:D-checks}b sets these objects against the grader's tests on matched objects. Every agent reaches more of the joints than of the objects that push, slide, tilt, and grasp tests act on, and most of the joints it moves still fail the grader's test; the open models pass almost none of them. This is not surprising, because the checks take no target from the pictures: of the \pv{3{,}696} joint checks we coded from the agents' build logs, \pv{39\%} only test that a part moves, and \pv{60\%} compare its motion with a value that the agent set itself.

\noindent\textbf{Comparing renders with the pictures.}\label[appendix]{app:D-eye} The pictures are the agents' only source for how the room looks like, and some agents compare their world with them: Opus places a render of its world beside a picture in \pv{79.5\%} of its builds, Astra in \pv{34.6\%}, and Kimi in none. These comparisons are made by eye: almost all are side-by-side sheets, and a few are blends or differences. A missing object is therefore found only if the agent notices it on a sheet that shows a whole view at once.

\noindent\textbf{Where the lost points go.}\label[appendix]{app:D-loss} The lost points show what remains unnoticed. We trace each point that a world loses on \sF back to the test that lost it and ask whether that test ran. We consider the builds on the full benchmark whose worlds load. A test does not run when the world cannot be simulated, when an object it acts on was made inert (\cref{app:C-matching}), or when its target or another object it names is unmatched and, for a task whose checks run their own code, no object of the same category can stand in for it. We count all other lost points as tests that ran and failed.

\begin{figure}[!t]\centering
\includegraphics[width=\linewidth]{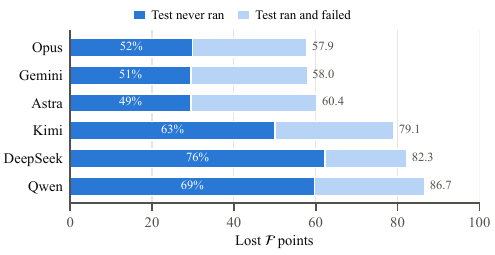}
\caption{\textbf{Lost \sF points of each agent, split by whether the test that lost them ran.} Dark: tests that never ran, labeled with their share of the lost points; light: tests that ran and failed. Numbers at the right give the total lost points. Tests that never ran account for about half of what the closed models lose, and for more of what the open models lose. High-effort \obs{} builds on the full benchmark whose worlds load.}\label{fig:D-loss-ran}
\end{figure}

\Cref{fig:D-loss-ran} splits the lost points of each agent this way. Tests that never ran account for about half of the points that the leading agents lose (\pv{52\%} for Opus, \pv{51\%} for Gemini, and \pv{49\%} for Astra), and \pv{63\%} to \pv{76\%} for the open models. Nearly all of these worlds can be simulated, so what stops a test is mainly an object without a reference partner: one that the agent left out, merged into another object, or built too far from its place. Finding such objects takes an inventory of the pictures, which the joint checks do not aim at and the side-by-side sheets leave to the agent's eye. Opus compares with the pictures more than twice as often as Astra, yet the two lose about the same share of their points this way.

\subsection{What room specifications buy}
\begin{figure}[!t]\centering
\includegraphics[width=\linewidth]{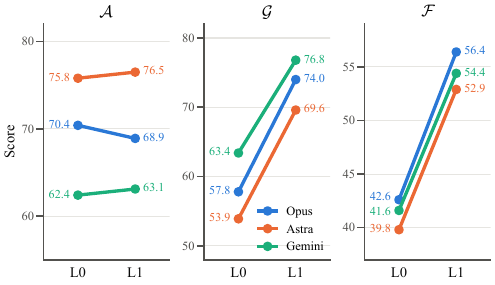}
\caption{\textbf{Scores with \obs{} and \obsspecs{} inputs on 3DSceneBench-mini.} Each value averages the builds of all seven rooms in that setting.}\label{fig:D-specs}
\end{figure}

\label[appendix]{app:D-inputs}\label[appendix]{app:D-versatility}\label[appendix]{app:D-uses}\label[appendix]{app:D-conditional}
Do even the strongest agents fall short because the pictures do not tell them enough about the room? Here we examine the three leading agents of \cref{fig:inputs} in more detail. We give them specifications of the room before the build and compare their scores on 3DSceneBench-mini. \label[appendix]{app:D-specs}The \obsspecs{} setting adds to the \obs{} inputs an object list, dimensions, joint travel, depth, and descriptions of what the tests check (\cref{fig:inputs-room}b), but no mass or friction. It raises \sF by about 13 points for the three agents (\cref{fig:D-specs}). The gain comes through geometry: \sG rises by more than 13 points, pose and size by about 23, and inventory recall by \pv{12}--\pv{16}, while \sA barely changes. \obsspecs{} supplies its inputs together, so the comparison does not isolate any one of them.

\subsection{How physical parameters affect functionality}
\begin{figure}[!t]\centering
\includegraphics[width=\linewidth]{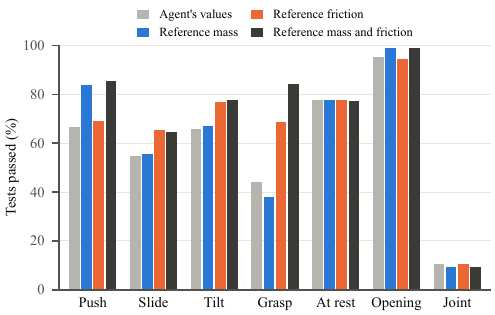}
\caption{\textbf{Tests passed when given reference mass and friction.} The bars give the share of these tests that pass when the objects keep the agents' own mass and friction, take the reference mass, take the reference friction, or take both. Mass raises pushing, friction raises sliding and tilting, and grasping needs both.}\label{fig:D-transplant}
\end{figure}

\label[appendix]{app:D-sysid}\label[appendix]{app:D-transplant}
How an object reacts when it is pushed, tilted, slid, or grasped depends on physical parameters such as its mass and friction. Neither \obs{} nor \obsspecs{} gives these values, so every agent has to estimate them from the pictures. Matching the reference geometry does not make an object work on its own. Even among objects whose pose and size are within tolerance, these agents fail about a third of the response tests. To see how much the physical values that \obsspecs{} leaves out matter, we set the mass and friction of every matched object in the high-effort \obs{} 3DSceneBench-mini worlds of the three agents to the reference values, keep shape, pose, and joints unchanged, and regrade the worlds. \sF rises in every world, from \pv{41.3} to \pv{46.8} on average, while \sA, \sG, and the matched objects stay the same. The gains come from push, slide, tilt, and grasp, while joints do not improve (\cref{fig:D-transplant}). Setting each value alone separates their roles. The reference mass alone gives almost all of the push gain (\pv{+17} of \pv{+19} points) but leaves slide and tilt where they were. The reference friction alone gives all of the slide and tilt gains (\pv{+11} each) but little of the push gain. Grasp needs both: friction alone raises it by \pv{25} points, mass alone lowers it by \pv{6}, and the two together raise it by \pv{40}.

Room specifications thus recover part of what the agents lose mostly through geometry, and the reference physical values mostly through pushing, sliding, and grasping, but neither brings \sF close to a full score.

\end{document}